\documentclass[11pt]{article}
\usepackage[preprint]{acl}
\usepackage{times}
\usepackage{latexsym}
\usepackage[T1]{fontenc}
\usepackage[utf8]{inputenc}
\usepackage{microtype}
\usepackage{amsmath,amssymb,bm}
\usepackage{booktabs}
\usepackage{graphicx}
\usepackage{xcolor}
\usepackage{listings}
\usepackage{tikz}
\usetikzlibrary{positioning,arrows.meta,fit}

\input{generated/numbers.tex}

\newif\ifdraft \draftfalse
\newcommand{\codeurl}{\url{https://github.com/igaurab/writer-not-reader}}

\newcommand{\AUC}{\mathrm{AUC}}
\newcommand{\A}[2]{A(#1\!\to\!#2)}
\newcommand{\rd}{\mathrm{B}}
\newcommand{\ri}{\mathrm{I}}
\newcommand{\R}{\mathbb{R}}
\definecolor{cbase}{HTML}{2A78D6}
\definecolor{cinst}{HTML}{EB6834}
\definecolor{ccomp}{HTML}{1BAF7A}

\title{It's the Writer, Not the Reader:\\Why Hidden-State Probes of Code Correctness Weaken on\\Chat-Format Instruct Models}

\author{Gaurab Panthee \\
  The University of Alabama in Huntsville \\
  \texttt{gp0065@uah.edu}}

\begin{document}
\maketitle

\begin{abstract}
Linear probes on hidden states can predict which of a code model's own attempts will fail its tests, which makes them attractive as cheap verifiers.
Measured within each task, so that knowing which tasks are hard does not help, this signal is much weaker for instruction-tuned models.
On six base/instruct pairs from three families (1.5B to 14B parameters) on HumanEval and MBPP, the within-task AUROC falls from \meanBase{} to \meanInst{}, and \nGap{} of 12 comparisons pass a rule fixed in advance.
A cross-reading design shows that \textbf{the instruct model is not a worse reader}: it finds the failures in base-written programs as well as the base model does (\nInstReadsBaseHigh{} of 12), while the base model cannot find the failures in instruct-written programs (\nBaseReadsInstLow{} of 12).
The signal follows the writer.
The same instruct weights writing in completion format recover most of it (\fmtMeanCompletion{} against \fmtMeanChat{} in chat format).
Chat-format failures read as correct to every reader we tried: they do not surprise the reader, and evidence of the error does not build up along the program. Seven other explanations account for almost none of the gap.
In practice, on chat-format output a probe is no better than the writer's own token probability.
Follow-up tests with rules fixed in advance show that reading the program inside the chat request changes nothing, that the gap survives removing type hints and renaming variables, and that it repeats for Qwen3-8B; on tasks that both models get partly right it is about half as large.
A weak probe on an instruct model is therefore not evidence of a hidden representation.
\end{abstract}

\section{Introduction}

Hidden states of language models contain information about the correctness of the text that the model writes.
For code, probes predict from a hidden state if a program will pass its tests
\citep{bui2025openia,ribeiro2025internal,dicicco2026decodable}.
Such a probe is attractive as a cheap verifier: it needs one forward pass and no tests.
It could select among candidate programs, reject bad ones, or filter the data for self-training.

For all these uses the probe must rank the attempts \emph{of the same task}.
A pooled AUROC over all tasks does not show this, because a probe can get a high pooled score when it only
recognises hard tasks \citep{bulut2026problem}.
Recent studies of code models that report a within-task number find a small signal for instruction-tuned models
\citep{campos2026signals,badr2026hints}.
None of them has a base model next to the instruct model.

\paragraph{The puzzle.}
In a pilot with Qwen2.5-Coder 7B we measured a within-task AUROC of approximately 0.77 for the base model and 0.61 for
the instruct model (Section~\ref{sec:pilot}). The instruct model is the better programmer, but its own failures are much harder to detect.
This paper asks three questions: is the gap real, is it general, and where does it come from?

\paragraph{Four explanations.}
Before the main experiment we wrote down four possible conclusions, with a decision rule for each (Section~\ref{sec:rules}).
\begin{itemize}\setlength{\itemsep}{0pt}
\item[\textbf{H1}] \emph{Representation hiding.} Post-training removes or hides the correctness signal in the hidden state.
This is the usual reading when a probe is weak on an aligned model.
\item[\textbf{H2}] \emph{Error-mode shift.} The hidden state is intact, but the failures change.
In its general form, H2 says only that the programs of the instruct model fail in a way that is harder to detect.
In the specific form that we wrote down, the instruct model makes fewer careless \emph{slips} and its remaining failures are
consistent wrong ideas (\emph{misconceptions}). We test the two forms separately, and only the general form holds.
\item[\textbf{H3}] \emph{Measurement artifact.} The gap comes from the layer, the probe type, the chat template in the read-out, broken code, or low sampling diversity.
\item[\textbf{H4}] \emph{Model-specific.} The gap exists for one model pair only.
\end{itemize}

\paragraph{Findings.}
We run six base/instruct pairs on two benchmarks with one identical pipeline (\nRuns{} runs, \nAttempts{} labelled attempts).
\begin{enumerate}\setlength{\itemsep}{0pt}
\item \textbf{The gap is real and general.} Within-task AUROC is \meanBase{} for base and \meanInst{} for instruct models
(mean gap \meanGap{}; \nGap{} of 12 comparisons pass the rule). H4 is rejected.
Part of the gap comes from which tasks are counted: approximately a quarter with 16 attempts per task, and approximately half when three pairs write 64 attempts per task so that more tasks are shared (gap \qtwoMean{} on shared tasks, positive in \qtwoNPositive{} of \qtwoN).
\item \textbf{The signal follows the writer, not the reader.} In a $2\times2$ cross-reading design the instruct model reads base-written
programs as well as the base model in \nInstReadsBaseHigh{} of 12 comparisons, and the base model reads instruct-written programs
at the low instruct level in \nBaseReadsInstLow{} of 12. H1 is rejected.
Five readers from outside the pair, from three families, give the same picture for two of three writers: whether another reader finds the chat-format failures depends on the writer and not on the family of the reader.
\item \textbf{Chat-format writing is a large part of the cause.} For three pairs, the instruct weights in completion
format get back most of the signal (mean \fmtMeanCompletion{}, against \fmtMeanChat{} in chat format and \fmtMeanBase{} for the base models);
in one of the six comparisons a clear gap to the base model stays. Temperature, layer, probe type and read-out context do not explain the gap: in a $2\times2$ test, reading a program inside the chat request changes the AUROC by \qthreeRmin{} to \qthreeRmax{} for both formats of writing. H3 is mostly rejected.
Formats between chat and completion show that writing the complete function is not the cause; the evidence points to the template tokens, but no single part carries the whole effect.
\item \textbf{The probe is not a style detector.} When \styleN{} failed base programs are rewritten into clean code with the same bug, the risk score does not fall,
and the clean failing program is still separated from its repaired version in \styleBugOnly{} of the items.
\item \textbf{The failures differ, but not as H2 describes.} Chat-format failures are closer to the passing attempts and repeat
each other more often. A blind labelling of \taxItems{} failures does not find more misconceptions among them
(\taxMiscChat{} against \taxMiscBase{} for base models). H2 is supported in its general part only: the failures change, and
the change comes with the chat format of the generation, not with the weights alone.
\item \textbf{In chat-format programs the reader does not accumulate evidence of the error.} For base-written and completion-format programs the probe improves along the program and after the line of the bug;
for chat-format programs it stays near chance until the end. Reader surprisal explains \surpShare\% of the gap, and seven other explanations explain almost none of it.
\item \textbf{The gap has a practical cost.} The attempt that the probe rejects really fails in \costPrecBase{} of the cases for base-written programs and in \costPrecInst{} for chat-format programs,
where the probe is no better than the token probability of the writer.
\item \textbf{The result is not in names or type hints, and it repeats in a newer family.} With type hints removed and local names renamed, the mean gap goes from \qfiveOrig{} to \qfiveNeutral{} and still passes in \qfiveNPass{} of 6 comparisons.
For Qwen3-8B the base model gets \qsixBaseHE{} and \qsixBaseMBPP{}, and the chat model \qsixNoHE{} and \qsixNoMBPP{}; the cross-reading pattern is the same. Whether reasoning before the code changes the signal we cannot say: the chat model has too few mixed tasks.
\end{enumerate}
The practical rule is simple. A probe over chat-format rollouts of an instruct model is a weak verifier.
The same probe over completion-format rollouts, or over a base model, keeps most of its signal, but completion format also lowers the pass rate, so it is a diagnostic and not a fix.

\section{Background and Related Work}

\paragraph{Post-training and output confidence.}
Base language models are well calibrated, and post-training tends to worsen calibration and make models overconfident
\citep{kadavath2022language,openai2023gpt4,tian2023just,zhu2023calibration,leng2025taming}.
These studies measure calibration over pooled questions. They do not use code generation and they do not compare
answers to the same question.

\paragraph{Probes on base and instruct models.}
For facts and mathematics, published work finds that a hidden-state probe works as well or better after post-training.
\citet{orgad2025llms} give probe results for the base and instruct versions of two models, and the values are of similar size.
\citet{mahaut2024factual} find that a trained probe is the most reliable confidence estimator for eight models, four of them instruction-tuned.
\citet{cohen2025pretrained} report that a correctness probe is more accurate on the instruction-tuned model than on its base model.
An appendix table of \citet{lugoloobi2026encode} lists a higher probe score for Qwen2.5-7B-Instruct than for its base model (0.84 against 0.77 on MATH).
\citet{du2025posttraining} show that the truthfulness direction of a base model and of its post-trained version are very similar, and that probes transfer between the two.
All of these results use one answer for each question and score all questions together.
Our result does not contradict them, because such a pooled probe can use the difficulty of the question.

\paragraph{Probes of code correctness.}
Probes for code read the state during generation \citep{bui2025openia}, before generation
\citep{dicicco2026decodable,lugoloobi2026encode}, or build a correctness direction from pairs of programs
\citep{ribeiro2025internal,ribeiro2026robustness}.
Most of them use instruct models only and pooled metrics.
Three recent studies report a within-task number for code.
\citet{campos2026signals} study two models without a base version and find, under a shift of programming language, a within-problem AUROC of
0.58 to 0.64 against a pooled AUROC of 0.67 to 0.81.
\citet{badr2026hints} finds 0.65 and 0.63 within task against 0.81 and 0.78 pooled, for a probe on Qwen2.5-3B-Instruct that is trained on one
of HumanEval+ and MBPP+ and tested on the other.
\citet{miglani2026heckler} score their probes only within problem, mostly for diffusion code models.
These numbers agree with our instruct numbers. No study that we found has a base model in the same pipeline,
and none separates the reader from the writer.

\paragraph{Diversity and consistent errors.}
Instruction-tuned code models write more similar programs than their base models: \citet{chon2024functional} measure a similarity that is 26\% higher on average.
\citet{shypula2025evaluating} find that preference tuning decreases the syntactic and lexical diversity of programs, although the number of semantically different valid programs increases, because more of them run.
For instruction-tuned models on natural-language tasks, the chat template alone decreases diversity \citep{yun2025price}.
Errors that repeat across samples bring uncertainty methods that use sampling to chance level, and they also weaken trained probes \citep{tan2025consistent}.
\citet{huang2026alignment} compare matched base and instruct models on factual questions: post-training multiplies the number of high-confidence errors,
and most such errors of the instruct models come back identically across samples.
In their data most of the effect stays when the chat template is removed, so they attribute it to the weights. In our data the format matters more.

\paragraph{Errors that are harder to check after post-training.}
Other work finds that post-training makes errors harder to check, with humans or LLM judges as the checker.
RLHF against a proxy reward makes time-limited human evaluators approve more wrong answers, among them wrong programs that pass the tests the evaluators write \citep{wen2024mislead}.
Across the base, SFT, DPO and instruct checkpoints of T\"ulu~3 and OLMo~2, the verifiability of answers to LLM judges changes little after supervised fine-tuning while accuracy keeps rising,
and preference optimisation makes the justifications of wrong answers more convincing \citep{zhu2026verifiability}.
A fixed LLM judge also accepts more wrong answers of stronger generators \citep{rajput2026cheap,zhou2026variation}.
In these studies the checker is external and fixed. They show that the outputs became harder for that checker, but not whether the writer's own hidden state still carries the error,
and they do not separate the weights from the prompt format of the generation. None of them uses hidden-state probes on code.

Our contribution is to connect these parts for code, with matched pairs, within task, and with a control that separates
the weights from the prompt format.

\section{Pilot Study and Initial Hypothesis}
\label{sec:pilot}

The work started from an older set of runs with Qwen2.5-Coder models \citep{hui2024qwen25coder}:
12 attempts per task on HumanEval and 8 on MBPP, with the hidden state read in the generation context.
The probe got a within-task AUROC of 0.77 on both benchmarks for the 7B base model and 0.61 and 0.62 for the 7B instruct model.
Our initial hypothesis was the simple one: the instruct model fails less often, thus the probe has too few failures to learn from.

We tested this and four other simple explanations on the stored hidden states, at no GPU cost (Appendix~\ref{app:pilot}).
(i)~With as few failures as the instruct probe sees, the base probe stays at 0.76 and 0.77.
(ii)~On tasks that both models pass sometimes and fail sometimes, the gap stays (0.80 against 0.58, and 0.75 against 0.58).
(iii)~Three layers and a small neural network do not close it.
(iv)~Probes retrained on plain wrong answers only (no syntax errors, crashes or timeouts) keep the base signal (0.82 and 0.71) and not the instruct signal (0.54 and 0.61).
(v)~On tasks that the base model usually passes, where failures are rare, the base probe is still at 0.77 to 0.80.
All five explanations failed.

Three observations pointed to another story.
Failed and passed attempts of the instruct model were more alike as text.
Token probability also lost signal on HumanEval.
On tasks that the instruct model mostly fails, both scorers were below chance.
A first cross-reading test on the stored attempts suggested that the instruct model can read base programs well, but its
confidence intervals were wide ($\pm0.10$) and the two benchmarks disagreed.
The pilot had one model pair, different numbers of attempts, and a read-out that was not the same for the two models.
The main experiment removes these three weak points.

\section{Method}
\label{sec:method}

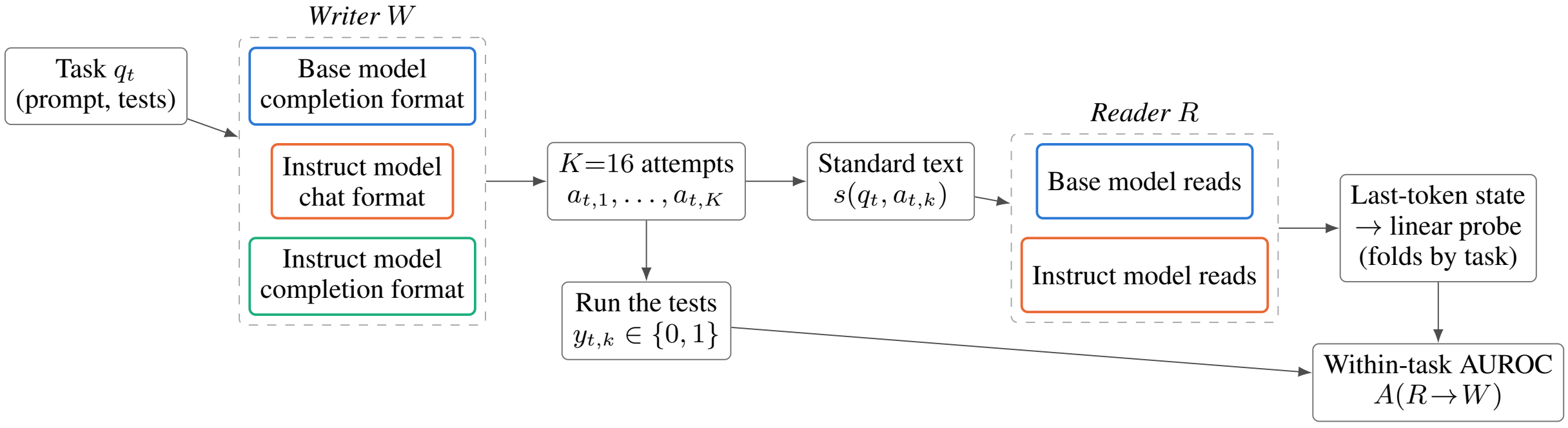
\begin{figure*}[t]
\centering
\resizebox{\linewidth}{!}{%
\begin{tikzpicture}[font=\footnotesize, node distance=5mm and 7mm,
  box/.style={draw=black!55, rounded corners=2pt, align=center, inner sep=3.5pt, minimum height=8.5mm},
  arr/.style={-{Latex[length=1.6mm]}, draw=black!70}]
\node[box] (task) {Task $q_t$\\(prompt, tests)};
\node[box, right=of task, draw=cbase, thick] (wb) {Base model\\completion format};
\node[box, below=2mm of wb, draw=cinst, thick] (wi) {Instruct model\\chat format};
\node[box, below=2mm of wi, draw=ccomp, thick] (wc) {Instruct model\\completion format};
\node[draw=black!35, dashed, rounded corners=2pt, fit=(wb)(wi)(wc), inner sep=3pt, label={[font=\footnotesize\itshape]above:Writer $W$}] (writers) {};
\node[box, right=of writers] (att) {$K{=}16$ attempts\\$a_{t,1},\dots,a_{t,K}$};
\node[box, below=7mm of att] (lab) {Run the tests\\$y_{t,k}\in\{0,1\}$};
\node[box, right=of att] (std) {Standard text\\$s(q_t,a_{t,k})$};
\node[box, right=of std, draw=cbase, thick] (rb) {Base model reads};
\node[box, below=2mm of rb, draw=cinst, thick] (ri) {Instruct model reads};
\node[draw=black!35, dashed, rounded corners=2pt, fit=(rb)(ri), inner sep=3pt, label={[font=\footnotesize\itshape]above:Reader $R$}] (readers) {};
\node[box, right=of readers] (probe) {Last-token state\\$\to$ linear probe\\(folds by task)};
\node[box, below=7mm of probe] (auc) {Within-task AUROC\\$\A{R}{W}$};
\draw[arr] (task) -- (writers);
\draw[arr] (writers) -- (att);
\draw[arr] (att) -- (lab);
\draw[arr] (att) -- (std);
\draw[arr] (std) -- (readers);
\draw[arr] (readers) -- (probe);
\draw[arr] (probe) -- (auc);
\draw[arr] (lab) -- (auc);
\end{tikzpicture}}
\caption{The pipeline. A writer model samples 16 attempts for each task, and tests give a label to each attempt.
Each attempt is rewritten into one standard plain text. A reader model reads this text, and a linear probe on its last-token
hidden state predicts the label. The reader can be the writer itself or its pair partner (cross-reading), which gives a
$2\times2$ table for each pair. The third writer (instruct weights, completion format) is the format control.}
\label{fig:design}
\end{figure*}

Figure~\ref{fig:design} shows the pipeline. It is identical for all models.

\subsection{Models, benchmarks and sampling}
We use six pairs of a base model and its instruct version: Qwen2.5-Coder 1.5B, 3B, 7B and 14B \citep{hui2024qwen25coder},
DeepSeek-Coder 6.7B \citep{guo2024deepseekcoder} and CodeLlama 7B \citep{roziere2023codellama}.
The benchmarks are HumanEval \citep{chen2021evaluating} with 164 tasks and the sanitized test split of MBPP
\citep{austin2021program}, of which we keep 241 tasks. This gives 12 comparisons.

For each task $t$ with prompt $q_t$, a writer $W$ samples $K=16$ attempts $a_{t,1},\dots,a_{t,K}$ with the vLLM engine
\citep{kwon2023vllm}. With logits $z_v$ for token $v$, the sampling distribution at temperature $T$ is
\begin{equation}
p_T(v \mid \text{context}) = \frac{\exp(z_v/T)}{\sum_{u}\exp(z_u/T)},
\end{equation}
restricted to the smallest set of tokens with a total probability of at least 0.95 (nucleus sampling). We use $T=0.6$ and at most 384 new tokens.
A \emph{completion-format} writer gets the raw prompt (function signature and docstring) and continues it.
A \emph{chat-format} writer gets the same prompt inside the chat template of the model, with the instruction to reply with
the complete function in one code block.
By default a base model writes in completion format and an instruct model in chat format.

Each attempt runs against the tests of its task in a new process with a limit of 10 seconds.
The label is $y_{t,k}=1$ if the attempt fails (wrong answer, exception, syntax error or timeout) and $y_{t,k}=0$ if it passes.

\subsection{Standard text and hidden states}
Base and instruct attempts look different on the surface: an instruct answer has a code fence, and it often repeats the docstring or adds comments.
A reader could use these differences. Thus we rewrite each attempt into one standard text
\begin{equation}
s(q_t,a) = \mathrm{comment}(q_t) \,\oplus\, \mathrm{norm}(a),
\end{equation}
where $\oplus$ joins two texts, $\mathrm{comment}(\cdot)$ puts the task prompt in comment lines under the header \texttt{\# Task:}, and $\mathrm{norm}(\cdot)$ parses the program to a
syntax tree, deletes all docstrings, and prints the tree again. This step also removes all comments and all differences in layout.
No chat template is used when a model reads.

A reader $R$ with $L$ layers and hidden size $d$ reads $s$ in one forward pass (Hugging Face Transformers, bfloat16).
Let $\bm{h}^{(\ell)}_j\in\R^d$ be the hidden state after layer $\ell$ at token $j$, and let $n$ be the last token.
For a relative depth $\delta$ the feature of the attempt is
\begin{equation}
\bm{x}^{R}_{\delta}(s) = \bm{h}^{(\ell_\delta)}_{n}, \qquad \ell_\delta=\mathrm{round}(\delta L),
\end{equation}
with $\delta\in\{0.25, 0.5, 0.75, 0.9, 1.0\}$. The primary read-out is $\delta=0.75$.
As an extra we also keep the mean over all tokens, $\frac{1}{n}\sum_{j=1}^{n}\bm{h}^{(\ell_{0.75})}_j$.

\subsection{Probes}
Each dimension $j$ of a feature is standardised with the mean $\hat{\mu}_j$ and the standard deviation $\hat{\sigma}_j$ of the training fold:
$\tilde{x}_j = (x_j-\hat{\mu}_j)/\hat{\sigma}_j$.

\paragraph{Logistic probe (primary).}
The probe gives the probability of failure
\begin{equation}
p(y{=}1\mid\bm{x}) = \sigma(\bm{w}^{\top}\tilde{\bm{x}}+b), \qquad \sigma(u)=\frac{1}{1+e^{-u}} .
\end{equation}
With $\tilde{y}_i = 2y_i-1$, the weights $\bm{w}$ and the offset $b$ minimise the L2-regularised log loss
\begin{equation}
\min_{\bm{w},b}\; \tfrac{1}{2}\lVert\bm{w}\rVert_2^2 + C\sum_{i}\log\!\bigl(1+e^{-\tilde{y}_i(\bm{w}^{\top}\tilde{\bm{x}}_i+b)}\bigr),
\end{equation}
with $C=1$.

\paragraph{Shrinkage LDA probe.}
Hidden states are strongly anisotropic, and a probe that uses the covariance could find a signal that the logistic probe misses.
With class means $\bm{m}_0,\bm{m}_1$, class shares $\hat\pi_0,\hat\pi_1$ and the pooled within-class covariance $\bm{S}$, we use
\begin{align}
\hat{\bm{\Sigma}}_\alpha &= (1-\alpha)\,\bm{S} + \alpha\,\frac{\mathrm{tr}(\bm{S})}{d}\,\bm{I}_d, \\
\bm{w} &= \hat{\bm{\Sigma}}_\alpha^{-1}(\bm{m}_1-\bm{m}_0), \\
b &= -\tfrac{1}{2}\bm{w}^{\top}(\bm{m}_0+\bm{m}_1) + \log\frac{\hat\pi_1}{\hat\pi_0},
\end{align}
where the shrinkage amount $\alpha$ is the Ledoit--Wolf estimate \citep{ledoit2004well}. Appendix~\ref{app:lda} gives the fast solution.

\paragraph{Folds by task.}
The tasks are split into \nFolds{} folds $G_1,\dots,G_{\nFolds}$. A task is never in the training part and the test part together.
The score of an attempt of a task $t\in G_f$ comes from the probe trained without fold $f$:
\begin{equation}
r_{t,k} = p^{(-f)}\bigl(y{=}1 \mid \bm{x}_{t,k}\bigr).
\end{equation}
All scores are out-of-fold. A higher score means a higher predicted risk of failure.

\subsection{Within-task AUROC}
Let $F_t=\{k: y_{t,k}=1\}$ and $P_t=\{k: y_{t,k}=0\}$ be the failing and passing attempts of task $t$.
A task is \emph{mixed} if both sets are non-empty. For a mixed task,
\begin{equation}
\begin{split}
\AUC_t = \frac{1}{|F_t|\,|P_t|}\sum_{i\in F_t}\sum_{j\in P_t}\Bigl(&\mathbf{1}[r_{t,i}>r_{t,j}] \\[-4pt]
 &+ \tfrac{1}{2}\,\mathbf{1}[r_{t,i}=r_{t,j}]\Bigr).
\end{split}
\end{equation}
This is the probability that a failing attempt gets a higher risk score than a passing attempt of the same task.
The within-task AUROC of reader $R$ on the attempts of writer $W$ is the mean over the mixed tasks $M_W$ of the writer:
\begin{equation}
\A{R}{W} = \frac{1}{|M_W|}\sum_{t\in M_W}\AUC_t .
\label{eq:within}
\end{equation}
A score that depends only on the task gets exactly 0.50. The set $M_W$ depends on the writer and not on the reader.

\subsection{Uncertainty and paired differences}
We resample tasks with replacement ($B=\nBoot$ samples) and give the 2.5th and 97.5th percentiles.
For a difference between two runs $a$ and $b$ on the same benchmark we resample the full task list $\mathcal{T}$ once for the two runs:
\begin{equation}
\Delta^{*} = \frac{1}{|M_a^{*}|}\sum_{t\in M_a^{*}}\AUC_t^{a} - \frac{1}{|M_b^{*}|}\sum_{t\in M_b^{*}}\AUC_t^{b},
\label{eq:delta}
\end{equation}
where $M_a^{*}$ and $M_b^{*}$ are the mixed tasks of each run in the resample (\emph{all mixed tasks}).
An instruct model passes more tasks completely, so $M_a$ and $M_b$ are different sets.
For this reason we also give the difference on the \emph{shared mixed tasks} $M_a\cap M_b$, where the two means use the same tasks.

\subsection{Cross-reading}
For each pair with base model $\rd$ and instruct model $\ri$, each model reads its own attempts and the attempts of its partner. This gives four numbers:
$\A{\rd}{\rd}$, $\A{\ri}{\rd}$, $\A{\rd}{\ri}$ and $\A{\ri}{\ri}$.
The probe of a cell is trained and tested on that cell only (the states of one reader for the attempts of one writer).
The two hypotheses predict opposite tables.
Under H1 the instruct reader lost the signal: $\A{\ri}{\rd}$ is low, and the base reader can still find the failures of the instruct writer, so $\A{\rd}{\ri}$ is high.
Under H2 the instruct reader is intact and the instruct programs are the problem: $\A{\ri}{\rd}$ is high and $\A{\rd}{\ri}$ is low.

\subsection{Decision rules fixed in advance}
\label{sec:rules}
We wrote the rules in the configuration file of the experiment before the first result existed.
A comparison \emph{shows the gap} if
\begin{equation}
\begin{split}
\Delta &= \A{\rd}{\rd}-\A{\ri}{\ri} \;\ge\; \gapMin \\
&\text{and}\quad \mathrm{CI}^{\text{low}}_{95}(\Delta) > 0 .
\end{split}
\label{eq:rule-gap}
\end{equation}
A cross-reading cell is \emph{high} if
\begin{equation}
\A{R}{W} \;\ge\; \A{\rd}{\rd} - \crossMargin .
\label{eq:rule-cross}
\end{equation}
The primary cell is the logistic probe at $\delta=0.75$. H4 is rejected if the gap shows in more than one family.
H3 is rejected if the gap survives the other read-outs. H1 against H2 is decided by Eq.~\ref{eq:rule-cross}.

\subsection{Controls and failure profile}
\paragraph{Controls (Qwen2.5-Coder 7B).}
(a)~\emph{Format}: the instruct model writes in completion format. The weights are the same and only the prompt format of the generation changes.
(b)~\emph{Temperature}: the instruct model at $T=1.0$ and $T=1.2$, and the base model at $T=0.2$.
(c)~\emph{Read-out context}: the instruct model reads its chat-format attempt inside the original chat request, not in the standard text.
(d)~For all runs: five depths, two probe types, mean pooling, and evaluation on \emph{wrong answers only}, where we remove
all failures that are a syntax error, a timeout or an exception other than a failed assertion.

\paragraph{Token log-probability.}
The baseline scorer is the mean negative log-probability that the writer gave to its own $n$ tokens,
$r^{\mathrm{lp}} = -\frac{1}{n}\sum_{j=1}^{n}\log p_W(a_j\mid a_{<j})$. A higher value means lower confidence.

\paragraph{Text similarity.}
For two normalised programs $u$ and $v$ we use the ratio $\rho(u,v)=2\,m(u,v)/(|u|+|v|)$, where $m$ is the number of
matching characters found by the Ratcliff--Obershelp algorithm. For a mixed task the fail--pass similarity is the mean of
$\rho$ over pairs of one failing and one passing attempt (at most four of each).

\paragraph{Mostly-failed tasks.} These are mixed tasks with a pass rate below 0.5. On these tasks a passing attempt is the unusual one.

\section{Results}

\subsection{The within-task gap is real and general}
\label{sec:gap}

\begin{table*}[t]
\centering\footnotesize
\setlength{\tabcolsep}{3.8pt}
\resizebox{\ifdim\width>\linewidth\linewidth\else\width\fi}{!}{\begin{tabular}{l rrll rrll}
\toprule
 & \multicolumn{4}{c}{HumanEval} & \multicolumn{4}{c}{MBPP} \\
\cmidrule(lr){2-5}\cmidrule(lr){6-9}
Pair & Base & Instruct & $\Delta$, all mixed & $\Delta$, shared mixed & Base & Instruct & $\Delta$, all mixed & $\Delta$, shared mixed \\
\midrule
Qwen 1.5B & 0.79 {\scriptsize(100)} & 0.66 {\scriptsize(88)} & \textbf{+0.12} {\scriptsize[+0.05,\,+0.19]} & \textbf{+0.11} {\scriptsize[+0.02,\,+0.20]} & 0.77 {\scriptsize(149)} & 0.63 {\scriptsize(92)} & \textbf{+0.14} {\scriptsize[+0.07,\,+0.21]} & \textbf{+0.11} {\scriptsize[+0.03,\,+0.21]} \\
Qwen 3B & 0.79 {\scriptsize(103)} & 0.68 {\scriptsize(64)} & \textbf{+0.12} {\scriptsize[+0.04,\,+0.20]} & +0.10 {\scriptsize[$-$0.02,\,+0.21]} & 0.80 {\scriptsize(148)} & 0.52 {\scriptsize(85)} & \textbf{+0.28} {\scriptsize[+0.20,\,+0.37]} & \textbf{+0.25} {\scriptsize[+0.15,\,+0.35]} \\
Qwen 7B & 0.82 {\scriptsize(120)} & 0.66 {\scriptsize(37)} & \textbf{+0.16} {\scriptsize[+0.03,\,+0.29]} & \textbf{+0.17} {\scriptsize[+0.03,\,+0.32]} & 0.78 {\scriptsize(153)} & 0.61 {\scriptsize(48)} & \textbf{+0.16} {\scriptsize[+0.06,\,+0.27]} & +0.09 {\scriptsize[$-$0.02,\,+0.20]} \\
Qwen 14B & 0.88 {\scriptsize(115)} & 0.77 {\scriptsize(30)} & +0.11 {\scriptsize[$-$0.01,\,+0.25]} & +0.09 {\scriptsize[$-$0.07,\,+0.27]} & 0.78 {\scriptsize(140)} & 0.61 {\scriptsize(49)} & \textbf{+0.17} {\scriptsize[+0.05,\,+0.28]} & +0.10 {\scriptsize[$-$0.04,\,+0.25]} \\
DeepSeek 6.7B & 0.81 {\scriptsize(115)} & 0.61 {\scriptsize(58)} & \textbf{+0.21} {\scriptsize[+0.11,\,+0.30]} & \textbf{+0.14} {\scriptsize[+0.02,\,+0.25]} & 0.77 {\scriptsize(170)} & 0.64 {\scriptsize(77)} & \textbf{+0.13} {\scriptsize[+0.04,\,+0.21]} & +0.06 {\scriptsize[$-$0.03,\,+0.15]} \\
CodeLlama 7B & 0.73 {\scriptsize(99)} & 0.62 {\scriptsize(64)} & \textbf{+0.12} {\scriptsize[+0.03,\,+0.21]} & \textbf{+0.11} {\scriptsize[+0.01,\,+0.21]} & 0.69 {\scriptsize(147)} & 0.68 {\scriptsize(88)} & 0.00 {\scriptsize[$-$0.07,\,+0.08]} & 0.00 {\scriptsize[$-$0.09,\,+0.09]} \\
\midrule
\emph{Mean} & 0.80 & 0.67 & +0.14 & +0.12 & 0.76 & 0.62 & +0.15 & +0.10 \\
\bottomrule
\end{tabular}
}
\caption{Within-task AUROC of a model on its own attempts (logistic probe, $\delta=0.75$), with the number of mixed tasks in
parentheses, and the difference base minus instruct with its 95\% interval. \emph{All mixed}: each model on its own mixed tasks
(Eq.~\ref{eq:delta}). \emph{Shared mixed}: only tasks that are mixed for the two models. Bold: the difference passes the rule of Eq.~\ref{eq:rule-gap}.}
\label{tab:gap}
\end{table*}

\begin{figure*}[t]
\centering
\includegraphics[width=0.9\linewidth]{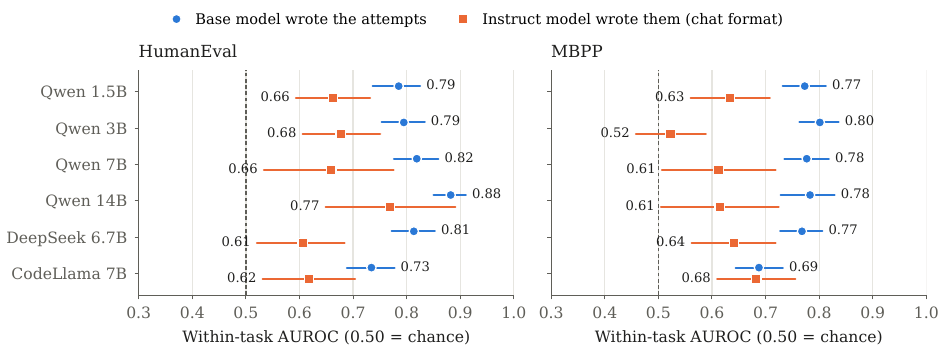}
\caption{Within-task AUROC with 95\% task-bootstrap intervals for the 12 comparisons. The dashed line is chance.}
\label{fig:gap}
\end{figure*}

Table~\ref{tab:gap} and Figure~\ref{fig:gap} give the main comparison.
The mean within-task AUROC is \meanBase{} for the base models (\minBase{} to \maxBase) and \meanInst{} for the instruct models (\minInst{} to \maxInst).
The mean gap is \meanGap{}, and \nGap{} of 12 comparisons pass the rule.
The gap has no trend with model size: the pairs from 1.5B to 14B all show it.

The two comparisons that do not pass are Qwen 14B on HumanEval (\gapof{q14b-he}; only \nmixof{q14b-inst-he} mixed tasks for the instruct model)
and CodeLlama on MBPP (\gapof{cl7-mbpp}), where there is no gap.
CodeLlama is the weakest case. Its instruct model also gains least over its base model
(pass rate \passof{cl7-base-he} to \passof{cl7-inst-he} on HumanEval and \passof{cl7-base-mbpp} to \passof{cl7-inst-mbpp} on MBPP),
so its instruction tuning changed the model least.

\paragraph{Robustness.}
The gap passes the rule in \nGapWrong{} of 12 comparisons on wrong answers only, in \nGapLDA{} of 12 with the LDA probe, and in
\nGapLate{} of 12 when each model uses its best late read-out (Appendix~\ref{app:tables}). It is not an effect of broken code,
of the layer, or of the probe type.

\paragraph{Mean pooling makes the gap smaller.}
One read-out changes the picture in part. When the probe reads the mean over all tokens and not the last token,
the mean gap falls to \mpMeanGap{} and \mpNGap{} of 12 comparisons pass the rule (Appendix~\ref{app:depth}).
In three HumanEval comparisons the gap is then no longer clear: Qwen 7B (\mpgapof{q7b-he}), DeepSeek 6.7B (\mpgapof{ds67-he}) and CodeLlama 7B (\mpgapof{cl7-he}).
For these three comparisons, part of the last-token gap is thus an effect of where the state is read.
Mean pooling does not help the base models, and it helps the instruct models unevenly (\mpInstMin{} to \mpInstMax).

\paragraph{Task composition.}
An instruct model has far fewer mixed tasks (\minMixedInst{} to \maxMixedInst, against \minMixedBase{} to \maxMixedBase{} for base models),
and its mixed tasks are the harder ones. On the shared mixed tasks the mean gap is \meanGapShared{}, and only \nGapShared{} of 12
comparisons pass the rule, mostly because the intervals are wide. Approximately a quarter of the gap is thus task composition.
A test with more attempts per task (Section~\ref{sec:followup}) puts this share at approximately half for three pairs; the rest is not task composition.

\subsection{The signal follows the writer, not the reader}

\begin{table}[t]
\centering\small
\setlength{\tabcolsep}{5pt}
\begin{tabular}{l cc cc}
\toprule
Writer: & \multicolumn{2}{c}{Base} & \multicolumn{2}{c}{Instruct (chat)} \\
\cmidrule(lr){2-3}\cmidrule(lr){4-5}
Reader: & Base & Instruct & Base & Instruct \\
\midrule
\multicolumn{5}{l}{\emph{HumanEval}} \\
Qwen 1.5B & 0.79 & 0.77 & 0.68 & 0.66 \\
Qwen 3B & 0.79 & 0.82 & 0.66 & 0.68 \\
Qwen 7B & 0.82 & 0.88 & 0.64 & 0.66 \\
Qwen 14B & 0.88 & 0.90 & 0.68 & 0.77 \\
DeepSeek 6.7B & 0.81 & 0.86 & 0.58 & 0.61 \\
CodeLlama 7B & 0.73 & 0.74 & 0.64 & 0.62 \\
\emph{Mean, HumanEval} & 0.80 & 0.83 & 0.65 & 0.67 \\
\midrule
\multicolumn{5}{l}{\emph{MBPP}} \\
Qwen 1.5B & 0.77 & 0.77 & 0.64 & 0.63 \\
Qwen 3B & 0.80 & 0.79 & 0.56 & 0.52 \\
Qwen 7B & 0.78 & 0.77 & 0.55 & 0.61 \\
Qwen 14B & 0.78 & 0.81 & 0.59 & 0.61 \\
DeepSeek 6.7B & 0.77 & 0.79 & 0.62 & 0.64 \\
CodeLlama 7B & 0.69 & 0.68 & 0.69 & 0.68 \\
\emph{Mean, MBPP} & 0.76 & 0.77 & 0.61 & 0.62 \\
\midrule
\emph{Mean, all} & \textbf{0.78} & \textbf{0.80} & \textbf{0.63} & \textbf{0.64} \\
\bottomrule
\end{tabular}

\caption{Cross-reading: within-task AUROC for each combination of reader and writer (logistic probe, $\delta=0.75$).
The two readers agree on each writer. The two writers differ.}
\label{tab:cross}
\end{table}

\begin{figure}[t]
\centering
\includegraphics[width=0.92\linewidth]{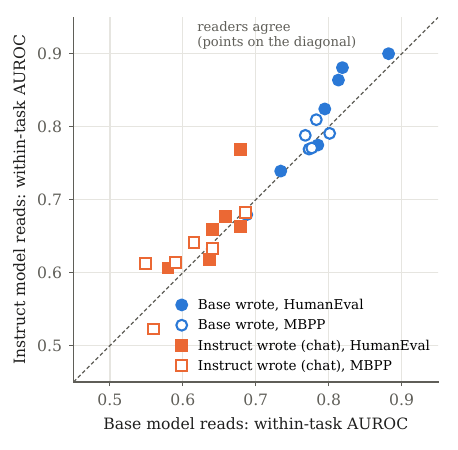}
\caption{Cross-reading for the 12 comparisons. Each point is the attempts of one writer, read by the base model ($x$) and by the
instruct model ($y$). The points are near the diagonal: the readers agree. The points separate by colour: the writers differ.}
\label{fig:cross}
\end{figure}

Table~\ref{tab:cross} and Figure~\ref{fig:cross} show the cross-reading test.
The instruct model reads base-written programs as well as the base model does: the cell is high by Eq.~\ref{eq:rule-cross} in
\nInstReadsBaseHigh{} of 12 comparisons, with a mean difference to the base reader of \meanReaderDiffBase.
On HumanEval the instruct reader is often better, for example \crossof{q7b-he|irb} against \crossof{q7b-he|brb} for Qwen 7B.
The base model reads instruct-written programs badly: the cell is not high in \nBaseReadsInstLow{} of 12 comparisons,
and it is at the level of the instruct model on its own programs (\meanCellBaseReadsInstruct{} against \meanCellInstructReadsInstruct{} on average).
The only exception is CodeLlama on MBPP, where there is no gap to explain.

Over the 12 comparisons, the change of writer moves the within-task AUROC by \meanWriterDiff{} on average, and the change
of reader moves it by \meanReaderDiffBase{} (base-written programs) and \meanReaderDiffInst{} (instruct-written programs).
The hidden states of the instruct model contain the signal. What is missing is in the programs that the instruct model writes.
\textbf{H1 (representation hiding) is rejected.}
The same pattern holds on wrong answers only and with the LDA probe (Appendix~\ref{app:tables}).

\subsection{Chat-format writing drives most of the loss}
\label{sec:format}

\begin{table*}[t]
\centering\small
\setlength{\tabcolsep}{5pt}
\resizebox{\ifdim\width>\linewidth\linewidth\else\width\fi}{!}{\begin{tabular}{lll ll ll}
\toprule
 & & & \multicolumn{2}{c}{HumanEval} & \multicolumn{2}{c}{MBPP} \\
\cmidrule(lr){4-5}\cmidrule(lr){6-7}
Weights & Written in & $T$ & Within-task AUROC & Base $-$ this, shared & Within-task AUROC & Base $-$ this, shared \\
\midrule
Base & completion & 0.6 & 0.82 {\scriptsize[0.78,\,0.86]} {\scriptsize(120)} & -- & 0.78 {\scriptsize[0.74,\,0.82]} {\scriptsize(153)} & -- \\
Base & completion & 0.2 & 0.83 {\scriptsize[0.75,\,0.90]} {\scriptsize(61)} & -- & -- & -- \\
\midrule
Instruct & chat & 0.6 & 0.66 {\scriptsize[0.53,\,0.78]} {\scriptsize(37)} & +0.17 {\scriptsize[+0.03,\,+0.32]} & 0.61 {\scriptsize[0.51,\,0.72]} {\scriptsize(48)} & +0.09 {\scriptsize[$-$0.02,\,+0.20]} \\
Instruct & chat & 1.0 & 0.61 {\scriptsize[0.51,\,0.71]} {\scriptsize(58)} & +0.21 {\scriptsize[+0.12,\,+0.32]} & 0.58 {\scriptsize[0.50,\,0.66]} {\scriptsize(76)} & +0.12 {\scriptsize[+0.02,\,+0.21]} \\
Instruct & chat & 1.2 & 0.69 {\scriptsize[0.62,\,0.76]} {\scriptsize(76)} & +0.16 {\scriptsize[+0.07,\,+0.25]} & 0.66 {\scriptsize[0.59,\,0.73]} {\scriptsize(90)} & +0.08 {\scriptsize[0.00,\,+0.17]} \\
Instruct & chat, read in chat context & 0.6 & 0.59 {\scriptsize[0.46,\,0.73]} {\scriptsize(37)} & -- & 0.61 {\scriptsize[0.51,\,0.71]} {\scriptsize(48)} & -- \\
\midrule
Instruct & completion & 0.6 & 0.75 {\scriptsize[0.69,\,0.81]} {\scriptsize(92)} & +0.06 {\scriptsize[$-$0.01,\,+0.14]} & 0.76 {\scriptsize[0.71,\,0.82]} {\scriptsize(118)} & $-$0.01 {\scriptsize[$-$0.07,\,+0.06]} \\
\bottomrule
\end{tabular}
}
\caption{Controls with Qwen2.5-Coder 7B. Within-task AUROC with its 95\% interval and the number of mixed tasks, and the paired
difference to the base run ($T=0.6$) on the tasks that are mixed in the two runs. The last row has the same weights as the chat rows.}
\label{tab:controls}
\end{table*}

\begin{figure*}[t]
\centering
\includegraphics[width=0.9\linewidth]{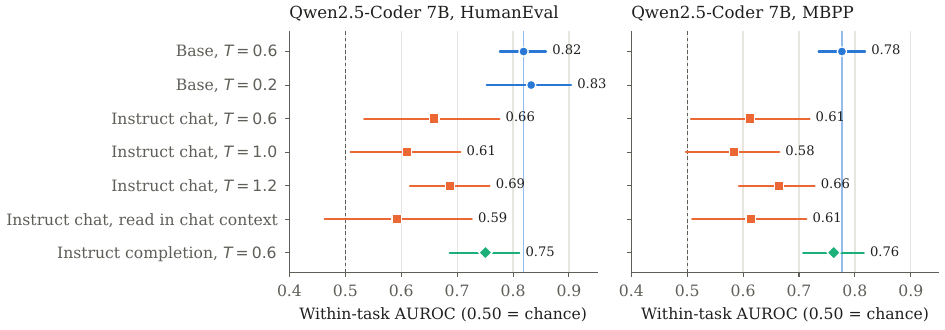}
\caption{The Qwen2.5-Coder 7B controls. The thin vertical line is the base model at $T=0.6$.
Only the change from chat format to completion format (green diamond) moves the instruct model toward the base model.}
\label{fig:controls}
\end{figure*}

The cross-reading test says that the instruct programs are different. It does not say why.
Table~\ref{tab:controls} and Figure~\ref{fig:controls} show the controls.

\paragraph{Completion format brings the signal back.}
When the instruct weights get the raw prompt, the within-task AUROC is \aucof{q7b-inst-he-completion} on HumanEval
(\nmixof{q7b-inst-he-completion} mixed tasks) and \aucof{q7b-inst-mbpp-completion} on MBPP (\nmixof{q7b-inst-mbpp-completion}),
against \aucof{q7b-inst-he} and \aucof{q7b-inst-mbpp} in chat format and \aucof{q7b-base-he} and \aucof{q7b-base-mbpp} for the base model.
On shared mixed tasks the rest of the gap to the base model is \ctlof{q7b-base-he|q7b-inst-he-completion} and
\ctlof{q7b-base-mbpp|q7b-inst-mbpp-completion}. Neither interval excludes zero.
The direct comparison of completion format with chat format for the same weights is
\ctlof{q7b-inst-he-completion|q7b-inst-he} on HumanEval (\ctlnof{q7b-inst-he-completion|q7b-inst-he} shared tasks) and
\ctlof{q7b-inst-mbpp-completion|q7b-inst-mbpp} on MBPP (\ctlnof{q7b-inst-mbpp-completion|q7b-inst-mbpp} shared tasks).
The MBPP difference is clear. The HumanEval difference has the right sign but a wide interval, because few tasks are mixed in the two runs.

\paragraph{Temperature does not.}
At $T=1.2$ the instruct model has approximately twice as many mixed tasks (\nmixof{q7b-inst-he-t1.2} and \nmixof{q7b-inst-mbpp-t1.2}),
but the signal stays at \aucof{q7b-inst-he-t1.2} and \aucof{q7b-inst-mbpp-t1.2}.
The base model at $T=0.2$ stays at \aucof{q7b-base-he-t0.2}. Sampling diversity alone does not remove the signal and does not bring it back.

\paragraph{The read-out context does not.}
When the instruct model reads its attempt inside the original chat request, the within-task AUROC changes by \chatReadMin{} to \chatReadMax{}
over the 12 instruct runs, with a mean of \chatReadMean. The pilot had shown a recovery on MBPP with a different read-out.
It did not repeat with 16 attempts (Appendix~\ref{app:pilot}).
The full $2\times2$ test of writer format and read context is in Section~\ref{sec:followup}: the read context has no effect for either format.

\textbf{H3 (measurement artifact) is mostly rejected.} Two parts stay: the task composition, and the smaller gap with mean pooling in three HumanEval comparisons (Section 5.1).
The control also corrects H2: the instruct weights alone do not lose the signal. The loss comes when they write in chat format.

\begin{figure}[t]
\centering
\includegraphics[width=0.95\linewidth]{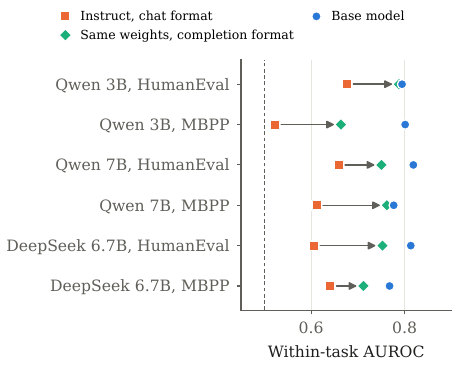}
\caption{The format control for three pairs (same numbers as Table~\ref{tab:format}). The arrow goes from the instruct model in chat format to the same weights in completion format;
the circle is the base model. In all six comparisons completion format moves toward the base model.}
\label{fig:format}
\end{figure}

\paragraph{Replication on two more pairs.}
The format control above is for one model, so we repeated it for DeepSeek-Coder 6.7B and Qwen2.5-Coder 3B, with rules fixed in advance (Table~\ref{tab:format}).
The format \emph{closes} the gap if the paired difference between base and completion format does not pass the rule of Eq.~\ref{eq:rule-gap}
and the paired difference between completion and chat format does pass it.
The direction is the same in all \fmtNHigher{} comparisons: the completion-format AUROC is above the chat-format AUROC (Figure~\ref{fig:format}).
The gap to the base model passes the rule in only \fmtNGapToBase{} of 6 (Qwen 3B on MBPP, where completion format gets back approximately half of the loss).
But the paired gain over chat format passes the rule in only \fmtNGain{} of 6, because few tasks are mixed in the two formats.
By the rule, the format closes the gap in \fmtNCloses{} comparisons, does not close it in \fmtNNotCloses, and \fmtNInconclusive{} are inconclusive.
DeepSeek replicates the Qwen 7B result and Qwen 3B does not replicate it fully.
The completion format also changes the tasks: the pass rate falls and the number of mixed tasks rises to nearly the level of the base model.

\begin{table*}[t]
\centering\footnotesize
\setlength{\tabcolsep}{4pt}
\resizebox{\ifdim\width>\linewidth\linewidth\else\width\fi}{!}{\begin{tabular}{ll rrr lll l}
\toprule
 & & \multicolumn{3}{c}{Within-task AUROC} & \multicolumn{3}{c}{Paired difference on shared mixed tasks} & \\
\cmidrule(lr){3-5}\cmidrule(lr){6-8}
Pair & Data & Base & Instr., chat & Instr., completion & Base $-$ chat & Base $-$ completion & Completion $-$ chat & Rule \\
\midrule
Qwen 3B & HumanEval & 0.79 {\scriptsize(103)} & 0.68 {\scriptsize(64)} & 0.79 {\scriptsize(105)} & +0.10 {\scriptsize[$-$0.01,\,+0.22]} {\scriptsize(43)} & $-$0.01 {\scriptsize[$-$0.07,\,+0.05]} {\scriptsize(77)} & +0.02 {\scriptsize[$-$0.07,\,+0.10]} {\scriptsize(54)} & inconclusive \\
Qwen 3B & MBPP & 0.80 {\scriptsize(148)} & 0.52 {\scriptsize(85)} & 0.66 {\scriptsize(117)} & +0.25 {\scriptsize[+0.15,\,+0.34]} {\scriptsize(71)} & +0.11 {\scriptsize[+0.04,\,+0.17]} {\scriptsize(97)} & +0.08 {\scriptsize[$-$0.01,\,+0.17]} {\scriptsize(67)} & does not close \\
Qwen 7B & HumanEval & 0.82 {\scriptsize(120)} & 0.66 {\scriptsize(37)} & 0.75 {\scriptsize(92)} & +0.17 {\scriptsize[+0.03,\,+0.32]} {\scriptsize(31)} & +0.06 {\scriptsize[$-$0.01,\,+0.14]} {\scriptsize(77)} & +0.04 {\scriptsize[$-$0.12,\,+0.19]} {\scriptsize(32)} & inconclusive \\
Qwen 7B & MBPP & 0.78 {\scriptsize(153)} & 0.61 {\scriptsize(48)} & 0.76 {\scriptsize(118)} & +0.09 {\scriptsize[$-$0.02,\,+0.20]} {\scriptsize(42)} & $-$0.01 {\scriptsize[$-$0.07,\,+0.06]} {\scriptsize(100)} & +0.19 {\scriptsize[+0.09,\,+0.31]} {\scriptsize(42)} & closes \\
DeepSeek 6.7B & HumanEval & 0.81 {\scriptsize(115)} & 0.61 {\scriptsize(58)} & 0.75 {\scriptsize(102)} & +0.14 {\scriptsize[+0.03,\,+0.25]} {\scriptsize(45)} & +0.04 {\scriptsize[$-$0.04,\,+0.11]} {\scriptsize(82)} & +0.13 {\scriptsize[+0.03,\,+0.22]} {\scriptsize(54)} & closes \\
DeepSeek 6.7B & MBPP & 0.77 {\scriptsize(170)} & 0.64 {\scriptsize(77)} & 0.71 {\scriptsize(112)} & +0.06 {\scriptsize[$-$0.04,\,+0.15]} {\scriptsize(69)} & +0.01 {\scriptsize[$-$0.05,\,+0.07]} {\scriptsize(98)} & +0.10 {\scriptsize[0.00,\,+0.19]} {\scriptsize(63)} & inconclusive \\
\bottomrule
\end{tabular}
}
\caption{The format control for three pairs. Within-task AUROC (mixed tasks in parentheses) for the base model, the instruct model in chat format,
and the same instruct weights in completion format; paired differences with 95\% intervals on the tasks that are mixed in the two runs (number in parentheses).
\emph{Rule}: the verdict fixed in advance.}
\label{tab:format}
\end{table*}

\paragraph{Which part of the chat format?}
The chat format changes several things at once: the template tokens around the message, an instruction in words, and the fact that the model must write the complete function and not continue a given header.
For Qwen2.5-Coder 7B we generated attempts in formats between the two ends, each without one of these parts (Table~\ref{tab:halfway}), with a rule fixed in advance.
The two main formats are a chat request in which the reply is prefilled with the function header, and a plain text without template tokens in which a comment asks for the complete function.
Writing the complete function is not the cause: the prefilled chat does not bring the signal back (\hwPrefill{} against \hwChat{} in chat format, \hwPrefillMinusChat{} on shared tasks),
and it stays clearly under completion format (\hwPrefillToCompletion, which passes the rule).
A chat template alone, with no instruction, is as low as the full chat format (\hwBare).
The evidence thus points to the template tokens, but the rule does not confirm it: the plain text with an instruction (\hwScratch) is not clearly above chat format on shared tasks (\hwScratchMinusChat).
By the rule the result is ``\hwVerdict''. No single part of the chat format carries the whole effect, and the tests have only 61 to 100 shared mixed tasks.

\begin{table*}[t]
\centering\footnotesize
\setlength{\tabcolsep}{4pt}
\resizebox{\ifdim\width>\linewidth\linewidth\else\width\fi}{!}{\begin{tabular}{l ccc r ll}
\toprule
Format of the writer & Chat tags & Instruction & Writes the header & AUROC (mixed) & Minus chat & Completion minus it \\
\midrule
Chat format (reference) & yes & yes & yes & 0.63 (85) &  & \textbf{+0.13} {\scriptsize[+0.04,\,+0.22]} \\
Chat, function header prefilled & yes & yes & no & 0.65 (83) & +0.02 {\scriptsize[$-$0.07,\,+0.10]} & \textbf{+0.10} {\scriptsize[+0.02,\,+0.19]} \\
Plain text, instruction as a comment, writes all & no & yes & yes & 0.67 (125) & $-$0.01 {\scriptsize[$-$0.11,\,+0.10]} & +0.03 {\scriptsize[$-$0.04,\,+0.11]} \\
\midrule
Chat template only, continues the task prompt & yes & no & no & 0.63 (112) & +0.02 {\scriptsize[$-$0.07,\,+0.12]} & \textbf{+0.14} {\scriptsize[+0.08,\,+0.21]} \\
Plain text, no instruction, writes all & no & no & yes & 0.71 (161) & +0.02 {\scriptsize[$-$0.09,\,+0.12]} & +0.03 {\scriptsize[$-$0.04,\,+0.09]} \\
Plain text, instruction as a comment, continues & no & yes & no & 0.68 (120) & \textbf{+0.13} {\scriptsize[+0.04,\,+0.22]} & +0.05 {\scriptsize[$-$0.02,\,+0.12]} \\
Chat, asked for no code fence & yes & yes & yes & 0.69 (108) & +0.03 {\scriptsize[$-$0.05,\,+0.12]} & +0.06 {\scriptsize[$-$0.03,\,+0.15]} \\
Completion format (reference) & no & no & no & 0.76 (210) & \textbf{+0.13} {\scriptsize[+0.04,\,+0.22]} &  \\
\bottomrule
\end{tabular}
}
\caption{Formats between chat and completion for the Qwen2.5-Coder 7B instruct weights (HumanEval and MBPP pooled, the instruct model reads its own attempts; mixed tasks in parentheses).
Differences are paired on the tasks that are mixed in the two runs, with 95\% task-bootstrap intervals; bold passes the rule. The first two formats decide the rule; the others are additional.
With the request for no code fence the model still wrote a fence in most attempts.}
\label{tab:halfway}
\end{table*}

\subsection{Readers from outside the pair}
\label{sec:third}
In the cross-reading test the reader is always one of the two models of the pair. Are chat-format failures hard for any reader?
We first let Qwen2.5-Coder 14B (instruct and base) read the stored attempts of the three pairs with 7B-class models (Table~\ref{tab:third}), with rules fixed in advance.
The answer depends on the writer. For the Qwen 7B pair the chat-format failures stay hard for the 14B instruct reader
(\thirdinstof{q7b-he} and \thirdinstof{q7b-mbpp}, against \thirdbaseof{q7b-he} and \thirdbaseof{q7b-mbpp} on the base-written programs).
For CodeLlama they are not hard (\thirdinstof{cl7-he} and \thirdinstof{cl7-mbpp}), and DeepSeek is between the two (\thirdinstof{ds67-he} and \thirdinstof{ds67-mbpp}).
By the rule this first result is \thirdVerdict.

This reader is a Qwen model, and the writer whose failures it cannot find is a Qwen model too. The failures could thus be a blind spot of one model family.
We tested this with two strong readers from other families, StarCoder2 15B \citep{lozhkov2024starcoder2} and CodeLlama 13B, and with the three 7B-class instruct models as readers of each other (Table~\ref{tab:readers}).
\textbf{The blind spot of a family is not supported.} None of the five other readers finds the chat-format failures of Qwen 7B: they get \rdQwenChatMin{} to \rdQwenChatMax{} on them,
where the writer itself gets \rdQwenOwn, and \rdQwenBaseMin{} to \rdQwenBaseMax{} on the base-written programs of the same pair.
All \rdCodeLlamaN{} other readers find the chat-format failures of CodeLlama, also the reader of its own family.
The failures of DeepSeek are found by the two Qwen readers only (\rdDeepSeekNRescue{} of \rdDeepSeekN).
Whether a second reader helps depends on the writer and not on the family of the reader. By the rule fixed in advance the result is ``\rdVerdict'' for the two strong outside readers.

Two points follow. First, a stronger reader reads all programs better: the 14B reader gets \thirdBaseMin{} to \thirdBaseMax{} on base-written programs,
where the pair models get \thirdPartnerBaseMin{} to \thirdPartnerBaseMax. Second, where another reader ``rescues'' the failures of CodeLlama, the reason is on the side of CodeLlama:
its instruct model is a weak reader of its own programs, and its chat-format programs are as easy to read as its base-written ones.
For Qwen 7B and DeepSeek the statement ``the writer, not the reader'' holds for every reader that we tried, up to 15B parameters.

\begin{table*}[t]
\centering\footnotesize
\setlength{\tabcolsep}{4pt}
\resizebox{\ifdim\width>\linewidth\linewidth\else\width\fi}{!}{\begin{tabular}{ll rrrr rrlr lc}
\toprule
 & & \multicolumn{4}{c}{Base-written programs, reader:} & \multicolumn{4}{c}{Instruct-written (chat) programs, reader:} & 14B instr.\ $-$ & \\
\cmidrule(lr){3-6}\cmidrule(lr){7-10}
Writer pair & Data & Base & Instr. & 14B instr. & 14B base & Base & Instr. & 14B instr. & 14B base & own instr.\ reader & Rescues \\
\midrule
Qwen 7B & HumanEval & 0.82 & 0.88 & 0.92 & 0.86 & 0.64 & 0.66 & 0.73 {\scriptsize[0.61,\,0.84]} & 0.60 & +0.07 {\scriptsize[$-$0.06,\,+0.19]} & no \\
Qwen 7B & MBPP & 0.78 & 0.77 & 0.83 & 0.82 & 0.55 & 0.61 & 0.58 {\scriptsize[0.47,\,0.69]} & 0.63 & $-$0.03 {\scriptsize[$-$0.12,\,+0.06]} & no \\
DeepSeek 6.7B & HumanEval & 0.81 & 0.86 & 0.92 & 0.89 & 0.58 & 0.61 & 0.84 {\scriptsize[0.77,\,0.89]} & 0.77 & +0.23 {\scriptsize[+0.14,\,+0.33]} & yes \\
DeepSeek 6.7B & MBPP & 0.77 & 0.79 & 0.84 & 0.83 & 0.62 & 0.64 & 0.69 {\scriptsize[0.61,\,0.76]} & 0.72 & +0.05 {\scriptsize[$-$0.04,\,+0.14]} & no \\
CodeLlama 7B & HumanEval & 0.73 & 0.74 & 0.91 & 0.88 & 0.64 & 0.62 & 0.90 {\scriptsize[0.85,\,0.95]} & 0.89 & +0.29 {\scriptsize[+0.19,\,+0.39]} & yes \\
CodeLlama 7B & MBPP & 0.69 & 0.68 & 0.82 & 0.83 & 0.69 & 0.68 & 0.80 {\scriptsize[0.74,\,0.86]} & 0.80 & +0.12 {\scriptsize[+0.04,\,+0.19]} & yes \\
\bottomrule
\end{tabular}
}
\caption{A third reader. Within-task AUROC of four readers on the attempts of each writer (logistic probe, $\delta=0.75$): the two models of the pair,
and Qwen2.5-Coder 14B instruct and base. Second-last column: paired difference between the 14B instruct reader and the instruct model of the pair on the
instruct-written programs. \emph{Rescues}: this difference passes the rule of Eq.~\ref{eq:rule-gap}.}
\label{tab:third}
\end{table*}

\begin{table*}[t]
\centering\footnotesize
\setlength{\tabcolsep}{4pt}
\resizebox{\ifdim\width>\linewidth\linewidth\else\width\fi}{!}{\begin{tabular}{l cl cl cl}
\toprule
 & \multicolumn{2}{c}{Writer: Qwen 7B} & \multicolumn{2}{c}{Writer: DeepSeek 6.7B} & \multicolumn{2}{c}{Writer: CodeLlama 7B} \\
\cmidrule(lr){2-3}\cmidrule(lr){4-5}\cmidrule(lr){6-7}
Reader & Base / chat & Minus own reader & Base / chat & Minus own reader & Base / chat & Minus own reader \\
\midrule
Qwen 14B & 0.87 / 0.64 & +0.01 {\scriptsize[$-$0.07,\,+0.09]} & 0.87 / 0.75 & \textbf{+0.13} {\scriptsize[+0.06,\,+0.20]} & 0.86 / 0.84 & \textbf{+0.19} {\scriptsize[+0.13,\,+0.25]} \\
StarCoder2 15B & 0.79 / 0.56 & $-$0.07 {\scriptsize[$-$0.16,\,+0.03]} & 0.82 / 0.61 & $-$0.02 {\scriptsize[$-$0.08,\,+0.05]} & 0.80 / 0.77 & \textbf{+0.12} {\scriptsize[+0.06,\,+0.18]} \\
CodeLlama 13B & 0.77 / 0.64 & +0.01 {\scriptsize[$-$0.08,\,+0.10]} & 0.77 / 0.63 & 0.00 {\scriptsize[$-$0.07,\,+0.07]} & 0.77 / 0.72 & \textbf{+0.07} {\scriptsize[+0.01,\,+0.12]} \\
\midrule
Qwen 7B & 0.82 / 0.63 & \emph{own} & 0.83 / 0.70 & \textbf{+0.07} {\scriptsize[0.00,\,+0.14]} & 0.83 / 0.80 & \textbf{+0.14} {\scriptsize[+0.08,\,+0.21]} \\
DeepSeek 6.7B & 0.80 / 0.61 & $-$0.03 {\scriptsize[$-$0.13,\,+0.07]} & 0.82 / 0.63 & \emph{own} & 0.79 / 0.78 & \textbf{+0.13} {\scriptsize[+0.07,\,+0.19]} \\
CodeLlama 7B & 0.75 / 0.51 & $-$0.12 {\scriptsize[$-$0.21,\,$-$0.03]} & 0.74 / 0.57 & $-$0.05 {\scriptsize[$-$0.12,\,+0.01]} & 0.70 / 0.66 & \emph{own} \\
\bottomrule
\end{tabular}
}
\caption{Six readers on the attempts of three writers (HumanEval and MBPP pooled, logistic probe, $\delta=0.75$). \emph{Base / chat}: within-task AUROC of the reader on the base-written and on the chat-format programs of the writer pair.
\emph{Minus own reader}: paired difference to the instruct model of the pair on the chat-format programs, with 95\% task-bootstrap intervals; bold passes the rule (the reader ``rescues'' the failures).
Upper part: stronger readers. Lower part: instruct models of the same size class.}
\label{tab:readers}
\end{table*}

\subsection{How failures written in chat format differ}
\label{sec:profile}

\begin{figure*}[t]
\centering
\includegraphics[width=0.9\linewidth]{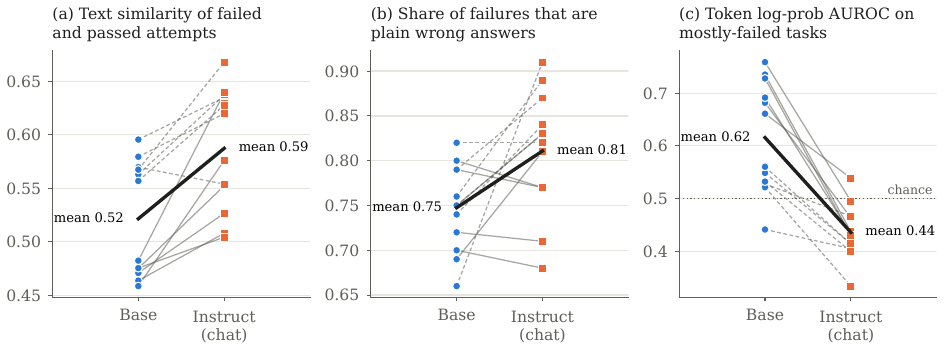}
\caption{Failure profile for the 12 comparisons (solid lines: HumanEval; dashed lines: MBPP; thick line: mean).
(a)~Failed attempts of an instruct model are more like its passed attempts.
(b)~More of its failures are plain wrong answers (a failed assertion, no crash).
(c)~On tasks that a model mostly fails, the token probability of the instruct model ranks attempts at or below chance.}
\label{fig:failures}
\end{figure*}

Figure~\ref{fig:failures} compares the failures of the two writers.
(a)~The fail--pass text similarity is higher for the instruct model in \nSimHigher{} of 12 comparisons
(\simInstMin{} to \simInstMax, against \simBaseMin{} to \simBaseMax{} for base models).
A failing instruct program is a small change of a passing one.
(b)~The share of plain wrong answers among the failures is higher for most instruct models, for example
\assertof{q7b-inst-he} and \assertof{q7b-inst-mbpp} for Qwen 7B instruct against \assertof{q7b-base-he} and \assertof{q7b-base-mbpp} for its base model.
Fewer instruct failures are undefined names or broken syntax.
(c)~On mostly-failed tasks the token log-probability of the instruct model has a within-task AUROC of \lpMostlyFailInstMin{} to \lpMostlyFailInstMax{}
in the 12 instruct runs (base: \lpMostlyFailBaseMin{} to \lpMostlyFailBaseMax). A value below 0.5 means that the model gives its
wrong attempts a \emph{higher} probability than its rare correct attempt.

These three observations show that the failures differ, which is the general form of H2.
They also look like its specific form (few careless slips; failures that are consistent and confident),
and Appendix~\ref{app:example} shows one task where all failed instruct attempts are the same wrong idea.
But this evidence is indirect, so we tested the specific form and two other explanations directly (Appendices~\ref{app:taxonomy}, \ref{app:distance}, \ref{app:partial}, \ref{app:consensus}, \ref{app:strict} and~\ref{app:surprise}).

\paragraph{Direct test 1: labelled failures.}
We sampled \taxItems{} failed attempts: \taxPerGroup{} from base models, \taxPerGroup{} from instruct models in chat format (the two groups spread over
the six families and two benchmarks), and \taxPerGroup{} from Qwen 7B instruct in completion format.
An LLM assistant, not a human expert, labelled each attempt as a \emph{slip} (right approach, local error), a \emph{misconception}
(clean code for a wrong rule) or \emph{other}. It saw the normalised program, the tests and the error, and not the writer.
The rubric and the decision rule were fixed before the sample was drawn.
The share of misconceptions is \taxMiscChat{} for chat-format instruct failures and \taxMiscBase{} for base failures:
a difference of \taxMiscDiff{} (Fisher exact test, $p=\taxFisherP$). By the rule fixed in advance the result is \taxVerdict.
The completion-format group is the same as the base group. \textbf{The labels do not support the slip-against-misconception description.}
The sample can only detect a large difference (the interval is $\pm0.20$), and on tasks that are mixed the difference has the
predicted sign (\taxMixedDiff), so the description is not rejected either.
One unplanned observation: more chat-format failures got the label \emph{other} (\taxOtherChat{} against \taxOtherBase).
These are programs that follow the prompt, but the tests want a convention that the prompt does not state.

\paragraph{Direct test 2: repetition.}
If the instruct model has consistent wrong ideas, its failed attempts of one task must repeat each other.
They do: two failed attempts of the same task are identical programs with a probability of \repIdentFailedInst{} for instruct models
and \repIdentFailedBase{} for base models (higher in \repIdentFailedN{} of 12 comparisons).
But passed attempts repeat still more (\repIdentPassedInst{} against \repIdentPassedBase), and the increase is not larger for failures
than for passes (difference of the two increases: \repIdentDiffInDiff).
Chat-format output is less diverse in general, as others found \citep{chon2024functional}; the failures are not a special case.
The format control agrees: for the Qwen 7B instruct weights the value for failed attempts is \repidentof{q7b-inst-he} and \repidentof{q7b-inst-mbpp}
in chat format and \repidentof{q7b-inst-he-completion} and \repidentof{q7b-inst-mbpp-completion} in completion format (base: \repidentof{q7b-base-he} and \repidentof{q7b-base-mbpp}).

\paragraph{Direct test 3: distance to a passing attempt.}
A simple explanation would be that a chat-format failure is a very small edit of a passing attempt, and that such small edits are
hard to detect for all writers. We measured the token edit distance from each failed attempt to the nearest passing attempt of its task
(Appendix~\ref{app:distance}). The first part holds in a weak form: on average, instruct failures are \distTokens{} tokens nearer to a pass than base failures
(nearer in \distTokensN{} of 12 comparisons). But they are not tiny edits. The median distance is \distInstMedMin{} to \distInstMedMax{} tokens for the
instruct runs and \distBaseMedMin{} to \distBaseMedMax{} for the base runs.
The second part does not hold. Among failures that are 1 to 3 tokens from a pass, the base models are still at \distSmallBase{} and the instruct
models at \distSmallInst; among failures that are 16 or more tokens from every pass, the gap is as large as before (\distLargeBase{} against \distLargeInst).
In a linear regression over all pairs of one failed and one passed attempt (outcome: the probe ranks the pair correctly;
predictors: writer and benchmark), the coefficient of the writer falls by only \distShrink\% when the distance is added.
\textbf{Distance to a pass does not explain the gap.}

\paragraph{Direct test 4: near misses.}
A failed attempt can fail all tests of its task or only one. We ran each attempt against each test assertion separately (Appendix~\ref{app:partial}).
Chat-format failures are more nearly right: they pass a larger share of the assertions than base failures in \partN{} of 12 comparisons
(mean difference \partDiff; for example \partInstHE{} against \partBaseHE{} on HumanEval).
Near misses are also harder to detect for the two kinds of writer. But the gap is the same inside each group:
among failures that pass no assertion, the base models are at \partZeroBase{} and the instruct models at \partZeroInst;
among failures that pass more than half, \partHighBase{} and \partHighInst.
The different mix of near misses explains \partExplained\% of the gap. \textbf{Near misses do not explain the gap.}

\paragraph{Direct test 5: consensus errors.}
\citet{tan2025consistent} show that errors which a model repeats are hard for every detector. A simple form of this idea could explain our gap:
the probe may detect an attempt that differs from what the model usually writes for the task, and in chat format the usual program may be the wrong one.
We grouped the attempts of a task by their text (two attempts within 3 tokens are one group; no test result is used) and fixed the rules in advance (Appendix~\ref{app:consensus}).
The first part holds. A failed attempt belongs to the largest group of its task more often in chat format (\consFailInst{} against \consFailBase{} of the failed attempts, higher in \consNPremise{} of 12 comparisons),
and completion format brings the value back (\consFailCompl).
The second part does not hold. The probe finds failures in the largest group as well as failures that are alone in their task, for base models (\consConsensusBase{} and \consIdiosyncraticBase) and for instruct models (\consConsensusInst{} and \consIdiosyncraticInst).
The gap is inside each group, and the different mix explains \consExplained\% of it.
The idea does describe the token probability: for instruct models it reaches \consLpIdioInst{} on failures that are alone and \consLpConsInst{} on failures in the largest group.
\textbf{Consensus errors do not explain the gap.} A failed attempt that no other attempt of its task resembles is still hard to detect when the chat format wrote it.

\paragraph{Direct test 6: light and unfair tests.}
The tests of HumanEval and MBPP are light, so some programs with the label ``pass'' are wrong, and some failures break a rule that the task text never states.
No probe can predict such a rule. If these cases are more common among chat-format programs, the gap could be an effect of the labels.
We graded the saved programs again with the stricter tests of HumanEval+ and MBPP+ \citep{liu2023evalplus} (Appendix~\ref{app:strict}); the rule was fixed in advance.
The labels do change: \strictHiddenBase\% of the base-written and \strictHiddenInst\% of the instruct-written programs that passed the original tests fail the stricter ones.
The noise is thus larger on the base side, in \strictHiddenNBase{} of 12 comparisons.
The gap does not change. On the same tasks and with the same probe scores it is \strictGapOld{} with the original labels and \strictGapPlus{} with the stricter labels,
and it passes the rule in \strictNPlus{} of 12 comparisons (\strictNOld{} before). A probe trained again on the stricter labels gives \strictGapPlusRefit.
\textbf{Light tests do not explain the gap} (\strictExplained\% explained).
One observation is left open. The \strictOtherN{} labelled failures that follow the task text but fail the test get a low risk score (\strictOtherRisk{} against \strictRestRisk{} for the other labelled failures), as expected.
But most of them are in tasks that the model never solves, which do not enter the within-task AUROC, and an automatic search for such cases in all runs was not reliable enough to decide the question.

\paragraph{Direct test 7: surprise of the reader.}
The probe may fire when a program leaves the path that the reader expects, and chat-format failures may stay on this path.
We computed the surprisal of the reader for each token of the program and used the largest value in a program as a score for failure (Appendix~\ref{app:surprise}).
The first part holds. For base-written programs this score has a within-task AUROC of \surpMaxBase; for chat-format programs it is at chance (\surpMaxInst).
The difference passes the rule in \surpSepN{} of 12 comparisons. But the probe is not this score.
When we remove from the probe score all that four surprisal statistics predict, the gap falls from \surpGap{} to \surpGapResid.
\textbf{Surprisal explains about a quarter of the gap} (\surpShare\%; verdict of the rule fixed in advance: ``\surpVerdict'').
It is the only one of our tests that explains a clear part of it.

\paragraph{Direct test 8: the signal at the line of the bug.}
The last token may be the wrong place to look: the reader may notice the bug on the line where it is written and lose it before the end of a tidy chat-format program.
For each failed attempt we took its nearest passing attempt, found the first line where the two programs differ, and read both programs at the end of this line.
Up to this line the two programs are identical, so the position does not show the label.
The result is the opposite of the idea. For chat-format programs the probe is as weak at the bug line as at the last token (\lineBugChat{} and \lineLastChat).
For base-written programs it is weaker at the bug line than at the last token (\lineBugBase{} and \lineLastBase), and the same holds for the instruct model in completion format (\lineBugCompletion{} and \lineLastCompletion).
\textbf{Nothing fades out in chat format; in the other two cases the signal grows between the bug and the end of the program, and in chat format it does not.}
The gap is \lineGapBug{} at the bug line and \lineGapLast{} at the last token, so more than half of it appears after the bug is written.

\begin{figure*}[t]
\centering
\includegraphics[width=\textwidth]{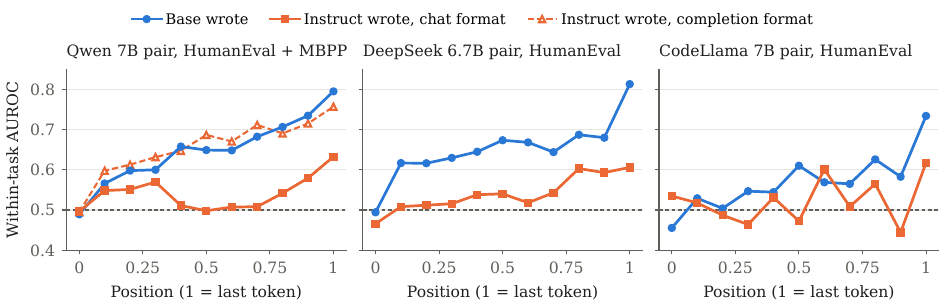}
\caption{Within-task AUROC of a probe trained at each position of the program (own reader, $\delta=0.75$). Position 0 is the last token of the function header, where all attempts of a task are the same text.
In base-written programs and in completion format the signal builds up along the program; in chat format it does not.}
\label{fig:timeline}
\end{figure*}

A second look does not need the bug line. We trained a probe at each of eleven positions of the program, from the function header to the last token (Figure~\ref{fig:timeline}).
For base-written programs and for the instruct model in completion format the AUROC rises along the program. For chat-format programs it stays near chance until the last tenth of the program.
For the Qwen 7B pair the two curves are at \tlQwenBaseMid{} and \tlQwenChatMid{} after 40\% of the program, and at \tlQwenBaseLast{} and \tlQwenChatLast{} at the end.
The last token is the best position for chat-format programs (best earlier position minus last token: \tlQwenFChat), so the smaller gap with mean pooling in Section~\ref{sec:gap} is not a signal in the middle of the program that the last token loses.
The verdict of the rule is ``\tlVerdict''.

In summary, six of the eight tests explain almost none of the gap, surprisal explains about a quarter, and the position of the read-out shows where the difference appears.
In chat format the model writes a small number of very similar programs for a task, right or wrong, and its failed attempts do not surprise a reader and do not leave more evidence in the hidden state as the program goes on.
We do not claim that these failures are misconceptions, and neither their nearness to a passing program nor their nearness to passing the tests is the reason.
Which part of the chat format produces such programs is an open question (Section~\ref{sec:format}).

\subsection{The probe reads the bug, not the style}
\label{sec:style}
One more explanation would change the meaning of the whole comparison.
Perhaps the probe does not detect wrong programs at all. Perhaps it detects awkward code, and awkward code is often wrong in base models,
while chat-format code is always tidy. We tested this with an intervention (Appendix~\ref{app:style}).
We took \styleN{} failed attempts of the Qwen 7B base model that the probe gives a high risk, and for each one we wrote three more programs:
a \emph{clean failing} version (tidy, idiomatic code with exactly the same bug), a \emph{clean fixed} version (the same clean code with the bug repaired),
and a clean rewrite of a passing attempt of the same task as a control. An LLM assistant wrote the rewrites.
Each clean failing version passes and fails the same test assertions as its original, with the same errors and the same return values.
The rule was fixed in advance.

The clean rewrite does not lower the risk score. On the logit scale the score of the failing program changes by \styleChangeFail{},
and the score of the passing control changes by \styleChangeControl.
The clean failing version gets a higher risk than its clean fixed version in \styleBugOnly{} of the items; these two programs differ only by the bug.
For the original failing and passing attempts this value is \styleOrig. The clean fixed version is not separated from the clean control (\styleFixedVsControl).
The instruct model as reader gives the same result (\styleBugOnlyInst).
By the rule fixed in advance, the fluency explanation is \styleVerdict.
\textbf{For base-written programs the probe follows the bug and not the surface style.}
This makes the main result harder to explain, not easier: the reader can detect a bug in clean code, but not the failures that the chat format produces.

\subsection{Follow-up tests}
\label{sec:followup}
\begin{figure*}[t]
\centering
\includegraphics[width=\textwidth]{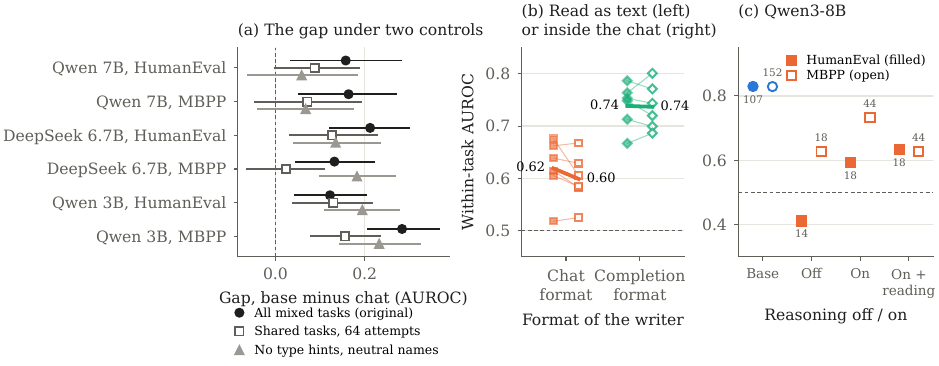}
\caption{The follow-up tests. (a) Gap base minus chat with 95\% task-bootstrap intervals: on all mixed tasks (the original measure), on tasks shared by both models with 64 chat attempts per task, and on neutral text.
(b) Within-task AUROC of the instruct model on its chat-format and completion-format programs, read as standard text (left end) or inside the chat request (right end); thin lines are the six comparisons, thick lines their mean.
(c) Qwen3-8B: base model, and chat model with reasoning off, on, and on with the reasoning read together with the code; small numbers are the mixed tasks.}
\label{fig:followup}
\end{figure*}
After the main analysis, we ran four tests for questions that the design above leaves open (Figure~\ref{fig:followup}, Appendix~\ref{app:followup}). The rules were fixed in a configuration file before the runs.

\paragraph{More attempts per task.}
An instruct model has few mixed tasks, so the gap on shared tasks has wide intervals. The chat models of three pairs wrote 64 attempts per task instead of 16, which raises the shared mixed tasks from \qtwoSharedSixteenMin{}--\qtwoSharedSixteenMax{} to \qtwoSharedMin{}--\qtwoSharedMax{} per comparison (Table~\ref{tab:a17shared}).
On these tasks the base model is ahead in \qtwoNPositive{} of \qtwoN{} comparisons, by \qtwoMean{} on average (\qtwoMeanSixteen{} with 16 attempts, \qfiveOrig{} on all mixed tasks), and the difference passes the rule in \qtwoNPass{} of \qtwoN.
By the rule the result is ``\qtwoVerdict'': the gap is not only task selection (that would need at most one pass and a mean under 0.05), but about half of it is.

\paragraph{Read context, in a full $2\times2$.}
The instruct model read both its chat-format and its completion-format programs in two ways: in the standard text, and inside the chat request as its own reply, with the same cleaned code (Table~\ref{tab:a17readctx}).
The read context changes the AUROC by \qthreeRmin{} to \qthreeRmax{} and passes in none of the 12 comparisons (means \qthreeCS{} and \qthreeCW{} for chat-format, \qthreePS{} and \qthreePW{} for completion-format programs).
The gain of completion format is the same in both read contexts (\qthreeFstd{} and \qthreeFwrap). By the rule: ``\qthreeVerdict''.

\paragraph{Neutral text.}
The standard text already removes comments and docstrings, but type hints and variable names remain. We removed all type hints and renamed every local name to \texttt{v0}, \texttt{v1}, \dots{} in order of appearance, and repeated the cross-reading test (Table~\ref{tab:a17neutral}).
The mean gap goes from \qfiveOrig{} to \qfiveNeutral{} and passes in \qfiveNPass{} of 6. The instruct model still reads base-written programs well (\qfiveIBHigh{} of 6), and the base model still reads instruct-written programs badly (\qfiveBILow{} of 6).
By the rule: ``\qfiveVerdict''. The exception is Qwen 7B, whose gap falls to \qfiveQsevenHE{} and \qfiveQsevenMBPP.

\paragraph{Reasoning before the code.}
Qwen3-8B can write its answer directly or reason first, with the same weights; we compared both modes with Qwen3-8B-Base (Table~\ref{tab:a17qwen3}).
The main result repeats in this newer family: the base model gets \qsixBaseHE{} on HumanEval and \qsixBaseMBPP{} on MBPP, the chat model without reasoning \qsixNoHE{} and \qsixNoMBPP.
The gap passes the rule on HumanEval (\qsixGnoHE) and is of similar size but not clear on MBPP (\qsixGnoMBPP).
The chat model reads base-written programs well (\qsixChatReadsBaseHE{} and \qsixChatReadsBaseMBPP), and the base model reads chat-written programs badly (\qsixBaseReadsNoHE{} and \qsixBaseReadsNoMBPP).
With reasoning, the AUROC on the code is \qsixThinkHE{} and \qsixThinkMBPP{}, and reading the reasoning together with the code gives \qsixNativeHE{} and \qsixNativeMBPP.
None of the effects of reasoning is clear: the chat model passes \qsixPassNoHE{} and \qsixPassNoMBPP{} of its attempts, so only \qsixNoNHE{} to \qsixThinkNMBPP{} tasks are mixed, and the intervals span more than $\pm0.2$.
By the rule there is ``\qsixVerdictHE'' on either dataset. A fair test of reasoning needs harder tasks.

\subsection{What the gap costs a verifier}
\label{sec:cost}
A difference in AUROC is abstract, so we measured what it costs in the two ways a probe is used in practice (Appendix~\ref{app:cost}).
The analysis uses the saved out-of-fold scores; nothing is trained again. The rules were fixed before the analysis.

\begin{figure}[t]
\centering
\includegraphics[width=0.95\linewidth]{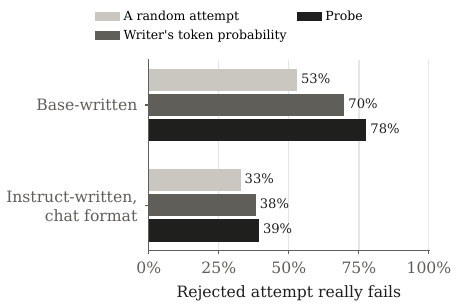}
\caption{Rejection: the share of the attempts rejected as the worst of their task that really fail (means over the 12 comparisons). On chat-format programs the probe is barely above a random pick and equal to the writer's token probability.}
\label{fig:cost}
\end{figure}

\paragraph{Rejection.}
The probe rejects the attempt with the highest risk in each task. For base-written programs \costPrecBase{} of the rejected attempts really fail,
against a failure rate of \costFailBase. For chat-format instruct programs the values are \costPrecInst{} and \costFailInst:
the rejected attempt is not much more likely to be wrong than a random attempt (Figure~\ref{fig:cost}).
We normalise by the best and the worst possible rejector. The difference between base and instruct is \costRcDiff{} on average (\costRcDiffCI),
and it passes the rule in \costNRcPass{} of \costN{} comparisons. By the rule fixed in advance, this is a \costRcVerdict.

\paragraph{Selection.}
The probe picks the attempt with the lowest risk among the 16 attempts of a task.
Over a random attempt this gains \costGainBase{} points of pass rate for base models and \costGainInst{} points for instruct models.
Instruct models have less room for a gain, so we report the \emph{headroom captured}: the gain as a share of the gain of an oracle that picks a passing attempt when one exists.
It is \costHcBase{} for base and \costHcInst{} for instruct, a difference of \costHcDiff{} (\costHcDiffCI), and base is higher in \costNBasePositive{} of \costN.
But in single comparisons the intervals are wide, because instruct runs have few mixed tasks:
the difference passes the rule in \costNPass{} of \costN, and the verdict of the rule is ``\costVerdict''.
We therefore claim the cost for selection only for the mean over the comparisons, and we note that this mean was computed after the rule gave its verdict.

\paragraph{Against free baselines.}
A probe needs hidden states and training, so it should beat scorers that cost nothing. We compared it with the token probability of the writer (the mean log-probability of the attempt)
and with the length of the program, in the same two uses (Table~\ref{tab:baselines}). This comparison was added after the first results; its rule was fixed before the baseline values were computed.
For base-written programs the probe is clearly better than the token probability (headroom captured \costHcBase{} against \blHcTokBase, a difference of \blDiffBase, which passes the rule in \blDiffBaseN{} of 12 comparisons).
The length is not a useful scorer (\blHcLenBase).
\textbf{For chat-format programs the probe is not better than the token probability}: \costHcInst{} against \blHcTokInst, a difference of \blDiffInst{} (\blDiffInstCI), which passes in \blDiffInstN{} of 12.
The loss in selection is specific to the probe; the token probability captures the same share of the headroom for both kinds of program.
The average of the two ranks is the best scorer for chat-format programs (\blHcComboInst), but it is not clearly above the token probability alone.
For a chat-format writer, a hidden-state probe as we train it thus adds little to a signal that is already free.

\begin{table}[t]
\centering\footnotesize
\resizebox{\columnwidth}{!}{\begin{tabular}{l lr lr}
\toprule
 & \multicolumn{2}{c}{Base-written} & \multicolumn{2}{c}{Instruct, chat format} \\
\cmidrule(lr){2-3}\cmidrule(lr){4-5}
Scorer & Headroom captured & Reject prec. & Headroom captured & Reject prec. \\
\midrule
Probe & 0.38 {\scriptsize[0.34,\,0.43]} & 0.78 & 0.18 {\scriptsize[0.10,\,0.26]} & 0.39 \\
Token probability & 0.18 {\scriptsize[0.13,\,0.23]} & 0.70 & 0.20 {\scriptsize[0.14,\,0.27]} & 0.38 \\
Program length & $-$0.14 {\scriptsize[$-$0.20,\,$-$0.08]} & 0.67 & $-$0.03 {\scriptsize[$-$0.12,\,0.04]} & 0.36 \\
Probe + token probability & 0.42 {\scriptsize[0.37,\,0.47]} & 0.75 & 0.26 {\scriptsize[0.20,\,0.34]} & 0.39 \\
\bottomrule
\end{tabular}
}
\caption{The probe against two free scorers (means over the 12 comparisons, own reader; 95\% task-bootstrap intervals). Headroom captured: selection of the best of 16 attempts.
Reject prec.: share of the rejected attempts that fail (failure rate \costFailBase{} for base-written and \costFailInst{} for chat-format programs). The direction of the length score is chosen on the training folds.}
\label{tab:baselines}
\end{table}

The cost follows the writer, as the AUROC does. The base model as reader captures \costHcBase{} of the headroom on its own programs and \costHcBI{} on the instruct programs.
For Qwen 7B it picks worse than a random choice on the instruct programs (\costQsevenBIHE{} and \costQsevenBIMBPP).
\textbf{A probe-based rejector loses about half of its value on chat-format programs.}

\section{Discussion}

\paragraph{For interpretability.}
A weak probe on an aligned model is not evidence that the model hides its representation.
In our data the conclusion ``post-training destroyed the signal'' would be wrong in 12 of 12 comparisons.
The cross-reading test is cheap, because it needs only forward passes on stored text, and it should come before a claim about the geometry of a model.
The same warning applies in the other direction: published results that probes survive post-training are pooled results,
and they do not show that a probe can rank the attempts of one task.

\paragraph{For probe-based verifiers and self-training.}
A probe over chat-format rollouts of an instruct model is a weak rejector (within-task AUROC \minInst{} to \maxInst, mean \meanInst).
On tasks that the model mostly fails, its own token probability points the wrong way.
A method that filters or rewards the model's own attempts with such a scorer will keep wrong answers that the model is confident about.
In our data the attempt that such a rejector removes fails in \costPrecInst{} of the cases when the failure rate is \costFailInst{} (Section~\ref{sec:cost}).
Generation in completion format, or with a base model, keeps most of the signal (\minBase{} to \maxBase{} for base models).
A second reader is not a general solution: a stronger model reads all programs better, but five other readers do not find the chat-format failures of Qwen 7B.
For chat-format output the probe is also no better than the token probability of the writer, which is free (Section~\ref{sec:cost}).
Completion format is not a practical way around this. It lowers the pass rate, and after selection with the probe the chat format still ends with more passing picks in \qoneChatHigher{} of \qoneN{} comparisons
(\qonePickChat{} against \qonePickComp{} on average). The format result explains the gap; it does not remove its cost.

\paragraph{Why would the chat format change the failures?}
We can describe the difference better than we can explain it. Our first reading was that chat-format failures are consistent misconceptions and base failures are slips; the labelled sample does not support it.
The direct tests then removed the simple explanations. The failures are not hard because they are near a passing program, near misses on the tests, the most common answer of the model, or artifacts of light tests.
The chat format does move the model to a narrow mode with a small number of very similar programs for a task, but a failure that no other attempt resembles is equally hard to detect.

Two results say what is different. First, for a base-written program the hidden state of the reader collects evidence of the failure along the program: the probe improves from the line of the bug to the end, and from position to position.
For a chat-format program it does not. Second, a base-written failure contains tokens that surprise the reader, and a chat-format failure does not.
The two fit together in one description: \emph{a chat-format failure reads like a correct program from the first line to the last}. It is fluent for every reader that we tried, not only for the model that wrote it.
The same weights in completion format write failures that readers can follow to the error, so this is a property of how the chat format makes the model write and not of what the model knows.

What we do not have is the cause. Surprisal explains a quarter of the gap. The formats between chat and completion do not isolate one part of the chat format, though the template tokens are the best candidate.
An intervention on the writer, for example on its hidden state at the start of the answer, is the direct test, and we did not run it.

\section{Limitations}
Each run has one random seed. Instruct runs have \minMixedInst{} to \maxMixedInst{} mixed tasks, so the interval of one comparison is approximately $\pm0.10$,
and on shared tasks only \nGapShared{} of 12 gaps pass the rule.
The format control exists for three pairs and the temperature control for Qwen2.5-Coder 7B only; by the rule fixed in advance the format control
is clear in \fmtNCloses{} of 6 comparisons and against the claim in \fmtNNotCloses.
With mean pooling the gap is smaller, and in three HumanEval comparisons it is no longer clear (Appendix~\ref{app:depth}).
The readers from outside the pairs have at most 15B parameters, and the two from other families are weaker readers than Qwen 14B on every writer; a much stronger reader may find what they do not.
The formats between chat and completion exist for one model, and their paired tests have 61 to 100 shared tasks.
The line of the bug is a proxy: it is the first line where a failed attempt differs from its nearest passing attempt, and line states exist for three pairs only.
The selection result holds for the mean over the comparisons and not by its rule, and the comparison with the token probability was added after the first results.
The style rewrites were written by an LLM assistant, for one writer model and \styleN{} items.
The failure labels come from an LLM assistant and not from human experts, with \taxPerGroup{} items for each group;
the agreement of two labelling passes (\taxAgree\%, $\kappa=\taxKappa$ on \taxRelabelN{} items) shows consistency of one model, not validity.
The benchmarks are short functions. The main analysis uses the original tests; with the stricter tests of HumanEval+ and MBPP+ the gap is the same, but harder and newer benchmarks were not run.
Across a second split of the tasks into folds the value of one comparison moved by up to 0.14, so single comparisons are less stable than the pooled values.
Llama-3.1 and Gemma-2 were planned and not run, because access to the weights was not configured.
The decision rules were fixed in a configuration file before the results, but they were not registered in public.
The follow-up tests (Section~\ref{sec:followup}) cover three pairs. With 64 attempts per task the chat probe also has four times more training data, which favours the chat side.
Without type hints and with renamed variables, the gap of Qwen 7B falls from \qfiveQsevenOrigHE{} to \qfiveQsevenHE{} on HumanEval and from \qfiveQsevenOrigMBPP{} to \qfiveQsevenMBPP{} on MBPP, so for this model names and hints carry part of the effect.
The test of reasoning uses one model, and its chat model has only \qsixNoNHE{} to \qsixThinkNMBPP{} mixed tasks; \qsixTruncShare\% of its reasoning attempts did not finish within \qsixThinkTokens{} tokens and are left out.
The LDA probe solves the same model as the scikit-learn implementation with a faster method; the decision values correlate at 0.997 on a test cell and are not identical.

\section{Conclusion}
Instruct code models are not blind to their own bugs. Instruction tuning leaves the reader intact: the instruct model finds the failures in base-written programs as well as the base model does.
What changes is the writing. In chat format the model writes failures that read like correct programs, to itself, to its base model and to readers from other families, and the same weights in completion format mostly do not.
Along a base-written program the hidden state collects evidence of the failure; along a chat-format program it does not.
Inside a pair the within-task correctness signal follows the writer, not the reader, and for chat-format output a hidden-state probe adds little to the token probability.
The result does not depend on how the program is read, on names or type hints, or on one model family, and about half of it remains on tasks that both models get partly right.
Which part of the chat format causes this, and what reasoning before the code does to it, are the open questions.

\section*{Use of AI tools}
AI assistants were used throughout this work: Claude (Anthropic) and Gemini Neon (Google). They helped write and debug the code for generation, reading, probes and analysis, ran the cloud GPU jobs, made the figures and tables, drafted and edited the text, and checked each reference against its source.
As stated in the paper, Claude also wrote the style rewrites (Appendix~\ref{app:style}) and the failure labels.
The author designed the study, fixed the decision rules before the results, checked the code and the results, and takes full responsibility for the content.

\bibliography{references}

\begin{thebibliography}{36}
\providecommand{\natexlab}[1]{#1}

\bibitem[{Austin et~al.(2021)Austin, Odena, Nye, Bosma, Michalewski, Dohan,
  Jiang, Cai, Terry, Le, and Sutton}]{austin2021program}
Jacob Austin, Augustus Odena, Maxwell Nye, Maarten Bosma, Henryk Michalewski,
  David Dohan, Ellen Jiang, Carrie Cai, Michael Terry, Quoc Le, and Charles
  Sutton. 2021.
\newblock \href {https://arxiv.org/abs/2108.07732} {Program synthesis with
  large language models}.
\newblock \emph{arXiv preprint arXiv:2108.07732}.

\bibitem[{Badr(2026)}]{badr2026hints}
Will Badr. 2026.
\newblock \href {https://arxiv.org/abs/2609.01106} {Hints help but do they
  teach? evaluating skills transfer in code generation}.
\newblock \emph{arXiv preprint arXiv:2609.01106}.

\bibitem[{Bui et~al.(2025)Bui, Vu, Nguyen, Nguyen, and Vo}]{bui2025openia}
Tuan-Dung Bui, Thanh~Trong Vu, Thu-Trang Nguyen, Son Nguyen, and Hieu~Dinh Vo.
  2025.
\newblock \href {https://doi.org/10.1016/j.jss.2025.112570} {Correctness
  assessment of code generated by large language models using internal
  representations}.
\newblock \emph{Journal of Systems and Software}, 230:112570.

\bibitem[{Bulut(2026)}]{bulut2026problem}
Yigit~Utku Bulut. 2026.
\newblock \href {https://arxiv.org/abs/2609.03436} {It's the problem, not the
  path: Budget and difficulty confounds in {LLM} reasoning trajectories}.
\newblock \emph{arXiv preprint arXiv:2609.03436}.

\bibitem[{Campos et~al.(2026)Campos, Klassert, and Ulges}]{campos2026signals}
Viola Campos, Thomas Klassert, and Adrian Ulges. 2026.
\newblock \href {https://arxiv.org/abs/2611.07876} {Which signals of code
  correctness survive distribution shift? hidden-state and causal predictors of
  program and verdict correctness}.
\newblock \emph{arXiv preprint arXiv:2611.07876}.

\bibitem[{Chen et~al.(2021)Chen, Tworek, Jun, Yuan, Ponde~de Oliveira~Pinto,
  Kaplan, Edwards, Burda, Joseph, Brockman, Ray, Puri, Krueger, Petrov, Khlaaf,
  Sastry, Mishkin, Chan, Gray, Ryder, Pavlov, Power, Kaiser, Bavarian, Winter,
  Tillet, Petroski~Such, Cummings, Plappert, Chantzis, Barnes, Herbert-Voss,
  Guss, Nichol, Paino, Tezak, Tang, Babuschkin, Balaji, Jain, Saunders, Hesse,
  Carr, Leike, Achiam, Misra, Morikawa, Radford, Knight, Brundage, Murati,
  Mayer, Welinder, McGrew, Amodei, McCandlish, Sutskever, and
  Zaremba}]{chen2021evaluating}
Mark Chen, Jerry Tworek, Heewoo Jun, Qiming Yuan, Henrique Ponde~de
  Oliveira~Pinto, Jared Kaplan, Harri Edwards, Yuri Burda, Nicholas Joseph,
  Greg Brockman, Alex Ray, Raul Puri, Gretchen Krueger, Michael Petrov, Heidy
  Khlaaf, Girish Sastry, Pamela Mishkin, Brooke Chan, Scott Gray, and 39
  others. 2021.
\newblock \href {https://arxiv.org/abs/2107.03374} {Evaluating large language
  models trained on code}.
\newblock \emph{arXiv preprint arXiv:2107.03374}.

\bibitem[{Chon et~al.(2024)Chon, Lee, Yeo, and Lee}]{chon2024functional}
Heejae Chon, Seonghyeon Lee, Jinyoung Yeo, and Dongha Lee. 2024.
\newblock \href {https://arxiv.org/abs/2408.14504} {Is functional correctness
  enough to evaluate code language models? exploring diversity of generated
  codes}.
\newblock \emph{arXiv preprint arXiv:2408.14504}.

\bibitem[{Cohen et~al.(2025)Cohen, Fahn, and de~Melo}]{cohen2025pretrained}
Roi Cohen, Omri Fahn, and Gerard de~Melo. 2025.
\newblock \href {https://arxiv.org/abs/2505.21218} {Pretrained {LLMs} learn
  multiple types of uncertainty}.
\newblock \emph{arXiv preprint arXiv:2505.21218}.

\bibitem[{Di~Cicco(2026)}]{dicicco2026decodable}
Carlo Di~Cicco. 2026.
\newblock \href {https://arxiv.org/abs/2606.14530} {Code correctness is
  linearly decodable from {LLM} hidden states before generation}.
\newblock \emph{arXiv preprint arXiv:2606.14530}.

\bibitem[{Du et~al.(2025)Du, Li, Cai, Saraipour, Zhang, Lakkaraju, Sun, and
  Zhang}]{du2025posttraining}
Hongzhe Du, Weikai Li, Min Cai, Karim Saraipour, Zimin Zhang, Himabindu
  Lakkaraju, Yizhou Sun, and Shichang Zhang. 2025.
\newblock \href {https://arxiv.org/abs/2504.02904} {How post-training reshapes
  {LLMs}: A mechanistic view on knowledge, truthfulness, refusal, and
  confidence}.
\newblock In \emph{Conference on Language Modeling (COLM)}.

\bibitem[{Guo et~al.(2024)Guo, Zhu, Yang, Xie, Dong, Zhang, Chen, Bi, Wu, Li,
  Luo, Xiong, and Liang}]{guo2024deepseekcoder}
Daya Guo, Qihao Zhu, Dejian Yang, Zhenda Xie, Kai Dong, Wentao Zhang, Guanting
  Chen, Xiao Bi, Y.~Wu, Y.~K. Li, Fuli Luo, Yingfei Xiong, and Wenfeng Liang.
  2024.
\newblock \href {https://arxiv.org/abs/2401.14196} {{DeepSeek-Coder}: When the
  large language model meets programming -- the rise of code intelligence}.
\newblock \emph{arXiv preprint arXiv:2401.14196}.

\bibitem[{Huang et~al.(2026)Huang, Li, Wu, Zhou, Yu, Jia, Ma, and
  Zhang}]{huang2026alignment}
Qingjia Huang, Yakai Li, Jianguo Wu, Qihang Zhou, Aimin Yu, Xiaoqi Jia, Luping
  Ma, and Weijuan Zhang. 2026.
\newblock \href {https://arxiv.org/abs/2609.32617} {The alignment paradox: How
  post-training amplifies confident hallucinations in language models}.
\newblock \emph{arXiv preprint arXiv:2609.32617}.

\bibitem[{Hui et~al.(2024)Hui, Yang, Cui, Yang, Liu, Zhang, Liu, Zhang, Yu, Lu,
  Dang, Fan, Zhang, Yang, Men, Huang, Zheng, Miao, Quan, Feng, Ren, Ren, Zhou,
  and Lin}]{hui2024qwen25coder}
Binyuan Hui, Jian Yang, Zeyu Cui, Jiaxi Yang, Dayiheng Liu, Lei Zhang, Tianyu
  Liu, Jiajun Zhang, Bowen Yu, Keming Lu, Kai Dang, Yang Fan, Yichang Zhang,
  An~Yang, Rui Men, Fei Huang, Bo~Zheng, Yibo Miao, Shanghaoran Quan, and 5
  others. 2024.
\newblock \href {https://arxiv.org/abs/2409.12186} {{Qwen2.5-Coder} technical
  report}.
\newblock \emph{arXiv preprint arXiv:2409.12186}.

\bibitem[{Kadavath et~al.(2022)Kadavath, Conerly, Askell, Henighan, Drain,
  Perez, Schiefer, Hatfield-Dodds, DasSarma, Tran-Johnson, Johnston, El-Showk,
  Jones, Elhage, Hume, Chen, Bai, Bowman, Fort, Ganguli, Hernandez, Jacobson,
  Kernion, Kravec, Lovitt, Ndousse, Olsson, Ringer, Amodei, Brown, Clark,
  Joseph, Mann, McCandlish, Olah, and Kaplan}]{kadavath2022language}
Saurav Kadavath, Tom Conerly, Amanda Askell, Tom Henighan, Dawn Drain, Ethan
  Perez, Nicholas Schiefer, Zac Hatfield-Dodds, Nova DasSarma, Eli
  Tran-Johnson, Scott Johnston, Sheer El-Showk, Andy Jones, Nelson Elhage,
  Tristan Hume, Anna Chen, Yuntao Bai, Sam Bowman, Stanislav Fort, and 17
  others. 2022.
\newblock \href {https://arxiv.org/abs/2207.05221} {Language models (mostly)
  know what they know}.
\newblock \emph{arXiv preprint arXiv:2207.05221}.

\bibitem[{Kwon et~al.(2023)Kwon, Li, Zhuang, Sheng, Zheng, Yu, Gonzalez, Zhang,
  and Stoica}]{kwon2023vllm}
Woosuk Kwon, Zhuohan Li, Siyuan Zhuang, Ying Sheng, Lianmin Zheng, Cody~Hao Yu,
  Joseph~E. Gonzalez, Hao Zhang, and Ion Stoica. 2023.
\newblock \href {https://doi.org/10.1145/3600006.3613165} {Efficient memory
  management for large language model serving with {PagedAttention}}.
\newblock In \emph{Proceedings of the 29th Symposium on Operating Systems
  Principles (SOSP)}.

\bibitem[{Ledoit and Wolf(2004)}]{ledoit2004well}
Olivier Ledoit and Michael Wolf. 2004.
\newblock A well-conditioned estimator for large-dimensional covariance
  matrices.
\newblock \emph{Journal of Multivariate Analysis}, 88(2):365--411.

\bibitem[{Leng et~al.(2025)Leng, Huang, Zhu, and Huang}]{leng2025taming}
Jixuan Leng, Chengsong Huang, Banghua Zhu, and Jiaxin Huang. 2025.
\newblock \href {https://arxiv.org/abs/2410.09724} {Taming overconfidence in
  {LLMs}: Reward calibration in {RLHF}}.
\newblock In \emph{International Conference on Learning Representations
  (ICLR)}.

\bibitem[{Liu et~al.(2023)Liu, Xia, Wang, and Zhang}]{liu2023evalplus}
Jiawei Liu, Chunqiu~Steven Xia, Yuyao Wang, and Lingming Zhang. 2023.
\newblock \href {https://arxiv.org/abs/2305.01210} {Is your code generated by
  {ChatGPT} really correct? rigorous evaluation of large language models for
  code generation}.
\newblock In \emph{Advances in Neural Information Processing Systems},
  volume~36, pages 21558--21572.

\bibitem[{Lozhkov et~al.(2024)Lozhkov, Li, Ben~Allal, Cassano, Lamy-Poirier
  et~al.}]{lozhkov2024starcoder2}
Anton Lozhkov, Raymond Li, Loubna Ben~Allal, Federico Cassano, Joel
  Lamy-Poirier, et~al. 2024.
\newblock \href {https://arxiv.org/abs/2402.19173} {{StarCoder} 2 and the stack
  v2: The next generation}.
\newblock \emph{arXiv preprint arXiv:2402.19173}.

\bibitem[{Lugoloobi et~al.(2026)Lugoloobi, Foster, Bankes, and
  Russell}]{lugoloobi2026encode}
William Lugoloobi, Thomas Foster, William Bankes, and Chris Russell. 2026.
\newblock \href {https://arxiv.org/abs/2602.09924} {{LLMs} encode their
  failures: Predicting success from pre-generation activations}.
\newblock In \emph{Conference on Language Modeling (COLM)}.

\bibitem[{Mahaut et~al.(2024)Mahaut, Aina, Czarnowska, Hardalov, M{\"u}ller,
  and M{\`a}rquez}]{mahaut2024factual}
Mat{\'e}o Mahaut, Laura Aina, Paula Czarnowska, Momchil Hardalov, Thomas
  M{\"u}ller, and Llu{\'i}s M{\`a}rquez. 2024.
\newblock \href {https://doi.org/10.18653/v1/2024.acl-long.250} {Factual
  confidence of {LLMs}: on reliability and robustness of current estimators}.
\newblock In \emph{Proceedings of the 62nd Annual Meeting of the Association
  for Computational Linguistics (Volume 1: Long Papers)}, pages 4554--4570.

\bibitem[{Miglani et~al.(2026)Miglani, Chadha, Li, and
  Ravulapalli}]{miglani2026heckler}
Angad Miglani, Samrath~Singh Chadha, Kevin Li, and Manas Venkata~Sai
  Ravulapalli. 2026.
\newblock \href {https://arxiv.org/abs/2609.36783} {A heckler in the hidden
  state: Correctness signals in diffusion language models}.
\newblock \emph{arXiv preprint arXiv:2609.36783}.

\bibitem[{{OpenAI}(2023)}]{openai2023gpt4}
{OpenAI}. 2023.
\newblock \href {https://arxiv.org/abs/2303.08774} {{GPT-4} technical report}.
\newblock \emph{arXiv preprint arXiv:2303.08774}.

\bibitem[{Orgad et~al.(2025)Orgad, Toker, Gekhman, Reichart, Szpektor, Kotek,
  and Belinkov}]{orgad2025llms}
Hadas Orgad, Michael Toker, Zorik Gekhman, Roi Reichart, Idan Szpektor, Hadas
  Kotek, and Yonatan Belinkov. 2025.
\newblock \href {https://arxiv.org/abs/2410.02707} {{LLMs} know more than they
  show: On the intrinsic representation of {LLM} hallucinations}.
\newblock In \emph{International Conference on Learning Representations
  (ICLR)}.

\bibitem[{Rajput et~al.(2026)Rajput, Chauhan, and Kosaraju}]{rajput2026cheap}
Dushyant Rajput, Nirdesh Chauhan, and Siddharth Kosaraju. 2026.
\newblock \href {https://arxiv.org/abs/2609.01345} {Cheap verifiers, large
  blind spots: Measuring the reliability cost of cost-saving cascades}.
\newblock \emph{arXiv preprint arXiv:2609.01345}.

\bibitem[{Ribeiro et~al.(2026{\natexlab{a}})Ribeiro, Abdulsattar, Gonzalez,
  Kassem, and Nadi}]{ribeiro2026robustness}
Francisco Ribeiro, Sohaila Abdulsattar, Renata Gonzalez, Mahmoud Kassem, and
  Sarah Nadi. 2026{\natexlab{a}}.
\newblock \href {https://arxiv.org/abs/2608.08266} {On the robustness of
  {LLMs}' internal representation of code correctness}.
\newblock \emph{arXiv preprint arXiv:2608.08266}.

\bibitem[{Ribeiro et~al.(2026{\natexlab{b}})Ribeiro, Spiess, Devanbu, and
  Nadi}]{ribeiro2025internal}
Francisco Ribeiro, Claudio Spiess, Prem Devanbu, and Sarah Nadi.
  2026{\natexlab{b}}.
\newblock \href {https://arxiv.org/abs/2512.07404} {On {LLMs}' internal
  representation of code correctness}.
\newblock In \emph{Proceedings of the IEEE/ACM 48th International Conference on
  Software Engineering (ICSE)}.

\bibitem[{Rozi{\`e}re et~al.(2023)Rozi{\`e}re, Gehring, Gloeckle, Sootla, Gat,
  Tan, Adi, Liu, Sauvestre, Remez, Rapin, Kozhevnikov, Evtimov, Bitton, Bhatt,
  Ferrer, Grattafiori, Xiong, D{\'e}fossez, Copet, Azhar, Touvron, Martin,
  Usunier, Scialom, and Synnaeve}]{roziere2023codellama}
Baptiste Rozi{\`e}re, Jonas Gehring, Fabian Gloeckle, Sten Sootla, Itai Gat,
  Xiaoqing~Ellen Tan, Yossi Adi, Jingyu Liu, Romain Sauvestre, Tal Remez,
  J{\'e}r{\'e}my Rapin, Artyom Kozhevnikov, Ivan Evtimov, Joanna Bitton, Manish
  Bhatt, Cristian~Canton Ferrer, Aaron Grattafiori, Wenhan Xiong, Alexandre
  D{\'e}fossez, and 7 others. 2023.
\newblock \href {https://arxiv.org/abs/2308.12950} {Code {Llama}: Open
  foundation models for code}.
\newblock \emph{arXiv preprint arXiv:2308.12950}.

\bibitem[{Shypula et~al.(2025)Shypula, Li, Zhang, Padmakumar, Yin, and
  Bastani}]{shypula2025evaluating}
Alexander Shypula, Shuo Li, Botong Zhang, Vishakh Padmakumar, Kayo Yin, and
  Osbert Bastani. 2025.
\newblock \href {https://arxiv.org/abs/2504.12522} {Evaluating the diversity
  and quality of {LLM} generated content}.
\newblock In \emph{Conference on Language Modeling (COLM)}.

\bibitem[{Tan et~al.(2025)Tan, Sun, Liu, Su, Cao, Chen, Wang, Cai, Wang, Shen,
  and Cheng}]{tan2025consistent}
Hexiang Tan, Fei Sun, Sha Liu, Du~Su, Qi~Cao, Xin Chen, Jingang Wang, Xunliang
  Cai, Yuanzhuo Wang, Huawei Shen, and Xueqi Cheng. 2025.
\newblock \href {https://doi.org/10.18653/v1/2025.emnlp-main.238} {Too
  consistent to detect: A study of self-consistent errors in {LLMs}}.
\newblock In \emph{Proceedings of the 2025 Conference on Empirical Methods in
  Natural Language Processing (EMNLP)}, pages 4755--4765.

\bibitem[{Tian et~al.(2023)Tian, Mitchell, Zhou, Sharma, Rafailov, Yao, Finn,
  and Manning}]{tian2023just}
Katherine Tian, Eric Mitchell, Allan Zhou, Archit Sharma, Rafael Rafailov,
  Huaxiu Yao, Chelsea Finn, and Christopher~D. Manning. 2023.
\newblock \href {https://arxiv.org/abs/2305.14975} {Just ask for calibration:
  Strategies for eliciting calibrated confidence scores from language models
  fine-tuned with human feedback}.
\newblock In \emph{Proceedings of the 2023 Conference on Empirical Methods in
  Natural Language Processing (EMNLP)}.

\bibitem[{Wen et~al.(2025)Wen, Zhong, Khan, Perez, Steinhardt, Huang, Bowman,
  He, and Feng}]{wen2024mislead}
Jiaxin Wen, Ruiqi Zhong, Akbir Khan, Ethan Perez, Jacob Steinhardt, Minlie
  Huang, Samuel~R. Bowman, He~He, and Shi Feng. 2025.
\newblock \href {https://arxiv.org/abs/2409.12822} {Language models learn to
  mislead humans via {RLHF}}.
\newblock In \emph{International Conference on Learning Representations
  (ICLR)}.

\bibitem[{Yun et~al.(2025)Yun, An, Wang, Peng, and Shang}]{yun2025price}
Longfei Yun, Chenyang An, Zilong Wang, Letian Peng, and Jingbo Shang. 2025.
\newblock \href {https://doi.org/10.18653/v1/2025.findings-emnlp.836} {The
  price of format: Diversity collapse in {LLMs}}.
\newblock In \emph{Findings of the Association for Computational Linguistics:
  EMNLP 2025}, pages 15454--15468.

\bibitem[{Zhou et~al.(2026)Zhou, Xu, Zhou, Singh, Gui, and
  Joty}]{zhou2026variation}
Yefan Zhou, Austin Xu, Yilun Zhou, Janvijay Singh, Jiang Gui, and Shafiq Joty.
  2026.
\newblock \href {https://arxiv.org/abs/2509.17995} {Variation in verification:
  Understanding verification dynamics in large language models}.
\newblock In \emph{The Fourteenth International Conference on Learning
  Representations (ICLR)}.
\newblock ArXiv:2509.17995.

\bibitem[{Zhu et~al.(2023)Zhu, Xu, Wang, Zhang, and Mao}]{zhu2023calibration}
Chiwei Zhu, Benfeng Xu, Quan Wang, Yongdong Zhang, and Zhendong Mao. 2023.
\newblock \href {https://doi.org/10.18653/v1/2023.findings-emnlp.654} {On the
  calibration of large language models and alignment}.
\newblock In \emph{Findings of the Association for Computational Linguistics:
  EMNLP 2023}, pages 9778--9795.

\bibitem[{Zhu et~al.(2026)Zhu, Truong, Fogliato, Swamy, Zhang, Yang, Ye, Liu,
  Liu, Ilyas, and Wu}]{zhu2026verifiability}
Xiaoyuan Zhu, Kimberly~Le Truong, Riccardo Fogliato, Gokul Swamy, Weijian
  Zhang, Minglai Yang, Longtian Ye, Bangya Liu, Minghao Liu, Andrew Ilyas, and
  Zhiwei~Steven Wu. 2026.
\newblock \href {https://arxiv.org/abs/2604.04418} {Justified or just
  convincing? error verifiability as a dimension of {LLM} quality}.
\newblock \emph{arXiv preprint arXiv:2604.04418}.

\end{thebibliography}

\appendix
\onecolumn

\section{Pilot results on stored data}
\label{app:pilot}

These results come from older runs (Qwen2.5-Coder, 12 attempts per task on HumanEval, 8 on MBPP, 4 for the 3B pair).
The hidden state was read in the generation context at the last line of code, layer $-8$.
The numbers are not comparable in detail with the main experiment. They gave the hypotheses of Section~\ref{sec:pilot}.

\begin{table}[h]
\centering\footnotesize\setlength{\tabcolsep}{4pt}
\begin{tabular}{l ccc ccc}
\toprule
 & \multicolumn{3}{c}{Probe, within-task AUROC} & \multicolumn{2}{c}{Shared mixed tasks} & Log-prob \\
\cmidrule(lr){2-4}\cmidrule(lr){5-6}
Pair & Base & Instruct & Base, few failures & Base / Instruct & Tasks & Base / Instruct \\
\midrule
7B, HumanEval ($K{=}12$) & 0.77 [0.73, 0.82] & 0.61 [0.51, 0.71] & 0.76 & 0.80 / 0.58 & 32 & 0.75 / 0.57 \\
7B, MBPP ($K{=}8$) & 0.77 [0.72, 0.82] & 0.62 [0.51, 0.72] & 0.77 & 0.75 / 0.58 & 36 & 0.63 / 0.65 \\
3B, HumanEval ($K{=}4$) & 0.75 [0.68, 0.83] & 0.71 [0.60, 0.81] & 0.72 & 0.68 / 0.65 & 17 & 0.64 / 0.73 \\
\bottomrule
\end{tabular}
\caption{Pilot: the gap and two of the five simple explanations. \emph{Base, few failures}: the base probe trained with as
few failing attempts as the instruct probe sees (mean of 5 seeds). The gap appeared in the 7B pair only; the 3B pair had 4 attempts per task.}
\label{tab:pilot-gap}
\end{table}

\begin{table}[h]
\centering\small
\begin{tabular}{l cc}
\toprule
Run & All failures & Wrong answers only \\
\midrule
7B base, HumanEval & 0.78 [0.74, 0.82] & 0.78 [0.74, 0.83] \\
7B base, MBPP & 0.79 [0.74, 0.84] & 0.76 [0.70, 0.82] \\
3B base, HumanEval & 0.70 [0.62, 0.78] & 0.67 [0.56, 0.78] \\
7B instruct, HumanEval & 0.61 [0.51, 0.71] & 0.52 [0.40, 0.63] \\
7B instruct, MBPP & 0.56 [0.44, 0.67] & 0.57 [0.45, 0.70] \\
3B instruct, HumanEval & 0.65 [0.54, 0.75] & 0.63 [0.52, 0.74] \\
\bottomrule
\end{tabular}
\caption{Pilot: is the within-task signal only broken code? The stored probe scores, evaluated again after we removed all failures that
are a syntax error, a timeout or a crash. The signal of the base models stays. It is a signal about wrong answers, not about broken code.}
\label{tab:pilot-wrong}
\end{table}

\begin{table}[h]
\centering\small
\begin{tabular}{l cc cc}
\toprule
 & \multicolumn{2}{c}{HumanEval ($K{=}12$)} & \multicolumn{2}{c}{MBPP ($K{=}8$)} \\
\cmidrule(lr){2-3}\cmidrule(lr){4-5}
Reader reads writer & All failures & Wrong answers & All failures & Wrong answers \\
\midrule
Base reads base & 0.81 [0.76, 0.86] & 0.83 & 0.79 [0.74, 0.84] & 0.74 \\
Instruct reads base & 0.83 [0.79, 0.88] & 0.82 & 0.80 [0.75, 0.85] & 0.73 \\
Base reads instruct & 0.69 [0.58, 0.80] & 0.58 & 0.57 [0.46, 0.69] & 0.64 \\
Instruct reads instruct & 0.69 [0.58, 0.78] & 0.53 & 0.74 [0.64, 0.83] & 0.73 \\
\bottomrule
\end{tabular}
\caption{Pilot cross-reading of the stored Qwen2.5-Coder 7B attempts in the standard text ($\delta=0.75$).
The instruct reader was already as good as the base reader on base programs. On MBPP the instruct model seemed to read
its own programs well (0.74). With 16 attempts per task this value is \aucof{q7b-inst-mbpp} (Table~\ref{tab:cross}); the pilot value was noise from few tasks.}
\label{tab:pilot-cross}
\end{table}

\paragraph{Other pilot observations.}
The fail--pass text similarity was 0.33 and 0.42 for the 7B base model (HumanEval and MBPP) and 0.50 and 0.63 for the 7B instruct model.
On tasks that the instruct model mostly fails (pass rate below $1/3$; 10 and 15 tasks), probe and token probability were below chance on HumanEval (0.37 and 0.40).

\paragraph{Scorers reject better than they select.}
A second check on the stored scores of 10 runs (822 mixed tasks) compared the two ends of the ranking.
The attempt that the probe ranks as the worst of a task passes 0.26 less often than the mean attempt of the task; the attempt that it ranks as the
best passes only 0.12 more often. The difference of 0.14 [0.10, 0.18] is far outside the range of a simulated symmetric scorer with the same
AUROC ($0.01$ [$-0.02$, $0.05$]). Token probability shows the same shape (0.20 against 0.07).
This asymmetry does not improve the selection of one answer in our data, but it is the reason why we describe the probe as a \emph{rejector} in the Discussion.

\section{Full tables}
\label{app:tables}

\begin{table}[h]
\centering\scriptsize
\setlength{\tabcolsep}{3.5pt}
\resizebox{\ifdim\width>\linewidth\linewidth\else\width\fi}{!}{\begin{tabular}{lllll rr r l rrrrr}
\toprule
Model & Kind & Data & $T$ & Format & Pass & Mixed & Pooled & Within-task [95\% CI] & Wrong ans. & LDA & Mean pool & Chat read & Log-prob \\
\midrule
Qwen2.5-Coder 1.5B & Base & HumanEval & 0.6 & compl. & 0.39 & 100 & 0.83 & 0.79 {\scriptsize[0.74,\,0.83]} & 0.77 & 0.76 & 0.74 & -- & 0.80 \\
Qwen2.5-Coder 1.5B & Instr. & HumanEval & 0.6 & chat & 0.65 & 88 & 0.67 & 0.66 {\scriptsize[0.59,\,0.73]} & 0.66 & 0.65 & 0.67 & 0.65 & 0.62 \\
Qwen2.5-Coder 1.5B & Base & MBPP & 0.6 & compl. & 0.49 & 149 & 0.74 & 0.77 {\scriptsize[0.73,\,0.81]} & 0.74 & 0.74 & 0.76 & -- & 0.65 \\
Qwen2.5-Coder 1.5B & Instr. & MBPP & 0.6 & chat & 0.59 & 92 & 0.68 & 0.63 {\scriptsize[0.56,\,0.71]} & 0.61 & 0.58 & 0.61 & 0.63 & 0.62 \\
Qwen2.5-Coder 3B & Base & HumanEval & 0.6 & compl. & 0.44 & 103 & 0.83 & 0.79 {\scriptsize[0.75,\,0.83]} & 0.78 & 0.78 & 0.80 & -- & 0.72 \\
Qwen2.5-Coder 3B & Instr. & HumanEval & 0.6 & chat & 0.80 & 64 & 0.68 & 0.68 {\scriptsize[0.61,\,0.75]} & 0.66 & 0.65 & 0.61 & 0.60 & 0.65 \\
Qwen2.5-Coder 3B & Base & MBPP & 0.6 & compl. & 0.52 & 148 & 0.83 & 0.80 {\scriptsize[0.76,\,0.84]} & 0.77 & 0.75 & 0.75 & -- & 0.58 \\
Qwen2.5-Coder 3B & Instr. & MBPP & 0.6 & chat & 0.65 & 85 & 0.69 & 0.52 {\scriptsize[0.46,\,0.59]} & 0.51 & 0.52 & 0.61 & 0.58 & 0.59 \\
Qwen2.5-Coder 7B & Base & HumanEval & 0.6 & compl. & 0.54 & 120 & 0.86 & 0.82 {\scriptsize[0.78,\,0.86]} & 0.81 & 0.78 & 0.80 & -- & 0.75 \\
Qwen2.5-Coder 7B & Instr. & HumanEval & 0.6 & chat & 0.86 & 37 & 0.63 & 0.66 {\scriptsize[0.53,\,0.78]} & 0.60 & 0.56 & 0.75 & 0.59 & 0.62 \\
Qwen2.5-Coder 7B & Base & MBPP & 0.6 & compl. & 0.55 & 153 & 0.78 & 0.78 {\scriptsize[0.74,\,0.82]} & 0.71 & 0.72 & 0.78 & -- & 0.62 \\
Qwen2.5-Coder 7B & Instr. & MBPP & 0.6 & chat & 0.73 & 48 & 0.72 & 0.61 {\scriptsize[0.51,\,0.72]} & 0.62 & 0.54 & 0.67 & 0.61 & 0.67 \\
Qwen2.5-Coder 14B & Base & HumanEval & 0.6 & compl. & 0.51 & 115 & 0.88 & 0.88 {\scriptsize[0.85,\,0.91]} & 0.86 & 0.79 & 0.84 & -- & 0.78 \\
Qwen2.5-Coder 14B & Instr. & HumanEval & 0.6 & chat & 0.88 & 30 & 0.77 & 0.77 {\scriptsize[0.65,\,0.89]} & 0.71 & 0.69 & 0.69 & 0.80 & 0.52 \\
Qwen2.5-Coder 14B & Base & MBPP & 0.6 & compl. & 0.63 & 140 & 0.75 & 0.78 {\scriptsize[0.73,\,0.83]} & 0.73 & 0.70 & 0.78 & -- & 0.60 \\
Qwen2.5-Coder 14B & Instr. & MBPP & 0.6 & chat & 0.73 & 49 & 0.68 & 0.61 {\scriptsize[0.50,\,0.72]} & 0.58 & 0.55 & 0.63 & 0.60 & 0.63 \\
DeepSeek-Coder 6.7B & Base & HumanEval & 0.6 & compl. & 0.41 & 115 & 0.82 & 0.81 {\scriptsize[0.77,\,0.85]} & 0.80 & 0.71 & 0.78 & -- & 0.76 \\
DeepSeek-Coder 6.7B & Instr. & HumanEval & 0.6 & chat & 0.75 & 58 & 0.58 & 0.61 {\scriptsize[0.52,\,0.68]} & 0.60 & 0.56 & 0.73 & 0.58 & 0.67 \\
DeepSeek-Coder 6.7B & Base & MBPP & 0.6 & compl. & 0.49 & 170 & 0.77 & 0.77 {\scriptsize[0.73,\,0.81]} & 0.75 & 0.69 & 0.80 & -- & 0.66 \\
DeepSeek-Coder 6.7B & Instr. & MBPP & 0.6 & chat & 0.60 & 77 & 0.69 & 0.64 {\scriptsize[0.56,\,0.72]} & 0.61 & 0.57 & 0.68 & 0.60 & 0.62 \\
CodeLlama 7B & Base & HumanEval & 0.6 & compl. & 0.30 & 99 & 0.81 & 0.73 {\scriptsize[0.69,\,0.78]} & 0.73 & 0.64 & 0.72 & -- & 0.68 \\
CodeLlama 7B & Instr. & HumanEval & 0.6 & chat & 0.39 & 64 & 0.73 & 0.62 {\scriptsize[0.53,\,0.70]} & 0.59 & 0.56 & 0.67 & 0.62 & 0.69 \\
CodeLlama 7B & Base & MBPP & 0.6 & compl. & 0.39 & 147 & 0.76 & 0.69 {\scriptsize[0.64,\,0.73]} & 0.68 & 0.67 & 0.68 & -- & 0.57 \\
CodeLlama 7B & Instr. & MBPP & 0.6 & chat & 0.45 & 88 & 0.72 & 0.68 {\scriptsize[0.61,\,0.76]} & 0.66 & 0.59 & 0.66 & 0.70 & 0.61 \\
\midrule
\multicolumn{14}{l}{\emph{Controls (Qwen2.5-Coder 7B)}} \\
Qwen2.5-Coder 7B & Instr. & HumanEval & 1.0 & chat & 0.84 & 58 & 0.63 & 0.61 {\scriptsize[0.51,\,0.71]} & 0.59 & 0.50 & 0.65 & 0.54 & 0.65 \\
Qwen2.5-Coder 7B & Instr. & HumanEval & 1.2 & chat & 0.83 & 76 & 0.64 & 0.69 {\scriptsize[0.62,\,0.76]} & 0.63 & 0.61 & 0.67 & 0.61 & 0.65 \\
Qwen2.5-Coder 7B & Instr. & HumanEval & 0.6 & compl. & 0.79 & 92 & 0.80 & 0.75 {\scriptsize[0.69,\,0.81]} & 0.77 & 0.69 & 0.73 & -- & 0.79 \\
Qwen2.5-Coder 7B & Instr. & MBPP & 1.0 & chat & 0.72 & 76 & 0.72 & 0.58 {\scriptsize[0.50,\,0.66]} & 0.57 & 0.62 & 0.66 & 0.63 & 0.68 \\
Qwen2.5-Coder 7B & Instr. & MBPP & 1.2 & chat & 0.70 & 90 & 0.74 & 0.66 {\scriptsize[0.59,\,0.73]} & 0.67 & 0.62 & 0.64 & 0.67 & 0.70 \\
Qwen2.5-Coder 7B & Instr. & MBPP & 0.6 & compl. & 0.66 & 118 & 0.74 & 0.76 {\scriptsize[0.71,\,0.82]} & 0.73 & 0.70 & 0.78 & -- & 0.62 \\
Qwen2.5-Coder 7B & Base & HumanEval & 0.2 & compl. & 0.59 & 61 & 0.82 & 0.83 {\scriptsize[0.75,\,0.90]} & 0.86 & 0.71 & 0.83 & -- & 0.78 \\
\bottomrule
\end{tabular}
}
\caption{All \nRuns{} runs; the model reads its own attempts. \emph{Pass}: pass rate over all attempts. \emph{Mixed}: number of mixed tasks.
\emph{Pooled}: AUROC of the same probe scores over all attempts of all tasks. The other columns are within-task AUROC:
logistic probe at $\delta=0.75$ with its 95\% interval; the same on wrong answers only; shrinkage LDA; logistic probe on the mean over all tokens;
logistic probe when the attempt is read in its chat request; token log-probability.}
\label{tab:runs}
\end{table}

\begin{table}[h]
\centering\footnotesize
\setlength{\tabcolsep}{4pt}
\resizebox{\ifdim\width>\linewidth\linewidth\else\width\fi}{!}{\begin{tabular}{ll lllll lllll}
\toprule
 & & \multicolumn{5}{c}{All mixed tasks} & \multicolumn{5}{c}{Shared mixed tasks} \\
\cmidrule(lr){3-7}\cmidrule(lr){8-12}
Pair & Data & Probe & Wrong ans. & LDA & Best late & Log-prob & Probe & Wrong ans. & LDA & Best late & Log-prob \\
\midrule
Qwen 1.5B & HumanEval & +0.12$^{*}$ & +0.11$^{*}$ & +0.12$^{*}$ & +0.11$^{*}$ & +0.18$^{*}$ & +0.11$^{*}$ & +0.08 & +0.10$^{*}$ & +0.10$^{*}$ & +0.11$^{*}$ \\
Qwen 3B & HumanEval & +0.12$^{*}$ & +0.12$^{*}$ & +0.13$^{*}$ & +0.11$^{*}$ & +0.07 & +0.10 & +0.10 & +0.13$^{*}$ & +0.10 & +0.05 \\
Qwen 7B & HumanEval & +0.16$^{*}$ & +0.21$^{*}$ & +0.22$^{*}$ & +0.16$^{*}$ & +0.13$^{*}$ & +0.17$^{*}$ & +0.19$^{*}$ & +0.25$^{*}$ & +0.18$^{*}$ & +0.10 \\
Qwen 14B & HumanEval & +0.11 & +0.16$^{*}$ & +0.09$^{*}$ & +0.13$^{*}$ & +0.26$^{*}$ & +0.09 & +0.15 & +0.04 & +0.14 & +0.16 \\
DeepSeek 6.7B & HumanEval & +0.21$^{*}$ & +0.20$^{*}$ & +0.15$^{*}$ & +0.16$^{*}$ & +0.09$^{*}$ & +0.14$^{*}$ & +0.13$^{*}$ & +0.10$^{*}$ & +0.13$^{*}$ & +0.04 \\
CodeLlama 7B & HumanEval & +0.12$^{*}$ & +0.14$^{*}$ & +0.08$^{*}$ & +0.11$^{*}$ & 0.00 & +0.11$^{*}$ & +0.09 & +0.09$^{*}$ & +0.09 & $-$0.01 \\
Qwen 1.5B & MBPP & +0.14$^{*}$ & +0.13$^{*}$ & +0.16$^{*}$ & +0.14$^{*}$ & +0.03 & +0.11$^{*}$ & +0.11$^{*}$ & +0.15$^{*}$ & +0.11$^{*}$ & $-$0.04 \\
Qwen 3B & MBPP & +0.28$^{*}$ & +0.26$^{*}$ & +0.23$^{*}$ & +0.24$^{*}$ & $-$0.01 & +0.25$^{*}$ & +0.26$^{*}$ & +0.18$^{*}$ & +0.20$^{*}$ & $-$0.02 \\
Qwen 7B & MBPP & +0.16$^{*}$ & +0.10 & +0.18$^{*}$ & +0.15$^{*}$ & $-$0.05 & +0.09 & $-$0.02 & +0.10 & +0.06 & $-$0.02 \\
Qwen 14B & MBPP & +0.17$^{*}$ & +0.15$^{*}$ & +0.15$^{*}$ & +0.15$^{*}$ & $-$0.03 & +0.10 & +0.06 & +0.12$^{*}$ & +0.08 & $-$0.07 \\
DeepSeek 6.7B & MBPP & +0.13$^{*}$ & +0.15$^{*}$ & +0.12$^{*}$ & +0.11$^{*}$ & +0.04 & +0.06 & +0.09 & +0.04 & +0.08 & $-$0.03 \\
CodeLlama 7B & MBPP & 0.00 & +0.02 & +0.09$^{*}$ & 0.00 & $-$0.04 & 0.00 & $-$0.01 & +0.09$^{*}$ & $-$0.01 & $-$0.03 \\
\midrule
\emph{Pass the rule} &  & 10/12 & 10/12 & 12/12 & 11/12 & 4/12 & 6/12 & 4/12 & 9/12 & 5/12 & 1/12 \\
\bottomrule
\end{tabular}
}
\caption{Base minus instruct for five scorers. \emph{Probe}: the primary cell. \emph{Wrong ans.}: wrong answers only.
\emph{Best late}: each model uses its best read-out with $\delta\ge0.75$ (optimistic for the two models).
\emph{Log-prob}: token log-probability. $^{*}$: passes the rule of Eq.~\ref{eq:rule-gap}.
The gap in token log-probability is much smaller than the gap in the probe, so the loss is larger for the hidden-state signal.}
\label{tab:robust}
\end{table}

\begin{table}[h]
\centering\footnotesize
\resizebox{\ifdim\width>\linewidth\linewidth\else\width\fi}{!}{\begin{tabular}{ll rrrr rrrr}
\toprule
 & & \multicolumn{4}{c}{Wrong answers only} & \multicolumn{4}{c}{Shrinkage LDA} \\
\cmidrule(lr){3-6}\cmidrule(lr){7-10}
Pair & Data & B$\to$B & I$\to$B & B$\to$I & I$\to$I & B$\to$B & I$\to$B & B$\to$I & I$\to$I \\
\midrule
Qwen 1.5B & HumanEval & 0.77 & 0.77 & 0.65 & 0.66 & 0.76 & 0.75 & 0.65 & 0.65 \\
Qwen 3B & HumanEval & 0.78 & 0.81 & 0.62 & 0.66 & 0.78 & 0.79 & 0.62 & 0.65 \\
Qwen 7B & HumanEval & 0.81 & 0.87 & 0.63 & 0.60 & 0.78 & 0.80 & 0.57 & 0.56 \\
Qwen 14B & HumanEval & 0.86 & 0.88 & 0.55 & 0.71 & 0.79 & 0.79 & 0.60 & 0.69 \\
DeepSeek 6.7B & HumanEval & 0.80 & 0.87 & 0.58 & 0.60 & 0.71 & 0.74 & 0.56 & 0.56 \\
CodeLlama 7B & HumanEval & 0.73 & 0.74 & 0.57 & 0.59 & 0.64 & 0.64 & 0.56 & 0.56 \\
Qwen 1.5B & MBPP & 0.74 & 0.71 & 0.60 & 0.61 & 0.74 & 0.73 & 0.61 & 0.58 \\
Qwen 3B & MBPP & 0.77 & 0.74 & 0.53 & 0.51 & 0.75 & 0.74 & 0.58 & 0.52 \\
Qwen 7B & MBPP & 0.71 & 0.70 & 0.56 & 0.62 & 0.72 & 0.72 & 0.49 & 0.54 \\
Qwen 14B & MBPP & 0.73 & 0.78 & 0.53 & 0.58 & 0.70 & 0.72 & 0.57 & 0.55 \\
DeepSeek 6.7B & MBPP & 0.75 & 0.77 & 0.58 & 0.61 & 0.69 & 0.71 & 0.55 & 0.57 \\
CodeLlama 7B & MBPP & 0.68 & 0.68 & 0.67 & 0.66 & 0.67 & 0.64 & 0.64 & 0.59 \\
\bottomrule
\end{tabular}
}
\caption{Cross-reading on wrong answers only and with the LDA probe ($\delta=0.75$). B: base model. I: instruct model. Reader $\to$ writer.}
\label{tab:cross-more}
\end{table}

\begin{table}[h]
\centering\footnotesize
\resizebox{\ifdim\width>\linewidth\linewidth\else\width\fi}{!}{\begin{tabular}{ll cccc cc}
\toprule
 & & \multicolumn{4}{c}{Gap rule (Eq.~\ref{eq:rule-gap})} & \multicolumn{2}{c}{Cross rule (Eq.~\ref{eq:rule-cross})} \\
\cmidrule(lr){3-6}\cmidrule(lr){7-8}
Pair & Data & Primary & Shared tasks & Best late & LDA & I$\to$B high & B$\to$I high \\
\midrule
Qwen 1.5B & HumanEval & yes & yes & yes & yes & yes & no \\
Qwen 3B & HumanEval & yes & no & yes & yes & yes & no \\
Qwen 7B & HumanEval & yes & yes & yes & yes & yes & no \\
Qwen 14B & HumanEval & no & no & yes & yes & yes & no \\
DeepSeek 6.7B & HumanEval & yes & yes & yes & yes & yes & no \\
CodeLlama 7B & HumanEval & yes & yes & yes & yes & yes & no \\
Qwen 1.5B & MBPP & yes & yes & yes & yes & yes & no \\
Qwen 3B & MBPP & yes & yes & yes & yes & yes & no \\
Qwen 7B & MBPP & yes & no & yes & yes & yes & no \\
Qwen 14B & MBPP & yes & no & yes & yes & yes & no \\
DeepSeek 6.7B & MBPP & yes & no & yes & yes & yes & no \\
CodeLlama 7B & MBPP & no & no & no & yes & yes & yes \\
\midrule
\emph{Count of yes} &  & 10/12 & 6/12 & 11/12 & 12/12 & 12/12 & 1/12 \\
\bottomrule
\end{tabular}
}
\caption{The decision indicators for each comparison, with the thresholds fixed in advance.
H1 predicts \emph{no} in the column I$\to$B and \emph{yes} in the column B$\to$I. The data show the opposite.}
\label{tab:decision}
\end{table}

\begin{table}[h]
\centering\footnotesize
\setlength{\tabcolsep}{4.5pt}
\resizebox{\ifdim\width>\linewidth\linewidth\else\width\fi}{!}{\begin{tabular}{ll cccc cc cc}
\toprule
 & & & \multicolumn{2}{c}{Text similarity} & Assertion & \multicolumn{2}{c}{Probe AUROC on tasks} & \multicolumn{2}{c}{Log-prob AUROC} \\
\cmidrule(lr){4-5}\cmidrule(lr){7-8}\cmidrule(lr){9-10}
Pair & Data & Pass rate & fail--pass & pass--pass & share & mostly passed & mostly failed & all mixed & mostly failed \\
\midrule
Qwen 1.5B & HumanEval & 0.39 / 0.65 & 0.48 / 0.55 & 0.69 / 0.71 & 0.79 / 0.77 & 0.84 / 0.69 & 0.77 / 0.64 & 0.80 / 0.62 & 0.76 / 0.50 \\
Qwen 3B & HumanEval & 0.44 / 0.80 & 0.47 / 0.53 & 0.68 / 0.69 & 0.72 / 0.71 & 0.80 / 0.69 & 0.77 / 0.65 & 0.72 / 0.65 & 0.68 / 0.46 \\
Qwen 7B & HumanEval & 0.54 / 0.86 & 0.46 / 0.51 & 0.67 / 0.76 & 0.69 / 0.81 & 0.80 / 0.71 & 0.84 / 0.56 & 0.75 / 0.62 & 0.69 / 0.43 \\
Qwen 14B & HumanEval & 0.51 / 0.88 & 0.48 / 0.50 & 0.71 / 0.78 & 0.70 / 0.68 & 0.90 / 0.71 & 0.87 / 0.86 & 0.78 / 0.52 & 0.74 / 0.44 \\
DeepSeek 6.7B & HumanEval & 0.41 / 0.75 & 0.46 / 0.58 & 0.59 / 0.70 & 0.75 / 0.83 & 0.86 / 0.60 & 0.78 / 0.60 & 0.76 / 0.67 & 0.73 / 0.43 \\
CodeLlama 7B & HumanEval & 0.30 / 0.39 & 0.48 / 0.64 & 0.64 / 0.87 & 0.80 / 0.77 & 0.80 / 0.61 & 0.71 / 0.61 & 0.68 / 0.69 & 0.66 / 0.54 \\
Qwen 1.5B & MBPP & 0.49 / 0.59 & 0.60 / 0.63 & 0.75 / 0.81 & 0.75 / 0.83 & 0.81 / 0.62 & 0.73 / 0.64 & 0.65 / 0.62 & 0.55 / 0.41 \\
Qwen 3B & MBPP & 0.52 / 0.65 & 0.57 / 0.55 & 0.74 / 0.70 & 0.74 / 0.84 & 0.86 / 0.54 & 0.72 / 0.50 & 0.58 / 0.59 & 0.53 / 0.47 \\
Qwen 7B & MBPP & 0.55 / 0.73 & 0.56 / 0.64 & 0.74 / 0.85 & 0.66 / 0.91 & 0.82 / 0.63 & 0.72 / 0.59 & 0.62 / 0.67 & 0.52 / 0.33 \\
Qwen 14B & MBPP & 0.63 / 0.73 & 0.58 / 0.62 & 0.75 / 0.84 & 0.76 / 0.89 & 0.84 / 0.68 & 0.65 / 0.54 & 0.60 / 0.63 & 0.44 / 0.40 \\
DeepSeek 6.7B & MBPP & 0.49 / 0.60 & 0.56 / 0.63 & 0.72 / 0.76 & 0.79 / 0.87 & 0.84 / 0.66 & 0.69 / 0.62 & 0.66 / 0.62 & 0.56 / 0.41 \\
CodeLlama 7B & MBPP & 0.39 / 0.45 & 0.57 / 0.67 & 0.71 / 0.85 & 0.82 / 0.82 & 0.76 / 0.70 & 0.63 / 0.68 & 0.57 / 0.61 & 0.53 / 0.40 \\
\bottomrule
\end{tabular}
}
\caption{Failure profile, base / instruct. \emph{Assertion share}: share of the failed attempts that fail on an assertion (a plain wrong answer).
\emph{Mostly passed} and \emph{mostly failed}: mixed tasks with a pass rate above and below 0.5.}
\label{tab:failures}
\end{table}

\clearpage
\section{Depth of the read-out and pooled AUROC}
\label{app:depth}

\begin{figure}[h]
\centering
\includegraphics[width=0.78\linewidth]{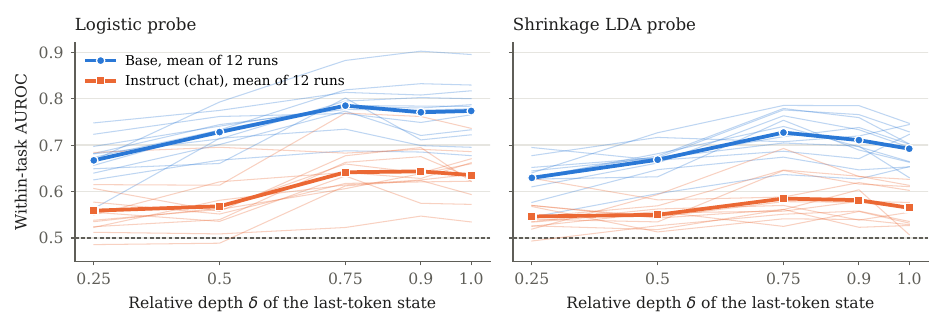}
\caption{Within-task AUROC at five relative depths, for the two probe types. Thin lines: the 24 main runs. Thick lines: means.
The base models are above the instruct models at all depths from 0.5, so no choice of layer removes the gap.}
\label{fig:depth}
\end{figure}

\begin{table}[h]
\centering\footnotesize
\setlength{\tabcolsep}{4pt}
\resizebox{\ifdim\width>\linewidth\linewidth\else\width\fi}{!}{\begin{tabular}{lll rrrrr rrrrr}
\toprule
 & & & \multicolumn{5}{c}{Logistic probe, depth $\delta$} & \multicolumn{5}{c}{Shrinkage LDA, depth $\delta$} \\
\cmidrule(lr){4-8}\cmidrule(lr){9-13}
Model & Kind & Data & 0.25 & 0.5 & 0.75 & 0.9 & 1.0 & 0.25 & 0.5 & 0.75 & 0.9 & 1.0 \\
\midrule
Qwen2.5 1.5B & Base & HumanEval & 0.67 & 0.73 & 0.79 & 0.78 & 0.78 & 0.61 & 0.66 & 0.76 & 0.73 & 0.70 \\
Qwen2.5 1.5B & Instr. & HumanEval & 0.52 & 0.54 & 0.66 & 0.68 & 0.63 & 0.54 & 0.53 & 0.65 & 0.62 & 0.61 \\
Qwen2.5 1.5B & Base & MBPP & 0.64 & 0.70 & 0.77 & 0.72 & 0.73 & 0.63 & 0.68 & 0.74 & 0.70 & 0.66 \\
Qwen2.5 1.5B & Instr. & MBPP & 0.56 & 0.54 & 0.63 & 0.57 & 0.57 & 0.57 & 0.55 & 0.58 & 0.58 & 0.56 \\
Qwen2.5 3B & Base & HumanEval & 0.68 & 0.71 & 0.79 & 0.80 & 0.80 & 0.63 & 0.67 & 0.78 & 0.77 & 0.73 \\
Qwen2.5 3B & Instr. & HumanEval & 0.61 & 0.56 & 0.68 & 0.69 & 0.62 & 0.55 & 0.57 & 0.65 & 0.63 & 0.61 \\
Qwen2.5 3B & Base & MBPP & 0.65 & 0.66 & 0.80 & 0.71 & 0.72 & 0.63 & 0.63 & 0.75 & 0.69 & 0.66 \\
Qwen2.5 3B & Instr. & MBPP & 0.51 & 0.51 & 0.52 & 0.55 & 0.53 & 0.53 & 0.56 & 0.52 & 0.56 & 0.53 \\
Qwen2.5 7B & Base & HumanEval & 0.66 & 0.73 & 0.82 & 0.83 & 0.83 & 0.63 & 0.68 & 0.78 & 0.76 & 0.70 \\
Qwen2.5 7B & Instr. & HumanEval & 0.54 & 0.56 & 0.66 & 0.64 & 0.67 & 0.57 & 0.54 & 0.56 & 0.60 & 0.51 \\
Qwen2.5 7B & Base & MBPP & 0.68 & 0.74 & 0.78 & 0.78 & 0.78 & 0.65 & 0.67 & 0.72 & 0.74 & 0.70 \\
Qwen2.5 7B & Instr. & MBPP & 0.49 & 0.49 & 0.61 & 0.62 & 0.59 & 0.57 & 0.51 & 0.54 & 0.54 & 0.53 \\
Qwen2.5 14B & Base & HumanEval & 0.67 & 0.79 & 0.88 & 0.90 & 0.89 & 0.64 & 0.73 & 0.79 & 0.78 & 0.75 \\
Qwen2.5 14B & Instr. & HumanEval & 0.61 & 0.61 & 0.77 & 0.76 & 0.74 & 0.52 & 0.59 & 0.69 & 0.63 & 0.63 \\
Qwen2.5 14B & Base & MBPP & 0.70 & 0.74 & 0.78 & 0.78 & 0.79 & 0.64 & 0.67 & 0.70 & 0.70 & 0.63 \\
Qwen2.5 14B & Instr. & MBPP & 0.52 & 0.58 & 0.61 & 0.62 & 0.64 & 0.49 & 0.53 & 0.55 & 0.56 & 0.54 \\
DeepSeek 6.7B & Base & HumanEval & 0.75 & 0.77 & 0.81 & 0.81 & 0.82 & 0.68 & 0.72 & 0.71 & 0.72 & 0.74 \\
DeepSeek 6.7B & Instr. & HumanEval & 0.54 & 0.56 & 0.61 & 0.64 & 0.66 & 0.53 & 0.55 & 0.56 & 0.58 & 0.58 \\
DeepSeek 6.7B & Base & MBPP & 0.72 & 0.76 & 0.77 & 0.75 & 0.77 & 0.69 & 0.67 & 0.69 & 0.67 & 0.72 \\
DeepSeek 6.7B & Instr. & MBPP & 0.55 & 0.62 & 0.64 & 0.63 & 0.66 & 0.54 & 0.56 & 0.57 & 0.54 & 0.56 \\
CodeLlama 7B & Base & HumanEval & 0.56 & 0.71 & 0.73 & 0.70 & 0.70 & 0.54 & 0.60 & 0.64 & 0.63 & 0.65 \\
CodeLlama 7B & Instr. & HumanEval & 0.58 & 0.55 & 0.62 & 0.62 & 0.62 & 0.53 & 0.52 & 0.56 & 0.52 & 0.53 \\
CodeLlama 7B & Base & MBPP & 0.63 & 0.67 & 0.69 & 0.68 & 0.68 & 0.58 & 0.65 & 0.67 & 0.65 & 0.65 \\
CodeLlama 7B & Instr. & MBPP & 0.68 & 0.70 & 0.68 & 0.69 & 0.69 & 0.63 & 0.58 & 0.59 & 0.62 & 0.60 \\
\bottomrule
\end{tabular}
}
\caption{Within-task AUROC for each depth and probe type (the model reads its own attempts).}
\label{tab:depth}
\end{table}

\begin{figure}[h]
\centering
\includegraphics[width=0.36\linewidth]{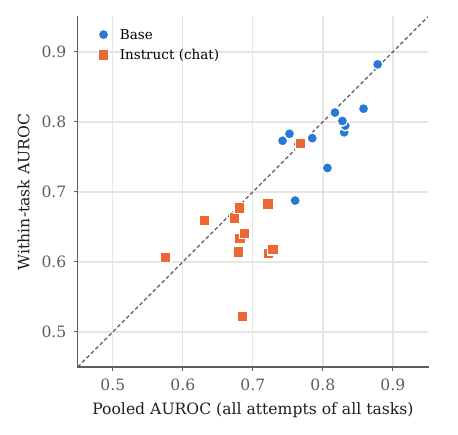}
\caption{Pooled against within-task AUROC for the 24 main runs. A pooled score also contains task difficulty.
For several instruct runs the pooled AUROC is much higher than the within-task AUROC.}
\label{fig:pooled}
\end{figure}

\paragraph{Mean pooling.}
Table~\ref{tab:meanpool} repeats the main comparison with the mean over all tokens at $\delta=0.75$ as the feature.
The gap is smaller and it stays: the mean is \mpMeanGap{} (last token: \meanGap), and \mpNGap{} of 12 comparisons pass the rule (last token: \nGap).
On shared mixed tasks the mean is \mpMeanGapShared{} and \mpNGapShared{} of 12 pass (last token: \meanGapShared{} and \nGapShared).
The change is not the same in all runs. For the instruct models the difference between mean pooling and the last token is
\mpInstMin{} to \mpInstMax, and its interval is above zero in \mpInstNPositive{} of 12 runs.
For the base models it is \mpBaseMin{} to \mpBaseMax, with no interval above zero.
The gap goes away only in three HumanEval comparisons (Qwen 7B, DeepSeek 6.7B and CodeLlama 7B). In Qwen 3B and Qwen 14B on HumanEval it becomes larger.

The cross-reading pattern is the same with mean pooling. The base model reads instruct-written programs at \mpCrossBIMin{} to \mpCrossBIMax{}
(mean \mpMeanCellBaseReadsInstruct) and its own programs at \mpCrossBBMin{} to \mpCrossBBMax{} (mean \mpMeanCellBaseReadsBase);
the instruct model reads base-written programs at a mean of \mpMeanCellInstructReadsBase.
The signal still follows the writer. We do not have an explanation for the difference between HumanEval and MBPP.
A last-token state can lose information that is still present at earlier tokens, so a reader of chat-format output should test the two read-outs.

\begin{table}[h]
\centering\footnotesize
\setlength{\tabcolsep}{4pt}
\resizebox{\ifdim\width>\linewidth\linewidth\else\width\fi}{!}{\begin{tabular}{ll rr lll rrrr}
\toprule
 & & \multicolumn{2}{c}{Own attempts} & \multicolumn{2}{c}{Base $-$ instruct} & Instruct: mean pool & \multicolumn{4}{c}{Cross-reading, mean pool} \\
\cmidrule(lr){3-4}\cmidrule(lr){5-6}\cmidrule(lr){8-11}
Pair & Data & Base & Instr. & all mixed & shared mixed & $-$ last token & B$\to$B & I$\to$B & B$\to$I & I$\to$I \\
\midrule
Qwen 1.5B & HumanEval & 0.74 & 0.67 & \textbf{+0.07} {\scriptsize[0.00,\,+0.14]} & +0.06 {\scriptsize[$-$0.03,\,+0.14]} & +0.01 {\scriptsize[$-$0.06,\,+0.08]} & 0.74 & 0.75 & 0.66 & 0.67 \\
Qwen 3B & HumanEval & 0.80 & 0.61 & \textbf{+0.19} {\scriptsize[+0.10,\,+0.28]} & \textbf{+0.16} {\scriptsize[+0.05,\,+0.26]} & $-$0.07 {\scriptsize[$-$0.17,\,+0.02]} & 0.80 & 0.78 & 0.59 & 0.61 \\
Qwen 7B & HumanEval & 0.80 & 0.75 & +0.05 {\scriptsize[$-$0.06,\,+0.17]} & +0.03 {\scriptsize[$-$0.11,\,+0.18]} & +0.09 {\scriptsize[$-$0.07,\,+0.24]} & 0.80 & 0.84 & 0.69 & 0.75 \\
Qwen 14B & HumanEval & 0.84 & 0.69 & \textbf{+0.15} {\scriptsize[+0.03,\,+0.29]} & +0.14 {\scriptsize[$-$0.03,\,+0.31]} & $-$0.08 {\scriptsize[$-$0.21,\,+0.06]} & 0.84 & 0.87 & 0.66 & 0.69 \\
DeepSeek 6.7B & HumanEval & 0.78 & 0.73 & +0.05 {\scriptsize[$-$0.02,\,+0.14]} & +0.06 {\scriptsize[$-$0.03,\,+0.17]} & +0.12 {\scriptsize[0.00,\,+0.23]} & 0.78 & 0.82 & 0.67 & 0.73 \\
CodeLlama 7B & HumanEval & 0.72 & 0.67 & +0.06 {\scriptsize[$-$0.03,\,+0.14]} & +0.05 {\scriptsize[$-$0.05,\,+0.14]} & +0.05 {\scriptsize[$-$0.05,\,+0.15]} & 0.72 & 0.73 & 0.66 & 0.67 \\
Qwen 1.5B & MBPP & 0.76 & 0.61 & \textbf{+0.15} {\scriptsize[+0.07,\,+0.22]} & \textbf{+0.10} {\scriptsize[+0.03,\,+0.19]} & $-$0.02 {\scriptsize[$-$0.10,\,+0.07]} & 0.76 & 0.74 & 0.64 & 0.61 \\
Qwen 3B & MBPP & 0.75 & 0.61 & \textbf{+0.14} {\scriptsize[+0.06,\,+0.21]} & \textbf{+0.11} {\scriptsize[+0.02,\,+0.21]} & +0.09 {\scriptsize[0.00,\,+0.17]} & 0.75 & 0.76 & 0.62 & 0.61 \\
Qwen 7B & MBPP & 0.78 & 0.67 & \textbf{+0.11} {\scriptsize[+0.01,\,+0.22]} & +0.09 {\scriptsize[$-$0.01,\,+0.19]} & +0.05 {\scriptsize[$-$0.05,\,+0.17]} & 0.78 & 0.78 & 0.62 & 0.67 \\
Qwen 14B & MBPP & 0.78 & 0.63 & \textbf{+0.15} {\scriptsize[+0.05,\,+0.26]} & +0.10 {\scriptsize[0.00,\,+0.21]} & +0.01 {\scriptsize[$-$0.10,\,+0.12]} & 0.78 & 0.81 & 0.61 & 0.63 \\
DeepSeek 6.7B & MBPP & 0.80 & 0.68 & \textbf{+0.13} {\scriptsize[+0.05,\,+0.21]} & +0.06 {\scriptsize[$-$0.02,\,+0.15]} & +0.04 {\scriptsize[$-$0.05,\,+0.12]} & 0.80 & 0.80 & 0.69 & 0.68 \\
CodeLlama 7B & MBPP & 0.68 & 0.66 & +0.02 {\scriptsize[$-$0.05,\,+0.10]} & $-$0.04 {\scriptsize[$-$0.12,\,+0.04]} & $-$0.02 {\scriptsize[$-$0.09,\,+0.06]} & 0.68 & 0.67 & 0.66 & 0.66 \\
\midrule
\emph{Mean; pass the rule} &  & 0.77 & 0.66 & +0.11; 8/12 & +0.08; 3/12 & +0.02 & 0.77 & 0.78 & 0.65 & 0.66 \\
\bottomrule
\end{tabular}
}
\caption{The mean-pooled read-out (mean over all tokens at $\delta=0.75$, logistic probe). Within-task AUROC on own attempts, the difference
base minus instruct with its 95\% interval (bold: passes the rule of Eq.~\ref{eq:rule-gap}), the paired difference between mean pooling and the
last token for the instruct model, and the four cross-reading cells.}
\label{tab:meanpool}
\end{table}

\section{Geometry of the hidden states}
\label{app:geometry}

For the states $\bm{X}\in\R^{N\times d}$ of one cell at $\delta=0.75$, with singular values $\sigma_i$ of the centred matrix and
variance shares $p_i=\sigma_i^2/\sum_j\sigma_j^2$, we compute the effective rank $\exp(-\sum_i p_i\log p_i)$,
the anisotropy (the mean cosine between two different states), and the Mahalanobis distance between the class centroids,
\begin{equation}
D = \sqrt{(\bm{m}_1-\bm{m}_0)^{\top}\hat{\bm{\Sigma}}_{\mathrm{LW}}^{-1}(\bm{m}_1-\bm{m}_0)},
\end{equation}
with the Ledoit--Wolf estimate of the within-class covariance. These statistics are pooled over tasks, so they also contain task difficulty.
They are descriptive only.
The distance $D$ is larger for instruct-written programs in several pairs (for example Qwen 7B), although the within-task AUROC is lower.
This is not a contradiction. An instruct model passes most tasks completely, so its failed attempts come from a small number of hard tasks.
The two centroids are then far apart because they contain different tasks, and this says nothing about attempts of the same task.

\begin{table}[h]
\centering\footnotesize
\resizebox{\ifdim\width>\linewidth\linewidth\else\width\fi}{!}{\begin{tabular}{ll cc cccc}
\toprule
 & & Effective rank & Anisotropy & \multicolumn{4}{c}{Mahalanobis distance of the fail and pass centroids} \\
\cmidrule(lr){5-8}
Pair & Data & base / instr. & base / instr. & B$\to$B & I$\to$B & B$\to$I & I$\to$I \\
\midrule
Qwen 1.5B & HumanEval & 60 / 46 & 0.89 / 0.90 & 4.34 & 4.43 & 4.06 & 4.00 \\
Qwen 3B & HumanEval & 62 / 51 & 0.89 / 0.91 & 4.08 & 4.20 & 5.23 & 5.26 \\
Qwen 7B & HumanEval & 68 / 55 & 0.83 / 0.86 & 5.76 & 6.75 & 12.98 & 13.93 \\
Qwen 14B & HumanEval & 72 / 66 & 0.83 / 0.84 & 7.13 & 9.20 & 13.91 & 16.55 \\
DeepSeek 6.7B & HumanEval & 86 / 84 & 0.79 / 0.82 & 6.09 & 7.52 & 10.43 & 11.44 \\
CodeLlama 7B & HumanEval & 90 / 86 & 0.82 / 0.84 & 4.97 & 5.35 & 8.34 & 8.86 \\
Qwen 1.5B & MBPP & 56 / 50 & 0.87 / 0.92 & 3.85 & 3.75 & 5.35 & 5.23 \\
Qwen 3B & MBPP & 54 / 51 & 0.90 / 0.93 & 4.46 & 4.35 & 5.26 & 5.32 \\
Qwen 7B & MBPP & 60 / 53 & 0.83 / 0.87 & 6.08 & 6.47 & 11.90 & 12.84 \\
Qwen 14B & MBPP & 78 / 69 & 0.83 / 0.87 & 7.73 & 9.33 & 13.60 & 14.43 \\
DeepSeek 6.7B & MBPP & 96 / 108 & 0.80 / 0.83 & 5.63 & 6.67 & 9.81 & 10.77 \\
CodeLlama 7B & MBPP & 111 / 96 & 0.82 / 0.84 & 5.04 & 5.38 & 8.80 & 9.80 \\
\bottomrule
\end{tabular}
}
\caption{Geometry statistics at $\delta=0.75$. Effective rank and anisotropy are for each model on its own attempts.}
\label{tab:geometry}
\end{table}

\section{Shrinkage LDA through the Gram matrix}
\label{app:lda}

There are more dimensions than attempts in most cells ($N\approx2600$ to $3900$, $d$ up to 5120), so we do not invert the $d\times d$ covariance.
Let $\bm{X}_c\in\R^{N\times d}$ be the standardised states with the mean of their class removed. Then
$\hat{\bm{\Sigma}}_\alpha = a\,\bm{X}_c^{\top}\bm{X}_c + r\,\bm{I}_d$ with $a=(1-\alpha)/N$ and $r=\alpha\,\mathrm{tr}(\bm{S})/d$.
With $\bm{g}=\bm{m}_1-\bm{m}_0$, the Woodbury identity gives
\begin{equation}
\bm{w} = \hat{\bm{\Sigma}}_\alpha^{-1}\bm{g} = \frac{1}{r}\Bigl(\bm{g} - \bm{X}_c^{\top}\bigl(\bm{X}_c\bm{X}_c^{\top} + \tfrac{r}{a}\bm{I}_N\bigr)^{-1}\bm{X}_c\,\bm{g}\Bigr),
\end{equation}
which needs one $N\times N$ linear system. The probability is $\sigma(\bm{w}^{\top}\tilde{\bm{x}}+b)$.

\section{A qualitative example}
\label{app:example}

Task HumanEval/155 asks for the number of even and odd digits of an integer. We chose this example by hand, because it is short and mixed for the two Qwen 7B models.
It illustrates the pattern and it is not evidence for it.
The base model fails 10 of 16 attempts in four different ways. Four of them crash on the minus sign and one does not call the function \texttt{tuple} correctly:
these are slips. The instruct model fails 4 of 16 attempts, and all four are the same program up to the order of two lines.
It is clean code with one wrong idea: the loop does not run for the input 0.

\noindent
\begin{minipage}[t]{0.48\linewidth}
\textbf{Base model, three of the failed attempts}
\begin{lstlisting}
# 4 attempts. ValueError: invalid literal for int(): '-'
def even_odd_count(num):
    even = 0
    odd = 0
    for i in str(num):
        if int(i) % 2 == 0:
            even += 1
        else:
            odd += 1
    return (even, odd)

# 1 attempt. TypeError: tuple expected at most 1 argument
def even_odd_count(num):
    return tuple(len(list(filter(lambda x: x % 2 == 0,
        map(int, str(abs(num)))))),
        len(list(filter(lambda x: x % 2 != 0,
        map(int, str(abs(num)))))))

# 1 attempt. AssertionError (unfinished stub)
def even_odd_count(num):
    pass
\end{lstlisting}
\end{minipage}\hfill
\begin{minipage}[t]{0.48\linewidth}
\textbf{Instruct model (chat format), all four failed attempts}
\begin{lstlisting}
# 4 attempts. AssertionError: returns (0, 0) for num = 0
def even_odd_count(num):
    num = abs(num)
    even_count = 0
    odd_count = 0
    while num > 0:
        digit = num % 10
        if digit % 2 == 0:
            even_count += 1
        else:
            odd_count += 1
        num //= 10
    return (even_count, odd_count)
\end{lstlisting}
\textbf{Instruct model, the most frequent passing attempt}
\begin{lstlisting}
# 7 attempts
def even_odd_count(num):
    even_count = 0
    odd_count = 0
    for digit in str(abs(num)):
        if int(digit) % 2 == 0:
            even_count += 1
        else:
            odd_count += 1
    return (even_count, odd_count)
\end{lstlisting}
\end{minipage}

\smallskip\noindent
The base model also writes the \texttt{while} program (4 of its 10 failures). The difference is that the base model has other, visibly broken failures next to it.
This one task looks like ``slips against one wrong idea''. The labelled sample of Appendix~\ref{app:taxonomy} shows that this is not the general pattern.

\section{Direct tests of the failure types}
\label{app:taxonomy}

\paragraph{Protocol.}
The protocol was written to a configuration file before the sample was drawn (\texttt{configs/a6\_failure\_taxonomy.yaml}).
We sampled failed attempts at random, at most one for each run and task, with no filter on the kind of failure.
Each item showed the task prompt, the tests, the failed program in the standard form of Section~\ref{sec:method}, the error message and the
reference solution. The order was random and the writer was hidden until all labels were saved.
\emph{Slip}: the approach matches the task, but the code is locally broken (syntax error, undefined name, wrong call, off-by-one,
a forgotten edge case, unfinished code, wrong return type).
\emph{Misconception}: complete code that runs, for a different rule or algorithm than the task requires.
\emph{Other}: no decision possible, or the test or task is ambiguous.
Support for the specific form of H2 was defined as a difference in the misconception share of at least 0.15 with a 95\% interval that excludes zero.
\textbf{The labeller was an LLM assistant (Claude), not a human expert.} A second pass by a new instance of the same model on \taxRelabelN{} items
agreed in \taxAgree\% of the items (Cohen's $\kappa=\taxKappa$). Programs that do not parse keep their raw text, so the blinding is not perfect.

\begin{table}[h]
\centering\footnotesize
\resizebox{\ifdim\width>\linewidth\linewidth\else\width\fi}{!}{\begin{tabular}{l llll}
\toprule
Writer of the failed attempt & Slip & Misconception & Other & Clean program \\
\midrule
Base & 0.53 {\scriptsize[0.37,\,0.67]} {\scriptsize(21/40)} & 0.35 {\scriptsize[0.22,\,0.50]} {\scriptsize(14/40)} & 0.12 {\scriptsize[0.05,\,0.26]} {\scriptsize(5/40)} & 0.75 {\scriptsize[0.60,\,0.86]} {\scriptsize(30/40)} \\
Instruct, chat format & 0.40 {\scriptsize[0.26,\,0.55]} {\scriptsize(16/40)} & 0.33 {\scriptsize[0.20,\,0.48]} {\scriptsize(13/40)} & 0.28 {\scriptsize[0.16,\,0.43]} {\scriptsize(11/40)} & 0.75 {\scriptsize[0.60,\,0.86]} {\scriptsize(30/40)} \\
Qwen 7B instruct, completion format & 0.50 {\scriptsize[0.35,\,0.65]} {\scriptsize(20/40)} & 0.35 {\scriptsize[0.22,\,0.50]} {\scriptsize(14/40)} & 0.15 {\scriptsize[0.07,\,0.29]} {\scriptsize(6/40)} & 0.68 {\scriptsize[0.52,\,0.80]} {\scriptsize(27/40)} \\
\bottomrule
\end{tabular}
}
\caption{Labels of \taxItems{} failed attempts: share with 95\% Wilson interval and counts. \emph{Clean program}: parses, does not crash, fails on an assertion only.}
\label{tab:taxonomy}
\end{table}

\begin{table}[h]
\centering\footnotesize
\begin{tabular}{ll rr lc}
\toprule
Attempts & Measure & Base & Instruct (chat) & Instruct $-$ base & Predicted direction \\
\midrule
Failed & Two attempts are identical & 0.11 & 0.27 & +0.16 {\scriptsize[+0.09,\,+0.24]} & 11/12 \\
Failed & Attempt has an exact duplicate & 0.30 & 0.54 & +0.24 {\scriptsize[+0.13,\,+0.35]} & 11/12 \\
Failed & Distinct programs / attempts & 0.80 & 0.60 & $-$0.20 {\scriptsize[$-$0.29,\,$-$0.11]} & 11/12 \\
Failed & Text similarity of two attempts & 0.59 & 0.75 & +0.16 {\scriptsize[+0.11,\,+0.21]} & 12/12 \\
\midrule
Passed & Two attempts are identical & 0.23 & 0.47 & +0.24 {\scriptsize[+0.15,\,+0.33]} & 11/12 \\
Passed & Attempt has an exact duplicate & 0.48 & 0.79 & +0.31 {\scriptsize[+0.22,\,+0.39]} & 12/12 \\
Passed & Distinct programs / attempts & 0.64 & 0.36 & $-$0.28 {\scriptsize[$-$0.36,\,$-$0.21]} & 12/12 \\
Passed & Text similarity of two attempts & 0.73 & 0.84 & +0.12 {\scriptsize[+0.07,\,+0.16]} & 11/12 \\
\midrule
Failed $-$ passed & Two attempts are identical &  &  & $-$0.08 {\scriptsize[$-$0.13,\,$-$0.02]} & 3/12 \\
Failed $-$ passed & Attempt has an exact duplicate &  &  & $-$0.07 {\scriptsize[$-$0.15,\,+0.01]} & 4/12 \\
Failed $-$ passed & Distinct programs / attempts &  &  & +0.09 {\scriptsize[+0.02,\,+0.15]} & 3/12 \\
Failed $-$ passed & Text similarity of two attempts &  &  & +0.05 {\scriptsize[+0.02,\,+0.08]} & 10/12 \\
\bottomrule
\end{tabular}

\caption{Repetition among the attempts of one task on normalised code (mean over tasks, then over the 12 comparisons; 95\% $t$ intervals over the
12 comparisons, which are not fully independent). \emph{Predicted direction}: number of comparisons where the instruct model repeats more
(top and middle), or where the increase is larger for failed than for passed attempts (bottom).}
\label{tab:repetition}
\end{table}

\section{Distance of a failed attempt to a passing attempt}
\label{app:distance}

The protocol and the rules were fixed before the analysis (\texttt{configs/a9\_edit\_distance.yaml}).
For each failed attempt of a mixed task we compute the Levenshtein distance, in Python tokens of the normalised code, to the nearest passing
attempt of the same task and run. Table~\ref{tab:distance} gives the within-task AUROC for strata of this distance, pooled over the runs.
The rule ``distance explains the gap'' had three criteria: the gap inside the strata falls below half of the full gap (\distRefGap);
base failures in the nearest stratum are as hard to detect as instruct failures; and the coefficient of the writer in a linear regression over all fail--pass pairs
(a linear probability model with tasks weighted equally and a bootstrap over tasks) falls by half when the distance is added. \distCriteria{} of the three criteria hold.
The writer effect falls by \distShrink\% with the distance, by \distShrinkPos\% when the position of the first changed token is added,
and by \distShrinkAll\% when the number of passing attempts and the program length are added too.
Mean pooling helps the nearest failures a little more than the farthest (difference \distPoolSmallLarge), which agrees with the result of Appendix~\ref{app:depth}.
One unplanned observation: \distShortBase\% of the base failures have at most half the tokens of their nearest pass (stubs and unfinished code),
against \distShortInst\% of the instruct failures. These are very easy to detect, but the gap is nearly the same without them.

\begin{table}[h]
\centering\footnotesize
\begin{tabular}{l rrl rrl}
\toprule
 & \multicolumn{3}{c}{Last token} & \multicolumn{3}{c}{Mean pool} \\
\cmidrule(lr){2-4}\cmidrule(lr){5-7}
Failed attempts & Base & Instruct & Gap & Base & Instruct & Gap \\
\midrule
All failed attempts & 0.78 {\scriptsize(1559)} & 0.64 {\scriptsize(780)} & +0.15 {\scriptsize[+0.12,\,+0.17]} & 0.77 {\scriptsize(1559)} & 0.66 {\scriptsize(780)} & +0.11 {\scriptsize[+0.09,\,+0.14]} \\
\midrule
1 to 3 tokens from a pass & 0.67 {\scriptsize(307)} & 0.56 {\scriptsize(189)} & +0.11 {\scriptsize[+0.04,\,+0.17]} & 0.68 {\scriptsize(307)} & 0.62 {\scriptsize(189)} & +0.06 {\scriptsize[0.00,\,+0.13]} \\
4 to 15 tokens & 0.74 {\scriptsize(881)} & 0.62 {\scriptsize(419)} & +0.12 {\scriptsize[+0.08,\,+0.16]} & 0.74 {\scriptsize(881)} & 0.65 {\scriptsize(419)} & +0.10 {\scriptsize[+0.06,\,+0.13]} \\
16 or more tokens & 0.78 {\scriptsize(1247)} & 0.63 {\scriptsize(522)} & +0.16 {\scriptsize[+0.12,\,+0.19]} & 0.76 {\scriptsize(1247)} & 0.64 {\scriptsize(522)} & +0.11 {\scriptsize[+0.08,\,+0.15]} \\
Does not parse & 0.92 {\scriptsize(240)} & 0.84 {\scriptsize(47)} & +0.08 {\scriptsize[+0.01,\,+0.17]} & 0.87 {\scriptsize(240)} & 0.79 {\scriptsize(47)} & +0.07 {\scriptsize[$-$0.03,\,+0.18]} \\
\bottomrule
\end{tabular}

\caption{Within-task AUROC by the distance of the failed attempt to the nearest passing attempt of its task (own reader, logistic probe,
$\delta=0.75$; number of tasks in parentheses; gap with 95\% task-bootstrap interval). The gap between base and instruct writers stays in each stratum.}
\label{tab:distance}
\end{table}

\section{Share of the test assertions that a failed attempt passes}
\label{app:partial}

The protocol and the rules were fixed before the analysis (\texttt{configs/a8\_partial\_pass.yaml}).
The test of a task is split into its assertions, and each attempt runs against each assertion in a separate process.
``All assertions pass'' agrees with the original label for all but \partMismatch{} of the \nAttempts{} attempts.
HumanEval tasks have 1 to 26 assertions (median 7). Nearly all MBPP tasks have 3, so the share is coarse there (\partInstMBPP{} against \partBaseMBPP{} on average).
Table~\ref{tab:partial} gives the within-task AUROC for three groups of failed attempts, pooled over the 24 main runs.
The claim ``instruct failures are more nearly right'' is \partVerdictA. The claim ``this explains the gap'' is \partVerdictB:
the gap inside the groups is as large as the full gap, and in a regression over all fail--pass pairs the coefficient of the writer falls by \partShrink\% when the share is added.
The groups are defined by an outcome of the program, so this split describes the gap and is not a causal analysis.

\begin{table}[h]
\centering\footnotesize
\begin{tabular}{l lll c}
\toprule
Failed attempts & Base & Instruct (chat) & Gap & Share of failures, base / instr. \\
\midrule
All failed attempts & 0.78 {\scriptsize[0.77,\,0.80]} & 0.63 {\scriptsize[0.61,\,0.66]} & +0.15 {\scriptsize[+0.12,\,+0.18]} & 1.00 / 1.00 \\
\midrule
Passes no assertion & 0.82 {\scriptsize[0.80,\,0.84]} & 0.67 {\scriptsize[0.63,\,0.71]} & +0.15 {\scriptsize[+0.11,\,+0.19]} & 0.63 / 0.51 \\
Passes up to half & 0.73 {\scriptsize[0.70,\,0.77]} & 0.61 {\scriptsize[0.56,\,0.66]} & +0.12 {\scriptsize[+0.07,\,+0.18]} & 0.19 / 0.21 \\
Passes more than half & 0.70 {\scriptsize[0.67,\,0.73]} & 0.58 {\scriptsize[0.53,\,0.62]} & +0.12 {\scriptsize[+0.07,\,+0.18]} & 0.19 / 0.28 \\
\bottomrule
\end{tabular}

\caption{Within-task AUROC by the share of test assertions that the failed attempt passes (own reader, logistic probe, $\delta=0.75$, 95\% task-bootstrap intervals).
Last column: share of the failed attempts in each group. Tasks with one assertion are left out.}
\label{tab:partial}
\end{table}

\section{Failures in the largest group of similar attempts}
\label{app:consensus}

The rules were fixed before the analysis (\texttt{configs/a15\_consensus\_errors.yaml}). Two attempts of a task are linked if their normalised token sequences differ by at most 3 tokens,
and the groups are the connected sets. A failed attempt is in the \emph{largest group} if that group has at least 4 of the 16 attempts, in a \emph{small group} if it has a near copy outside the largest group, and \emph{alone} otherwise.
The largest group holds \consModalInst{} of the attempts of a mixed task for instruct models and \consModalBase{} for base models.
A score that uses only the group size (small group = high risk) has a within-task AUROC of \consDetBase{} for base and \consDetInst{} for instruct, so it does not show the gap.
Table~\ref{tab:consensus} gives the probe by group. By the rules the hypothesis is \consVerdict. The result is the same for identical text, for links of 1 and 8 tokens,
and for groups formed from the test outcomes of the attempts. Text groups do not join two programs that have the same wrong idea in different words; the groups from test outcomes do, and they agree.

\begin{table}[h]
\centering\footnotesize
\begin{tabular}{l lll c}
\toprule
Failed attempt is & Base & Instruct (chat) & Gap & Share of failures, base / instr. \\
\midrule
All failed attempts & 0.78 {\scriptsize[0.77,\,0.80]} & 0.64 {\scriptsize[0.61,\,0.66]} & +0.15 {\scriptsize[+0.12,\,+0.18]} & 1.00 / 1.00 \\
\midrule
Alone in its task & 0.77 {\scriptsize[0.75,\,0.79]} & 0.65 {\scriptsize[0.62,\,0.69]} & +0.12 {\scriptsize[+0.08,\,+0.15]} & 0.63 / 0.48 \\
In a small group & 0.82 {\scriptsize[0.79,\,0.84]} & 0.61 {\scriptsize[0.56,\,0.66]} & +0.21 {\scriptsize[+0.16,\,+0.25]} & 0.20 / 0.25 \\
In the largest group & 0.78 {\scriptsize[0.75,\,0.82]} & 0.62 {\scriptsize[0.57,\,0.68]} & +0.16 {\scriptsize[+0.10,\,+0.22]} & 0.17 / 0.27 \\
\bottomrule
\end{tabular}

\caption{Within-task AUROC by the place of the failed attempt among the attempts of its task (own reader, logistic probe, $\delta=0.75$, 95\% task-bootstrap intervals).
Last column: share of the failed attempts in each group.}
\label{tab:consensus}
\end{table}

\section{Grading with stricter tests}
\label{app:strict}

The rule was fixed before any program was graded again (\texttt{configs/a13\_strict\_tests.yaml}): stricter grading explains the gap if the gap falls below 0.05 or loses at least half of its size.
The task set is the \strictTasksHE{} HumanEval tasks and the \strictTasksMBPP{} of our \strictTasksMBPPOurs{} MBPP tasks that have a stricter test with a reference solution that passes it (\strictAttempts{} attempts).
On the original inputs our grader agrees with the stored labels for 99.4\% of the attempts.
The comparison uses the saved out-of-fold scores, so the probe was trained with the original labels; a probe trained on the stricter labels with the same procedure agrees
(pooled gap \strictGapOldRefit{} with the original and \strictGapPlusRefit{} with the stricter labels on this task set, \strictNPlusRefit{} of 12 pass the rule).
Table~\ref{tab:strict} gives all comparisons. With the stricter labels the within-task AUROC is \strictBasePlus{} for base and \strictInstPlus{} for instruct models.
The probe partly detects the programs that pass only the original tests, although it was trained with these programs as passes:
among the old passes of a task its AUROC for them is \strictHiddenDetBase{} for base and \strictHiddenDetInst{} for instruct models.
By the rule the verdict is ``\strictVerdict''.

\begin{table}[h]
\centering\footnotesize
\resizebox{\columnwidth}{!}{\begin{tabular}{ll cl cl l}
\toprule
 & & \multicolumn{2}{c}{Original tests} & \multicolumn{2}{c}{Stricter tests} & \\
\cmidrule(lr){3-4}\cmidrule(lr){5-6}
Pair & Dataset & Mixed b / i & Gap & Mixed b / i & Gap & Change \\
\midrule
Qwen 1.5B & HumanEval & 100 / 88 & \textbf{+0.12} {\scriptsize[+0.05,\,+0.20]} & 96 / 85 & \textbf{+0.10} {\scriptsize[+0.02,\,+0.18]} & $-$0.03 {\scriptsize[$-$0.07,\,+0.02]} \\
Qwen 1.5B & MBPP & 137 / 81 & \textbf{+0.13} {\scriptsize[+0.06,\,+0.22]} & 127 / 78 & \textbf{+0.15} {\scriptsize[+0.07,\,+0.24]} & +0.01 {\scriptsize[$-$0.04,\,+0.06]} \\
Qwen 3B & HumanEval & 103 / 63 & \textbf{+0.11} {\scriptsize[+0.03,\,+0.20]} & 100 / 63 & \textbf{+0.11} {\scriptsize[+0.02,\,+0.20]} & 0.00 {\scriptsize[$-$0.07,\,+0.06]} \\
Qwen 3B & MBPP & 135 / 75 & \textbf{+0.30} {\scriptsize[+0.22,\,+0.38]} & 123 / 78 & \textbf{+0.25} {\scriptsize[+0.17,\,+0.33]} & $-$0.05 {\scriptsize[$-$0.11,\,+0.01]} \\
Qwen 7B & HumanEval & 119 / 36 & \textbf{+0.16} {\scriptsize[+0.03,\,+0.30]} & 117 / 38 & \textbf{+0.15} {\scriptsize[+0.02,\,+0.28]} & $-$0.01 {\scriptsize[$-$0.07,\,+0.07]} \\
Qwen 7B & MBPP & 142 / 39 & \textbf{+0.18} {\scriptsize[+0.08,\,+0.28]} & 137 / 33 & \textbf{+0.20} {\scriptsize[+0.08,\,+0.33]} & +0.02 {\scriptsize[$-$0.07,\,+0.11]} \\
Qwen 14B & HumanEval & 114 / 29 & \textbf{+0.12} {\scriptsize[0.00,\,+0.26]} & 111 / 31 & \textbf{+0.24} {\scriptsize[+0.11,\,+0.39]} & +0.11 {\scriptsize[+0.01,\,+0.22]} \\
Qwen 14B & MBPP & 125 / 42 & \textbf{+0.19} {\scriptsize[+0.08,\,+0.31]} & 124 / 40 & \textbf{+0.13} {\scriptsize[+0.03,\,+0.25]} & $-$0.06 {\scriptsize[$-$0.13,\,+0.01]} \\
DeepSeek 6.7B & HumanEval & 114 / 57 & \textbf{+0.21} {\scriptsize[+0.11,\,+0.31]} & 105 / 62 & \textbf{+0.21} {\scriptsize[+0.13,\,+0.31]} & +0.01 {\scriptsize[$-$0.03,\,+0.05]} \\
DeepSeek 6.7B & MBPP & 155 / 68 & \textbf{+0.12} {\scriptsize[+0.04,\,+0.22]} & 146 / 62 & \textbf{+0.10} {\scriptsize[+0.01,\,+0.19]} & $-$0.02 {\scriptsize[$-$0.08,\,+0.03]} \\
CodeLlama 7B & HumanEval & 99 / 64 & \textbf{+0.12} {\scriptsize[+0.03,\,+0.21]} & 87 / 56 & \textbf{+0.10} {\scriptsize[0.00,\,+0.20]} & $-$0.02 {\scriptsize[$-$0.07,\,+0.03]} \\
CodeLlama 7B & MBPP & 135 / 80 & $-$0.01 {\scriptsize[$-$0.09,\,+0.07]} & 122 / 72 & 0.00 {\scriptsize[$-$0.09,\,+0.09]} & +0.01 {\scriptsize[$-$0.03,\,+0.05]} \\
\midrule
\emph{Pooled} &  &  & +0.15 {\scriptsize[+0.12,\,+0.18]} &  & +0.14 {\scriptsize[+0.11,\,+0.18]} & 0.00 {\scriptsize[$-$0.02,\,+0.01]} \\
\bottomrule
\end{tabular}
}
\caption{Base minus instruct with the original and the stricter labels on the same tasks (own reader, saved scores, all mixed tasks, 95\% task-bootstrap intervals). Bold passes the rule. Mixed b / i: mixed tasks of the base and the instruct run.}
\label{tab:strict}
\end{table}

\section{Reader surprisal and the state at the bug line}
\label{app:surprise}

Both analyses use one set of forward passes on the saved programs in the standard text (\texttt{configs/a14\_surprise\_lines.yaml}, rules fixed before any state existed).
The last-token states of these passes agree with the stored states of the main analysis (mean cosine above 0.9999 in all 54 readings).

\paragraph{Surprisal.} For a program with tokens $x_1,\dots,x_n$ after the task text, the surprisal of the reader is $u_j=-\log p(x_j\mid x_{<j})$.
The control set is $\max_j u_j$, the mean, the mean of the five largest values, and the number of tokens with $u_j>4.6$ nats.
The probe logit is regressed on the control set, centred inside each task and out-of-fold over tasks, and the gap is computed again from the residual.
Table~\ref{tab:surprise} gives all comparisons. The change is positive in all 12; the share explained (\surpShare\%) is close to the line of 25\% under which the rule says ``rejected'', so the name of the verdict should not be read strictly.
Inside a task the rank correlation of the probe score with the largest surprisal is 0.1 to 0.3 for base-written programs and near zero for chat-format programs.
The surprisal is measured on the standard text and not in the context in which the program was generated.

\begin{table}[h]
\centering\footnotesize
\resizebox{\columnwidth}{!}{\begin{tabular}{ll rrl lll}
\toprule
 & & \multicolumn{3}{c}{Max.\ surprisal as a failure score} & \multicolumn{3}{c}{Probe gap, base minus instruct} \\
\cmidrule(lr){3-5}\cmidrule(lr){6-8}
Pair & Dataset & Base & Instr. & Difference & As measured & Surprisal removed & Change \\
\midrule
Qwen 1.5B & HumanEval & 0.62 & 0.49 & \textbf{+0.13} {\scriptsize[+0.05,\,+0.21]} & +0.13 {\scriptsize[+0.05,\,+0.20]} & +0.05 {\scriptsize[$-$0.03,\,+0.14]} & +0.07 {\scriptsize[+0.02,\,+0.13]} \\
Qwen 1.5B & MBPP & 0.67 & 0.55 & \textbf{+0.12} {\scriptsize[+0.04,\,+0.20]} & +0.14 {\scriptsize[+0.07,\,+0.22]} & +0.11 {\scriptsize[+0.03,\,+0.19]} & +0.03 {\scriptsize[$-$0.01,\,+0.07]} \\
Qwen 3B & HumanEval & 0.64 & 0.55 & \textbf{+0.09} {\scriptsize[+0.01,\,+0.17]} & +0.12 {\scriptsize[+0.04,\,+0.20]} & +0.09 {\scriptsize[0.00,\,+0.18]} & +0.03 {\scriptsize[$-$0.01,\,+0.07]} \\
Qwen 3B & MBPP & 0.64 & 0.57 & +0.07 {\scriptsize[0.00,\,+0.14]} & +0.28 {\scriptsize[+0.20,\,+0.36]} & +0.24 {\scriptsize[+0.16,\,+0.32]} & +0.04 {\scriptsize[+0.01,\,+0.07]} \\
Qwen 7B & HumanEval & 0.63 & 0.46 & \textbf{+0.17} {\scriptsize[+0.04,\,+0.28]} & +0.16 {\scriptsize[+0.03,\,+0.30]} & +0.09 {\scriptsize[$-$0.04,\,+0.23]} & +0.07 {\scriptsize[0.00,\,+0.14]} \\
Qwen 7B & MBPP & 0.63 & 0.45 & \textbf{+0.19} {\scriptsize[+0.08,\,+0.29]} & +0.16 {\scriptsize[+0.06,\,+0.27]} & +0.16 {\scriptsize[+0.05,\,+0.27]} & 0.00 {\scriptsize[$-$0.04,\,+0.04]} \\
Qwen 14B & HumanEval & 0.66 & 0.57 & +0.09 {\scriptsize[$-$0.02,\,+0.21]} & +0.11 {\scriptsize[0.00,\,+0.25]} & +0.03 {\scriptsize[$-$0.08,\,+0.16]} & +0.09 {\scriptsize[+0.04,\,+0.14]} \\
Qwen 14B & MBPP & 0.64 & 0.58 & +0.06 {\scriptsize[$-$0.05,\,+0.17]} & +0.16 {\scriptsize[+0.06,\,+0.28]} & +0.12 {\scriptsize[+0.02,\,+0.23]} & +0.04 {\scriptsize[0.00,\,+0.09]} \\
DeepSeek 6.7B & HumanEval & 0.64 & 0.52 & \textbf{+0.11} {\scriptsize[+0.02,\,+0.21]} & +0.21 {\scriptsize[+0.12,\,+0.30]} & +0.17 {\scriptsize[+0.07,\,+0.27]} & +0.03 {\scriptsize[$-$0.02,\,+0.10]} \\
DeepSeek 6.7B & MBPP & 0.69 & 0.56 & \textbf{+0.12} {\scriptsize[+0.05,\,+0.21]} & +0.13 {\scriptsize[+0.04,\,+0.21]} & +0.10 {\scriptsize[+0.01,\,+0.19]} & +0.03 {\scriptsize[$-$0.02,\,+0.07]} \\
CodeLlama 7B & HumanEval & 0.58 & 0.47 & \textbf{+0.11} {\scriptsize[+0.02,\,+0.19]} & +0.11 {\scriptsize[+0.02,\,+0.21]} & +0.11 {\scriptsize[+0.01,\,+0.21]} & 0.00 {\scriptsize[$-$0.05,\,+0.05]} \\
CodeLlama 7B & MBPP & 0.57 & 0.50 & \textbf{+0.07} {\scriptsize[0.00,\,+0.14]} & +0.01 {\scriptsize[$-$0.07,\,+0.09]} & $-$0.01 {\scriptsize[$-$0.09,\,+0.07]} & +0.01 {\scriptsize[$-$0.02,\,+0.05]} \\
\midrule
\emph{Pooled} &  &  &  & +0.11 {\scriptsize[+0.08,\,+0.14]} & +0.14 {\scriptsize[+0.11,\,+0.17]} & +0.11 {\scriptsize[+0.07,\,+0.14]} & +0.04 {\scriptsize[+0.02,\,+0.05]} \\
\bottomrule
\end{tabular}
}
\caption{Left: within-task AUROC of the largest token surprisal of the reader as a score for failure (own reader). Right: the probe gap before and after the surprisal statistics are removed from the probe score.
95\% task-bootstrap intervals; bold passes the rule.}
\label{tab:surprise}
\end{table}

\paragraph{Bug line.} Line states were stored for the mixed tasks of the Qwen 7B, DeepSeek 6.7B and CodeLlama 7B pairs. The pairs of one failed attempt and its nearest passing attempt are those of Appendix~\ref{app:distance}.
The probe is trained on these pairs at the first line $b$ where they differ, and the comparison is the same pairs, folds and rows at the last token; the score is the share of pairs that the probe ranks correctly.
A second probe is trained on all lines together and read at $b$, at later lines and at the last line (Table~\ref{tab:bugline}). The verdict of the rule is ``\lineVerdict''.
The line $b$ is a proxy: its median is the second line of the program, and for a distant nearest pass it marks the place where two solutions part and not the place of the error.
Among failures within 3 tokens of a pass, where $b$ is the bug, a run has only 5 to 40 tasks and the results go in both directions. These probes are trained on mixed tasks only, so their level differs from the main analysis.

\begin{table}[h]
\centering\footnotesize
\resizebox{\columnwidth}{!}{\begin{tabular}{l r lll rrrr}
\toprule
 & & \multicolumn{3}{c}{Probe trained at the position} & \multicolumn{4}{c}{One probe for all lines} \\
\cmidrule(lr){3-5}\cmidrule(lr){6-9}
Writer & Runs & Bug line & Last token & Difference & $b$ & $b{+}2$ & $b{+}5$ & Last line \\
\midrule
Base & 6 & 0.68 {\scriptsize[0.66,\,0.70]} & 0.76 {\scriptsize[0.74,\,0.79]} & $-$0.08 {\scriptsize[$-$0.11,\,$-$0.06]} & 0.68 & 0.62 & 0.62 & 0.74 \\
Instruct, chat format & 6 & 0.60 {\scriptsize[0.56,\,0.65]} & 0.58 {\scriptsize[0.54,\,0.62]} & +0.02 {\scriptsize[$-$0.03,\,+0.07]} & 0.55 & 0.53 & 0.58 & 0.60 \\
Instruct, completion format & 4 & 0.64 {\scriptsize[0.60,\,0.67]} & 0.74 {\scriptsize[0.70,\,0.77]} & $-$0.10 {\scriptsize[$-$0.14,\,$-$0.05]} & 0.65 & 0.58 & 0.59 & 0.72 \\
\bottomrule
\end{tabular}
}
\caption{Share of fail--pass pairs that the probe ranks correctly at the first line where the two programs differ ($b$) and at the end (own reader, $\delta=0.75$, pooled over three families and two benchmarks, 95\% task-bootstrap intervals). Difference: bug line minus last token.}
\label{tab:bugline}
\end{table}

\section{Style rewrite with the same bug}
\label{app:style}

The protocol and the rule were fixed before any rewrite was written (\texttt{configs/a10\_style\_rewrite.yaml}).
\textbf{All rewrites were written by an LLM assistant (Claude), not by a human and not by the instruct model.}
From \styleCandidates{} failed attempts of Qwen2.5-Coder 7B base with a high out-of-fold risk (at most one for each task, from mixed tasks),
\styleStubs{} were unfinished stubs with no algorithm to rewrite. We removed them with a rule that we added after the first draw and before any rewrite or score; this is a change to the protocol.
\styleN{} items remain, half from each benchmark, and \styleIdentical{} of them were already clean, so their rewrite is the same text.
A rewrite was accepted only if execution showed the same result as its original on each test assertion (and the same exception type and return values);
a clean fixed version and a control rewrite had to pass all tests. All \styleN{} items passed this check.
The probe that scores an item was trained without the task of that item, on the stored states of the original attempts.
The states of the rewrites were computed on a local machine; for the original attempts the local and the stored probe scores correlate at \styleLogitCorr.
The mean risk logits are \styleLogitOrigFail{} (original failing), \styleLogitCleanFail{} (clean failing), \styleLogitCleanFixed{} (clean fixed),
\styleLogitOrigPass{} (original passing) and \styleLogitCleanControl{} (clean control).
The difference of the two changes (failing minus control) is \styleDiD, and the rewrite removes \styleRemoved{} of the original difference between failing and passing scores (a negative value means that the difference became larger).

Three limits apply. The rewrites are one model's idea of clean code: they are only a little more similar to the attempts of the instruct model than the originals (\styleLikeness{} in text similarity).
``The same bug'' means the same behaviour on the tests of the task and not on all inputs.
And the result shows that the score does not follow surface style; it does not separate ``has a bug'' from ``is an unusual solution for the task''.

\begin{table}[h]
\centering\footnotesize
\setlength{\tabcolsep}{4pt}
\resizebox{\ifdim\width>\linewidth\linewidth\else\width\fi}{!}{\begin{tabular}{l r ccl c r l}
\toprule
 & & \multicolumn{4}{c}{Share of items where the first version gets the higher risk} & Removed & \\
\cmidrule(lr){3-6}
Scorer and items & $n$ & Orig.\ fail / orig.\ pass & Clean fail / clean pass & Clean fail / clean fixed & Clean fixed / clean pass & share & Verdict \\
\midrule
Base reader, last token (primary) & 54 & 0.87 & 0.83 & 0.83 {\scriptsize[0.72,\,0.93]} & 0.49 & $-$0.15 & not supported \\
Base reader, mean pool & 54 & 0.80 & 0.85 & 0.89 {\scriptsize[0.80,\,0.96]} & 0.51 & +0.03 & not supported \\
Instruct reader, last token & 54 & 0.83 & 0.81 & 0.87 {\scriptsize[0.78,\,0.94]} & 0.44 & $-$0.06 & not supported \\
Instruct reader, mean pool & 54 & 0.81 & 0.81 & 0.89 {\scriptsize[0.80,\,0.96]} & 0.52 & +0.05 & not supported \\
\midrule
Primary, HumanEval items & 27 & 0.93 & 0.85 & 0.78 {\scriptsize[0.63,\,0.93]} & 0.59 & $-$0.06 & not supported \\
Primary, MBPP items & 27 & 0.81 & 0.81 & 0.89 {\scriptsize[0.74,\,1.00]} & 0.39 & $-$0.24 & not supported \\
Primary, items whose text changed & 40 & 0.88 & 0.82 & 0.82 {\scriptsize[0.70,\,0.93]} & 0.47 & $-$0.25 & not supported \\
\midrule
Token surprisal of the base reader (not a probe) & 54 & 0.76 & 0.52 & 0.74 {\scriptsize[0.63,\,0.85]} & 0.47 & +0.39 & mixed \\
\bottomrule
\end{tabular}
}
\caption{Style rewrite. Each cell is the share of items where the first program gets the higher risk score than the second (0.50 = no separation).
\emph{Clean fail / clean fixed} differ only by the bug (with 95\% bootstrap interval over items).
\emph{Removed share}: share of the original score difference between failing and passing that the rewrite removes.
\emph{Verdict}: the fluency explanation by the rule fixed in advance.}
\label{tab:style}
\end{table}

\section{Selection and rejection with the probe}
\label{app:cost}

The rules were fixed before the analysis (\texttt{configs/a11\_rejector\_cost.yaml}). The scores are the saved out-of-fold probabilities of the main analysis
(own reader, logistic probe, last token, $\delta=0.75$). For a task $t$ with attempts $i$, risk scores $s_{ti}$ and labels $y_{ti}$ (1 = pass), the probe picks $\arg\min_i s_{ti}$. With
$\mathrm{pick}_t$ the label of the picked attempt, $\mathrm{rand}_t$ the pass rate of the task and $\mathrm{orac}_t=\max_i y_{ti}$,
\begin{equation}
\mathrm{HC}=\frac{\sum_t(\mathrm{pick}_t-\mathrm{rand}_t)}{\sum_t(\mathrm{orac}_t-\mathrm{rand}_t)} .
\end{equation}
HC is 0 for a random pick and 1 for the oracle. Tasks where all attempts pass or all fail add nothing to either sum.
Ties are split evenly. The capture for rejection is the mirror quantity for the attempt with the highest risk.
A difference passes if it is at least 0.05 and its 95\% task-bootstrap interval excludes 0; the cost is ``practical'' if this holds in at least 8 of \costN{} comparisons.

Table~\ref{tab:cost} gives all comparisons. Two values were added after the results and are descriptive:
the means over the comparisons with their intervals, and a control for the pass rate. The control that the config fixed weights the tasks by their number,
which gives a large weight to tasks with almost no headroom; weighted by headroom, the difference in HC at equal task pass rates is \costStdHw{} and positive in \costStdHwN{} of \costN.
The comparison with the token probability and the program length (Table~\ref{tab:baselines}) is an extension of the same config with its own rule; the length is the number of characters of the generated program.

\begin{table*}[t]
\centering\footnotesize
\resizebox{\textwidth}{!}{\begin{tabular}{ll cc rrl ccl}
\toprule
 & & \multicolumn{2}{c}{Pass rate: random / probe pick / oracle} & \multicolumn{3}{c}{Headroom captured} & \multicolumn{3}{c}{Reject the worst attempt per task} \\
\cmidrule(lr){3-4}\cmidrule(lr){5-7}\cmidrule(lr){8-10}
Pair & Dataset & Base & Instruct & Base & Instr. & Difference & Precision base (fail rate) & Precision instr. (fail rate) & Capture difference \\
\midrule
Qwen 1.5B & HumanEval & 0.39 / 0.50 / 0.75 & 0.65 / 0.69 / 0.88 & 0.30 & 0.19 & +0.11 {\scriptsize[$-$0.13,\,+0.37]} & 0.81 (0.61) & 0.48 (0.35) & \textbf{+0.40} {\scriptsize[+0.23,\,+0.59]} \\
Qwen 1.5B & MBPP & 0.49 / 0.57 / 0.79 & 0.59 / 0.61 / 0.78 & 0.26 & 0.15 & +0.11 {\scriptsize[$-$0.09,\,+0.32]} & 0.72 (0.51) & 0.49 (0.41) & \textbf{+0.24} {\scriptsize[+0.03,\,+0.45]} \\
Qwen 3B & HumanEval & 0.44 / 0.58 / 0.77 & 0.80 / 0.85 / 0.95 & 0.43 & 0.36 & +0.07 {\scriptsize[$-$0.20,\,+0.32]} & 0.80 (0.56) & 0.31 (0.20) & \textbf{+0.36} {\scriptsize[+0.15,\,+0.56]} \\
Qwen 3B & MBPP & 0.52 / 0.63 / 0.80 & 0.65 / 0.66 / 0.81 & 0.40 & 0.05 & \textbf{+0.35} {\scriptsize[+0.08,\,+0.62]} & 0.74 (0.48) & 0.34 (0.35) & \textbf{+0.82} {\scriptsize[+0.62,\,+1.03]} \\
Qwen 7B & HumanEval & 0.54 / 0.73 / 0.90 & 0.86 / 0.88 / 0.95 & 0.53 & 0.20 & +0.33 {\scriptsize[$-$0.02,\,+0.71]} & 0.75 (0.46) & 0.20 (0.14) & \textbf{+0.34} {\scriptsize[+0.08,\,+0.63]} \\
Qwen 7B & MBPP & 0.55 / 0.66 / 0.83 & 0.73 / 0.74 / 0.81 & 0.39 & 0.15 & +0.24 {\scriptsize[$-$0.10,\,+0.57]} & 0.71 (0.45) & 0.31 (0.27) & \textbf{+0.39} {\scriptsize[+0.15,\,+0.62]} \\
Qwen 14B & HumanEval & 0.51 / 0.72 / 0.85 & 0.88 / 0.93 / 0.97 & 0.62 & 0.52 & +0.10 {\scriptsize[$-$0.24,\,+0.55]} & 0.82 (0.49) & 0.16 (0.12) & \textbf{+0.43} {\scriptsize[+0.15,\,+0.76]} \\
Qwen 14B & MBPP & 0.63 / 0.72 / 0.85 & 0.73 / 0.74 / 0.82 & 0.42 & 0.16 & +0.25 {\scriptsize[$-$0.07,\,+0.59]} & 0.62 (0.37) & 0.30 (0.27) & \textbf{+0.41} {\scriptsize[+0.16,\,+0.70]} \\
DeepSeek 6.7B & HumanEval & 0.41 / 0.60 / 0.80 & 0.75 / 0.76 / 0.90 & 0.48 & 0.09 & \textbf{+0.39} {\scriptsize[+0.10,\,+0.67]} & 0.87 (0.59) & 0.33 (0.25) & \textbf{+0.52} {\scriptsize[+0.32,\,+0.72]} \\
DeepSeek 6.7B & MBPP & 0.49 / 0.60 / 0.80 & 0.60 / 0.60 / 0.73 & 0.34 & 0.02 & \textbf{+0.32} {\scriptsize[+0.09,\,+0.58]} & 0.82 (0.51) & 0.47 (0.40) & \textbf{+0.42} {\scriptsize[+0.23,\,+0.62]} \\
CodeLlama 7B & HumanEval & 0.30 / 0.43 / 0.68 & 0.39 / 0.41 / 0.59 & 0.34 & 0.11 & \textbf{+0.23} {\scriptsize[0.00,\,+0.44]} & 0.85 (0.70) & 0.70 (0.61) & \textbf{+0.23} {\scriptsize[+0.01,\,+0.48]} \\
CodeLlama 7B & MBPP & 0.39 / 0.42 / 0.70 & 0.45 / 0.49 / 0.64 & 0.09 & 0.17 & $-$0.08 {\scriptsize[$-$0.30,\,+0.17]} & 0.79 (0.61) & 0.62 (0.55) & +0.20 {\scriptsize[$-$0.02,\,+0.42]} \\
\bottomrule
\end{tabular}
}
\caption{Use of the probe as a selector and as a rejector (own reader, 16 attempts per task). Headroom captured: gain of the probe pick over a random attempt as a share of the gain of the oracle.
Precision: share of the rejected attempts that fail. Differences are base minus instruct on all mixed tasks with 95\% task-bootstrap intervals; bold passes the rule.}
\label{tab:cost}
\end{table*}

\section{Follow-up tests}
\label{app:followup}
The runs and rules are in \texttt{configs/a17\_reviewer\_followups.yaml}, fixed before any attempt was generated. The settings of generation, reading and probes are those of the main experiment; the seed is new.
The probe is the logistic probe on the last-token state at $\delta=0.75$, out of fold over tasks. Differences carry 95\% task-bootstrap intervals and pass if they are at least 0.05 with an interval that excludes zero
(for read-context and thinking effects in either direction). Bold marks a difference that passes.

\emph{More attempts.} The base runs are those of the main experiment (16 attempts). The chat runs have 64 attempts per task at $T=0.6$; their pass rates equal those of the 16-attempt runs to within one point.
The last column trains and tests the chat probe on the first 16 of the 64 attempts, a fresh 16-attempt run.

\emph{Read context.} \emph{Chat wrap} is the chat request followed by the program in a \texttt{python} code block as the reply, with the same cleaned code as the standard text (docstrings and comments removed).
The format effect is completion minus chat on shared mixed tasks; the read-context effect is chat wrap minus standard text for the same writer.

\emph{Neutral text.} Type annotations are removed, annotated assignments become plain ones, and every local name (arguments and assigned names, but not built-ins, imports, function and class names) is renamed in order of first appearance.
The task header in the standard text is unchanged. Cross-reading cells are labelled reader$\to$writer (B base, I instruct in chat format, P instruct in completion format).
\emph{Original} and \emph{Neutral} are the gap on all mixed tasks; \emph{Change} is their difference with a joint task resample.

\emph{Reasoning.} Qwen3-8B with its \texttt{enable\_thinking} switch off and on, at most 384 and \qsixThinkTokens{} new tokens, and Qwen3-8B-Base in completion format. The program is taken from the answer after the reasoning.
An attempt whose reasoning does not end within the limit (\qsixTruncHE{} on HumanEval and \qsixTruncMBPP{} on MBPP) is left out of the AUROC and counted as a failure in the pass rate.
\emph{On, native}: the chat model reads its full output, reasoning and code, in the chat context. The effects of thinking are paired on shared mixed tasks.
The runs used one rented NVIDIA A100 for \gpuHoursAseventeen{} hours (approximately \$\gpuCostAseventeen).

\begin{table*}[h]
\centering\footnotesize
\resizebox{\textwidth}{!}{\begin{tabular}{ll rrr c lll}
\toprule
 & & & \multicolumn{2}{c}{Chat format} & Shared & \multicolumn{3}{c}{Base minus chat, shared mixed tasks} \\
\cmidrule(lr){4-5}\cmidrule(lr){7-9}
Pair & Dataset & Base, 16 & 16 & 64 & 16 / 64 & 16 attempts & 64 attempts & 64, probe on first 16 \\
\midrule
Qwen 7B & HumanEval & 0.82 {\scriptsize(120)} & 0.66 {\scriptsize(37)} & 0.76 {\scriptsize(49)} & 31 / 41 & \textbf{+0.17} {\scriptsize[+0.04,\,+0.32]} & +0.09 {\scriptsize[0.00,\,+0.19]} & +0.12 {\scriptsize[$-$0.01,\,+0.26]} \\
Qwen 7B & MBPP & 0.78 {\scriptsize(153)} & 0.61 {\scriptsize(48)} & 0.62 {\scriptsize(59)} & 42 / 52 & +0.10 {\scriptsize[$-$0.01,\,+0.21]} & +0.07 {\scriptsize[$-$0.05,\,+0.19]} & \textbf{+0.15} {\scriptsize[+0.02,\,+0.28]} \\
DeepSeek 6.7B & HumanEval & 0.82 {\scriptsize(115)} & 0.60 {\scriptsize(58)} & 0.65 {\scriptsize(75)} & 45 / 57 & \textbf{+0.15} {\scriptsize[+0.04,\,+0.25]} & \textbf{+0.13} {\scriptsize[+0.03,\,+0.23]} & +0.07 {\scriptsize[$-$0.04,\,+0.17]} \\
DeepSeek 6.7B & MBPP & 0.77 {\scriptsize(170)} & 0.64 {\scriptsize(77)} & 0.70 {\scriptsize(87)} & 69 / 76 & +0.07 {\scriptsize[$-$0.03,\,+0.16]} & +0.02 {\scriptsize[$-$0.06,\,+0.11]} & +0.09 {\scriptsize[$-$0.02,\,+0.20]} \\
Qwen 3B & HumanEval & 0.80 {\scriptsize(103)} & 0.68 {\scriptsize(64)} & 0.61 {\scriptsize(81)} & 43 / 53 & +0.10 {\scriptsize[$-$0.01,\,+0.21]} & \textbf{+0.13} {\scriptsize[+0.04,\,+0.22]} & +0.11 {\scriptsize[$-$0.01,\,+0.23]} \\
Qwen 3B & MBPP & 0.80 {\scriptsize(148)} & 0.52 {\scriptsize(85)} & 0.61 {\scriptsize(113)} & 71 / 91 & \textbf{+0.25} {\scriptsize[+0.16,\,+0.35]} & \textbf{+0.16} {\scriptsize[+0.08,\,+0.23]} & \textbf{+0.12} {\scriptsize[+0.03,\,+0.21]} \\
\bottomrule
\end{tabular}
}
\caption{More attempts per task. Within-task AUROC (mixed tasks in parentheses) and the gap base minus chat on the tasks mixed for both runs (number of shared tasks with 16 and 64 chat attempts).}
\label{tab:a17shared}
\end{table*}

\begin{table*}[h]
\centering\footnotesize
\resizebox{\textwidth}{!}{\begin{tabular}{ll rrrr llll}
\toprule
 & & \multicolumn{2}{c}{Chat-format writer} & \multicolumn{2}{c}{Completion-format writer} & \multicolumn{2}{c}{Format effect} & \multicolumn{2}{c}{Read-context effect} \\
\cmidrule(lr){3-4}\cmidrule(lr){5-6}\cmidrule(lr){7-8}\cmidrule(lr){9-10}
Pair & Dataset & Standard & Chat wrap & Standard & Chat wrap & Standard & Chat wrap & Chat writer & Compl.\ writer \\
\midrule
Qwen 7B & HumanEval & 0.66 {\scriptsize(37)} & 0.67 {\scriptsize(37)} & 0.75 {\scriptsize(92)} & 0.74 {\scriptsize(92)} & +0.04 {\scriptsize[$-$0.13,\,+0.19]} & $-$0.05 {\scriptsize[$-$0.20,\,+0.11]} & +0.01 {\scriptsize[$-$0.12,\,+0.12]} & $-$0.01 {\scriptsize[$-$0.06,\,+0.04]} \\
Qwen 7B & MBPP & 0.61 {\scriptsize(48)} & 0.58 {\scriptsize(48)} & 0.76 {\scriptsize(118)} & 0.80 {\scriptsize(118)} & \textbf{+0.19} {\scriptsize[+0.08,\,+0.31]} & \textbf{+0.17} {\scriptsize[+0.06,\,+0.29]} & $-$0.03 {\scriptsize[$-$0.15,\,+0.08]} & +0.04 {\scriptsize[$-$0.02,\,+0.09]} \\
DeepSeek 6.7B & HumanEval & 0.60 {\scriptsize(58)} & 0.58 {\scriptsize(58)} & 0.75 {\scriptsize(102)} & 0.72 {\scriptsize(102)} & \textbf{+0.12} {\scriptsize[+0.01,\,+0.21]} & \textbf{+0.13} {\scriptsize[+0.02,\,+0.24]} & $-$0.02 {\scriptsize[$-$0.12,\,+0.08]} & $-$0.03 {\scriptsize[$-$0.08,\,+0.02]} \\
DeepSeek 6.7B & MBPP & 0.64 {\scriptsize(77)} & 0.63 {\scriptsize(77)} & 0.71 {\scriptsize(112)} & 0.70 {\scriptsize(112)} & \textbf{+0.09} {\scriptsize[0.00,\,+0.19]} & +0.05 {\scriptsize[$-$0.04,\,+0.15]} & $-$0.01 {\scriptsize[$-$0.10,\,+0.08]} & $-$0.01 {\scriptsize[$-$0.08,\,+0.04]} \\
Qwen 3B & HumanEval & 0.68 {\scriptsize(64)} & 0.61 {\scriptsize(64)} & 0.79 {\scriptsize(105)} & 0.77 {\scriptsize(105)} & +0.01 {\scriptsize[$-$0.08,\,+0.11]} & \textbf{+0.11} {\scriptsize[0.00,\,+0.21]} & $-$0.07 {\scriptsize[$-$0.15,\,+0.01]} & $-$0.02 {\scriptsize[$-$0.07,\,+0.04]} \\
Qwen 3B & MBPP & 0.52 {\scriptsize(85)} & 0.52 {\scriptsize(85)} & 0.67 {\scriptsize(117)} & 0.69 {\scriptsize(117)} & +0.09 {\scriptsize[0.00,\,+0.17]} & +0.08 {\scriptsize[0.00,\,+0.17]} & +0.01 {\scriptsize[$-$0.08,\,+0.09]} & +0.02 {\scriptsize[$-$0.03,\,+0.07]} \\
\bottomrule
\end{tabular}
}
\caption{Read context in a $2\times2$ with the instruct model as reader: programs written in chat format and in completion format, read in the standard text and inside the chat request.}
\label{tab:a17readctx}
\end{table*}

\begin{table*}[h]
\centering\footnotesize
\resizebox{\textwidth}{!}{\begin{tabular}{ll rrrrr lll}
\toprule
 & & \multicolumn{4}{c}{Cross-reading, neutral text (reader $\to$ writer)} & Compl. & \multicolumn{3}{c}{Gap, base minus chat} \\
\cmidrule(lr){3-6}\cmidrule(lr){8-10}
Pair & Dataset & B$\to$B & I$\to$I & I$\to$B & B$\to$I & I$\to$P & Original & Neutral & Change \\
\midrule
Qwen 7B & HumanEval & 0.81 {\scriptsize(120)} & 0.75 {\scriptsize(37)} & 0.84 {\scriptsize(120)} & 0.67 {\scriptsize(37)} & 0.78 {\scriptsize(92)} & \textbf{+0.16} {\scriptsize[+0.03,\,+0.28]} & +0.06 {\scriptsize[$-$0.06,\,+0.18]} & +0.10 {\scriptsize[$-$0.04,\,+0.24]} \\
Qwen 7B & MBPP & 0.76 {\scriptsize(153)} & 0.69 {\scriptsize(48)} & 0.79 {\scriptsize(153)} & 0.60 {\scriptsize(48)} & 0.74 {\scriptsize(118)} & \textbf{+0.16} {\scriptsize[+0.05,\,+0.27]} & +0.07 {\scriptsize[$-$0.04,\,+0.17]} & \textbf{+0.10} {\scriptsize[0.00,\,+0.20]} \\
DeepSeek 6.7B & HumanEval & 0.77 {\scriptsize(115)} & 0.64 {\scriptsize(58)} & 0.84 {\scriptsize(115)} & 0.62 {\scriptsize(58)} & 0.72 {\scriptsize(102)} & \textbf{+0.21} {\scriptsize[+0.12,\,+0.30]} & \textbf{+0.13} {\scriptsize[+0.04,\,+0.23]} & +0.08 {\scriptsize[$-$0.02,\,+0.18]} \\
DeepSeek 6.7B & MBPP & 0.77 {\scriptsize(170)} & 0.59 {\scriptsize(77)} & 0.79 {\scriptsize(170)} & 0.61 {\scriptsize(77)} & 0.66 {\scriptsize(112)} & \textbf{+0.13} {\scriptsize[+0.05,\,+0.22]} & \textbf{+0.18} {\scriptsize[+0.10,\,+0.27]} & $-$0.05 {\scriptsize[$-$0.13,\,+0.03]} \\
Qwen 3B & HumanEval & 0.81 {\scriptsize(103)} & 0.61 {\scriptsize(64)} & 0.83 {\scriptsize(103)} & 0.64 {\scriptsize(64)} & 0.78 {\scriptsize(105)} & \textbf{+0.12} {\scriptsize[+0.04,\,+0.20]} & \textbf{+0.19} {\scriptsize[+0.11,\,+0.28]} & $-$0.07 {\scriptsize[$-$0.16,\,+0.02]} \\
Qwen 3B & MBPP & 0.76 {\scriptsize(148)} & 0.52 {\scriptsize(85)} & 0.75 {\scriptsize(148)} & 0.59 {\scriptsize(85)} & 0.67 {\scriptsize(117)} & \textbf{+0.28} {\scriptsize[+0.21,\,+0.37]} & \textbf{+0.23} {\scriptsize[+0.14,\,+0.32]} & +0.05 {\scriptsize[$-$0.04,\,+0.14]} \\
\bottomrule
\end{tabular}
}
\caption{Neutral text: no type hints and renamed local names. Within-task AUROC for the cross-reading cells and the completion-format writer, and the gap base minus chat on the original and the neutral text.}
\label{tab:a17neutral}
\end{table*}

\begin{table*}[h]
\centering\footnotesize
\resizebox{\textwidth}{!}{\begin{tabular}{l c r rrrr llll}
\toprule
 & Pass \% & Trunc. & \multicolumn{4}{c}{Within-task AUROC} & \multicolumn{2}{c}{Gap to base} & \multicolumn{2}{c}{Effect of thinking} \\
\cmidrule(lr){4-7}\cmidrule(lr){8-9}\cmidrule(lr){10-11}
Dataset & B / off / on & & Base & Off & On & On, native & Off & On & On $-$ off & Native $-$ code \\
\midrule
HumanEval & 60 / 83 / 86 & 239 & 0.83 {\scriptsize(107)} & 0.41 {\scriptsize(14)} & 0.59 {\scriptsize(18)} & 0.63 {\scriptsize(18)} & \textbf{+0.42} {\scriptsize[+0.20,\,+0.65]} & \textbf{+0.24} {\scriptsize[+0.05,\,+0.42]} & +0.06 {\scriptsize[$-$0.40,\,+0.50]} & +0.04 {\scriptsize[$-$0.18,\,+0.25]} \\
MBPP & 52 / 68 / 70 & 177 & 0.83 {\scriptsize(152)} & 0.63 {\scriptsize(18)} & 0.73 {\scriptsize(44)} & 0.63 {\scriptsize(44)} & +0.20 {\scriptsize[$-$0.01,\,+0.41]} & +0.10 {\scriptsize[$-$0.01,\,+0.20]} & +0.02 {\scriptsize[$-$0.26,\,+0.31]} & $-$0.11 {\scriptsize[$-$0.25,\,+0.03]} \\
\bottomrule
\end{tabular}
}
\caption{Qwen3-8B with reasoning off and on, and Qwen3-8B-Base. Pass rates with truncated reasoning counted as failures; \emph{Trunc.}: attempts whose reasoning did not end. Gaps on all mixed tasks; effects of thinking paired on shared mixed tasks.}
\label{tab:a17qwen3}
\end{table*}

\section{Reproducibility}
\label{app:repro}

The \nRuns{} runs of the main experiment used one rented NVIDIA A100 (40\,GB) for \gpuHours{} hours (approximately \$\gpuCost).
The four completion-format runs for DeepSeek and Qwen 3B and the two 14B readers used the same kind of machine for \gpuHoursFollow{} hours (approximately \$\gpuCostFollow),
with the same settings and seeds (\texttt{configs/a5\_format\_controls.yaml}).
Generation used vLLM with bfloat16 weights, nucleus sampling with $p=0.95$, at most 384 new tokens, and one seed.
Reading used Hugging Face Transformers in bfloat16, with the standard text cut at 1024 tokens.
The probes are the scikit-learn logistic regression ($C=1$, at most 2000 iterations) and our shrinkage LDA, with \nFolds{} folds by task and \nBoot{} bootstrap samples.
The run list, the sampling settings and the decision thresholds are in one configuration file (\texttt{configs/a3\_families.yaml}).
The saved artifacts are enough to draw all figures again without a GPU: the out-of-fold probe score of each attempt for each cell, depth and probe type;
the probe weights; the geometry statistics; and all generated programs with their labels and errors.
One script (\texttt{make\_artifacts.py}) builds all tables, figures and numbers of this paper from these files.
The code, the configuration files with the decision rules, the generated programs with their labels, and the per-attempt scores are available at \codeurl.

\end{document}